\pdfoutput=1
\documentclass{article}

\usepackage{microtype}
\usepackage{graphicx}
\usepackage{subcaption}
\usepackage{booktabs}
\usepackage{multirow}
\usepackage[table]{xcolor}

\usepackage{hyperref}
\usepackage{xurl}

\newcommand{\theHalgorithm}{\arabic{algorithm}}

\usepackage[preprint]{icml2026}

\hypersetup{pdfsubject={}}

\usepackage{amsmath}
\usepackage{amssymb}
\usepackage{mathtools}
\usepackage{amsthm}
\usepackage{dsfont}
\usepackage{pifont}
\usepackage[table]{xcolor}
\usepackage{algorithm}
\usepackage{algorithmic}
\usepackage{placeins}

\usepackage[capitalize,noabbrev]{cleveref}

\theoremstyle{plain}
\newtheorem{lemma}{Lemma}
\newtheorem{proposition}{Proposition}
\newtheorem{acorollary}{Corollary}[section]

\newcommand{\E}{\mathbb{E}}
\newcommand{\Prob}{\mathbb{P}}
\newcommand{\ind}{\mathds{1}}
\newcommand{\TV}{\mathrm{TV}}
\DeclareMathOperator{\clip}{clip}
\DeclareMathOperator{\prog}{prog}
\newcommand{\Rmax}{R_{\max}}
\newcommand{\Sval}{\mathcal{S}_{\mathrm{valid}}}
\newcommand{\tstar}{t^{*}}
\newcommand{\prop}[1]{\textbf{\emph{#1}}}
\newcommand{\cmark}{\ding{51}}
\newcommand{\xmark}{\ding{55}}
\newcommand{\dup}[1]{{\tiny\textcolor{red}{(+#1)}}}
\newcommand{\ddown}[1]{{\tiny\textcolor{green!60!black}{($-$#1)}}}

\usepackage[textsize=tiny]{todonotes}

\icmltitlerunning{AutoSandbox: Driving Logs as Sandboxes for Efficient Reinforcement Learning of End-to-End Driving}

\begin{document}

\twocolumn[
  \icmltitle{AutoSandbox: Driving Logs as Sandboxes for Efficient Reinforcement Learning of End-to-End Driving}

  \icmlsetsymbol{equal}{*}

  \begin{icmlauthorlist}
    \icmlauthor{Zhidong Wang}{equal,mae}
    \icmlauthor{Qihang Huang}{equal,mae}
    \icmlauthor{Yangang Ren}{mae}
    \icmlauthor{Zirui Li}{mae}
    \icmlauthor{Zhan Chen}{mae}
    \icmlauthor{Han Yu}{ccds}
    \icmlauthor{Chen Lv}{mae}
  \end{icmlauthorlist}

  \icmlaffiliation{mae}{School of Mechanical and Aerospace Engineering, Nanyang Technological University, Singapore}
  \icmlaffiliation{ccds}{College of Computing and Data Science, Nanyang Technological University, Singapore}

  \icmlcorrespondingauthor{Chen Lv}{lyuchen@ntu.edu.sg}

  \icmlkeywords{Autonomous Driving, End-to-End Driving, Reinforcement Learning}

  \vskip 0.3in
  {%
  \begin{center}
    \includegraphics[width=\textwidth]{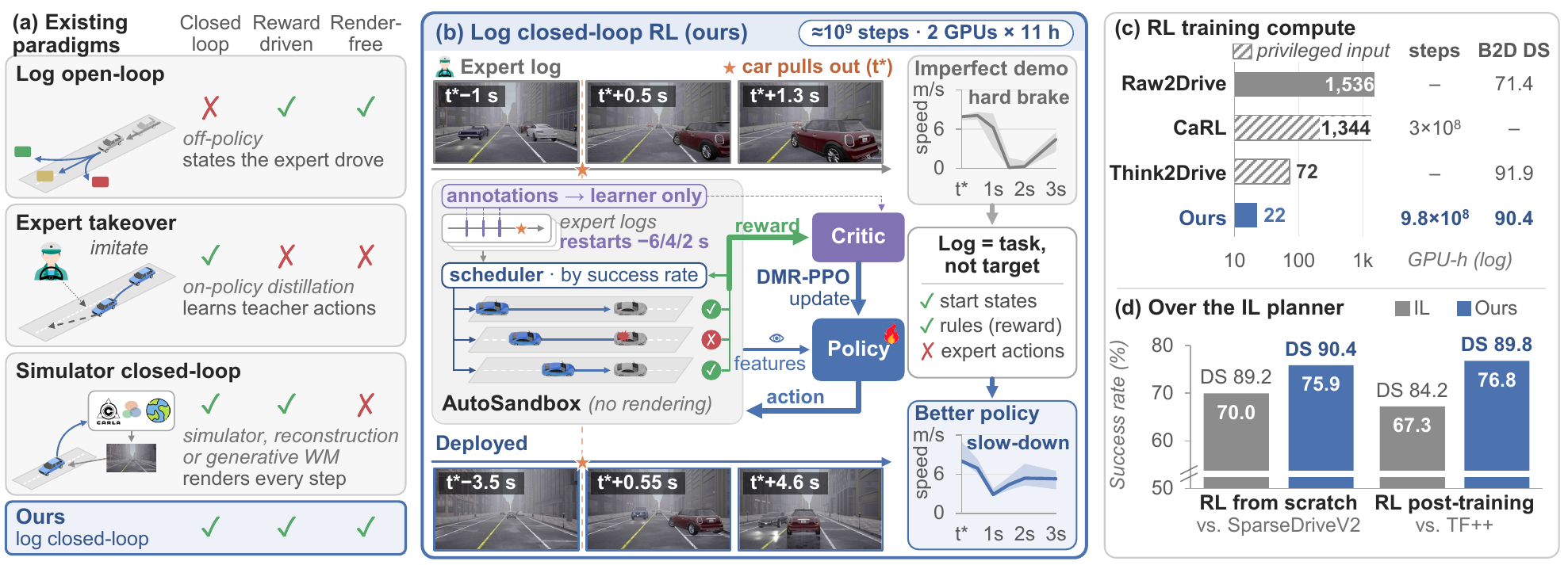}
    \captionof{figure}{\textbf{RL of end-to-end driving from expert logs.}
    (a)~Existing paradigms optimize on the expert's states, imitate a teacher's
    actions, or render every step. (b)~Log closed-loop RL (ours) turns expert
    logs into closed-loop tasks in the perception feature space, and
    annotations reach only the learner. (c)~RL training
    compute. (d)~Bench2Drive SR and DS against the imitation-learned source
    model of each backbone.}
    \label{fig:teaser}
  \end{center}
  }
  \vskip 0.1in
]

\printAffiliationsAndNotice{\icmlEqualContribution}

\begin{abstract}
  End-to-end autonomous driving is dominated by imitation of expert logs, a
  paradigm that suffers from distribution shift, causal confusion, and
  imperfect demonstrations. Reinforcement learning (RL) promises closed-loop
  robustness without inheriting expert biases, but remains constrained by the
  cost of closed-loop interaction at scale. We instead close the loop on the
  logs themselves: AutoSandbox compiles annotated driving logs into validated
  tasks with reactive traffic, verifiable rewards, and resettable states,
  rendering observations in the feature space to make large-scale closed-loop RL affordable. DMR-PPO
  (Decisive-Moment Restart PPO) keeps the privileged annotations inside the
  learner: it restarts training before decisive moments in the logs and
  channels annotations to the critic, with a formal bound on the bias the
  restarts introduce. Evaluated on Bench2Drive with logs from two experts of
  different driving styles and two perception pre-training paradigms, RL from
  scratch on a pretrained perception-only backbone yields the first end-to-end
  policy trained without imitation to approach state-of-the-art
  performance (75.9\% success rate and 90.4 driving score within 24
  GPU-hours), while RL post-training of TransFuser++ raises its driving score
  from 84.2 to 89.8. Case studies further show that the RL policies can 
  avoid failures the experts incur in certain scenarios.
\end{abstract}

\section{Introduction}
\label{sec:intro}

End-to-end autonomous driving has progressed rapidly in model architecture,
from stacked transformers \citep{10205112,10377337,10378409} to diffusion
policies \citep{11094573}, vision--language--action models (VLAs)
\citep{11094118} and world--action models \citep{ICLR2026_0d70423f,huang2026occwam}, yet it is
still learned almost entirely by imitating expert drivers. Such imitation
confines the policy to the states the expert visited, exposes it to spurious
correlations \citep{NEURIPS2019_94701864}, and caps its performance at
demonstrations that can be imperfect. The field is therefore turning to
post-training with RL or preference optimization
\citep{NEURIPS2025_2ed3a566,zou2025diffusiondrivev2reinforcementlearningconstrainedtruncated,11353028,gao2026learningmistakesposttrainingdriving,shi2026clearclosedloopreinforcementlearning}:
by learning from the consequences of the policy's own actions, RL can recover
from its own mistakes and optimize for driving well rather than for driving
like the expert.

RL has already scaled for planning, with planners matching or exceeding
imitation on nuPlan \citep{11093346,jaeger2025carl}, yet those planners read
ground-truth scene representations. End-to-end RL must instead produce a new
perception observation for every counterfactual state, and a single run
consumes orders of magnitude more interaction than an imitation dataset holds
\citep{jaeger2025carl,shi2026clearclosedloopreinforcementlearning,he2026drivezeroendtoenddrivinghuman}.
Existing routes each give something up (\cref{fig:teaser}a): closed-loop RL in
a simulator, in reconstructed scenes or in a world model renders or predicts
sensor input at every step, costing up to thousands of GPU-hours per run
\citep{NEURIPS2025_c2915bc5}; open-loop RL on logged frames optimizes the
policy on the expert's states; and expert takeover trains on the expert's
actions.

A growing line of work therefore scales RL in a latent or privileged space.
World models move closed-loop RL into a learned latent space
\citep{10.1007/978-3-031-72995-9_9,NEURIPS2025_c2915bc5}, yet the learned
dynamics are least faithful for the rare safety-critical events, leaving the
reward unverifiable. Privileged RL with distillation trains a planner on
annotations and distills it into a perception model
\citep{he2026drivezeroendtoenddrivinghuman,dacol2026optedonpolicyfinetuningendtoend,xiong2026terratransferdemonstrationfreeendtoendplanner},
but the teacher sees what the student cannot \citep{11247054} and the deployed
policy still imitates. The open question is how to run RL in the perception
space used at deployment without learned dynamics or distillation.

We revisit what driving logs are for and arrive at three insights. First, a log
is a source of tasks, not an answer: much as code repositories supply tasks for
software-engineering agents, a log provides the map, the route, the
trajectories of all agents and the scenario triggers, while the expert's
completed drive certifies that the task is solvable; the policy can branch off
at any moment and drive on by itself, which we call \emph{log closed-loop RL}
(\cref{fig:teaser}b). Second, a verifiable reward needs a verifiable environment
that speaks the policy's perception language: one that runs in the feature space
of the deployed backbone, validates tasks by expert replay, and computes rewards
and collisions by rules on the full state. Third, the learner knows more than
the policy sees: annotations reveal hidden agents, the future and where a task
is decided; without them RL rarely reaches the seconds that decide an episode,
yet with them a partially observable policy can be biased. This
\emph{observation--privilege asymmetry} is the RL counterpart of the
learner--expert asymmetry \citep{nguyen2026lead}; the privilege enters only
learning signals, never the policy's input.

Building on these insights, we propose a framework for log closed-loop RL of
end-to-end driving, applicable to RL post-training on pretrained perception
backbones:
\begin{itemize}
  \setlength\itemsep{1pt}
  \item \textbf{Log closed-loop RL in AutoSandbox.} By compiling annotated
  driving logs into replay-validated tasks with reactive worlds, verifiable 
  rewards and resettable states, and by mapping states into the features of the 
  perception backbone, we make closed-loop RL of end-to-end driving
  affordable at scale without sensor rendering, learned dynamics or
  distillation; seven measurable properties make the sandbox auditable, and
  Lemma~\ref{lem:gap} bounds its gap to deployment
  (\cref{sec:formulation,sec:sandbox}).
  \item \textbf{Annotation-guided RL with DMR-PPO.} By restarting episodes
  before the critical moments of the logs and of the policy's own failures, and
  by giving the current annotated state to an asymmetric critic, we let
  annotations guide exploration and credit assignment without becoming action
  labels or policy inputs. We formalize the resulting DMR-PPO (Decisive-Moment
  Restart PPO) on top of proximal policy optimization (PPO)
  \citep{schulman2017proximalpolicyoptimizationalgorithms}, characterizing when
  restarts or the critic bias a partially observable policy and bounding the
  restart-induced bias (Propositions~\ref{prop:shift}--\ref{prop:critic};
  \cref{sec:dmr}).
  \item \textbf{Imitation-free planning across experts and perception paradigms.}
  By applying AutoSandbox to two experts and to perception pre-trained with or
  without imitation, we show that RL alone can learn the planner on a frozen
  backbone: it scores above the imitation-learned source model of each backbone
  and, in some scenarios, avoids the expert's failures. On Bench2Drive, RL from
  scratch reaches a success rate of 75.9\% against 70.0\% for imitation, and RL
  post-training raises the driving score of TransFuser++
  (TF++; \citealp{10378409,zimmerlin2024hiddenbiasesendtoenddriving}) from 84.2 to
  89.8, each in 22--24 GPU-hours (\cref{fig:teaser}c,~d; \cref{sec:experiments}).
\end{itemize}

\section{Related Work}
\label{sec:related}

\textbf{Closed-loop RL for driving.} Closed-loop RL requires an observation at every state the policy reaches, and
methods differ in how it is produced.
Simulators render it at every step: RL in CARLA has a long, mostly model-free
history \citep{11658861}, and recent work post-trains imitation-learned or VLA
policies there with RL
\citep{10.1007/978-3-032-37026-6_28,chen2026craft,shi2026clearclosedloopreinforcementlearning,11792577}
or with expert takeover and DAgger-style corrections, which visit the policy's
states but learn the expert's actions
\citep{fang2025corevladualstageendtoendautonomous,11299409,gao2026learningmistakesposttrainingdriving,zhong2026rogdaggerrolloutguidedposttrainingendtoend}.
Reconstructed scenes render photorealistic counterfactuals
\citep{NEURIPS2025_2ed3a566,10.1007/978-3-032-37356-4_37,li2026worldengineeraposttraining,Tian_2026_CVPR},
but are optimized per scene and degrade off the recorded trajectory
\citep{wang2025freevs}, so they serve mainly for evaluation
\citep{11314796,feng2026rap}.
World models predict the observation, as video
\citep{10.1007/978-3-031-73195-2_4,11445740,ICLR2026_0d70423f,li2026eponaxrecipestrainingdeploying,lin2026roxdriveclosedloopreinforcementlearning}
or as latent rollouts for RL
\citep{hafner2025dreamerv3,10.1007/978-3-031-72995-9_9,NEURIPS2025_c2915bc5,zheng2026coirlad,yasarla2026maple}
and predictive control \citep{sun2026risk},
yet they follow action commands loosely and are least faithful for the hazardous
events that RL most needs
\citep{arai2024actbenchactioncontrollableworld,Liang_2026_CVPR,NEURIPS2025_f502981c,11697912}.
Warping logged BEV features by the ego pose skips rendering
\citep{11773351}, but does not turn the logs into tasks.

\textbf{Open-loop RL on driving logs.} A second line of work imports RL post-training from language models, where
group relative policy optimization (GRPO) with a Kullback--Leibler (KL) penalty
toward a reference policy \citep{shao2024deepseekmath}, rule-based rewards
\citep{guo2025deepseekr1} and their extension to flow models
\citep{NEURIPS2025_3a10c465} have become standard. In
driving, it fine-tunes VLAs
\citep{jiang2025alphadriveunleashingpowervlms,NEURIPS2025_2843fccc,li2026recogdrive,li2026drive,nvidia2026alpamayor1bridgingreasoningaction},
diffusion and flow planners
\citep{li2025learningpersonalizeddrivingstyles,zou2025diffusiondrivev2reinforcementlearningconstrainedtruncated,11585933},
preference-optimized planners \citep{shang2025drivedpo}, trajectory scorers
\citep{li2026zerohumandemonstrationendtoendautonomous} and joint imitation and
RL objectives \citep{11698054}. These methods share one
setting: a whole trajectory is scored on a logged frame as a single action, so
the next state does not depend on it, even when a world model does the scoring
\citep{li2026recogdrive,11697912,Yang_Lu_Xia_Han_Gao_Zhang_Zhan_Lang_Zheng_Zhang_2026,yang2026dreameradefficientreinforcementlearning}.
Rewards often include a distance to the expert
\citep{nvidia2026alpamayor1bridgingreasoningaction,NEURIPS2025_2843fccc}, while a
KL or imitation term, rarely dropped
\citep{li2026zerohumandemonstrationendtoendautonomous,rawal2026nord,chen2025riftgrouprelativerlfinetuning},
anchors the policy to its imitation-learned reference, including in offline RL
on logs \citep{11698071}; RL thus aligns an imitation-learned policy rather than
unlocking new capabilities \citep{li2026drive}.

\textbf{Privileged RL distilled to end-to-end driving.} RL scales on traffic
data when the policy reads ground-truth or vectorized scenes: data-driven
simulators \citep{10610077,ICLR2025_3107ddd4} support PPO with simple rewards
\citep{jaeger2025carl}, learned transition models enable RL
\citep{11093346}, and self-play completes nearly all goals on held-out scenes
\citep{cusumanotowner2025robustautonomyemergesselfplay,cornelisse2025buildingreliablesimdriving}.
Carrying such policies to end-to-end driving places the privilege in a
teacher: on-policy distillation lets the camera student drive while the teacher
labels
its states, in a bounding-box renderer
\citep{rowe2026scalingselfplayendtoenddriving} or in reconstructed scenes
\citep{dacol2026optedonpolicyfinetuningendtoend}; off-policy transfer regresses
the teacher's rollouts on logged frames
\citep{he2026drivezeroendtoenddrivinghuman} or aligns adapters on a frozen
backbone to the teacher
\citep{xiong2026terratransferlearningendtoenddriving,wu2026terrazeroproceduraldrivingsimulation,xiong2026terratransferdemonstrationfreeendtoendplanner}.
When the teacher sees what the student cannot, an imitation gap arises
\citep{11247054}; to avoid it, self-play directly from synthetic perspective
images forgoes distillation altogether
\citep{yin2026picturaperspectiveviewselfplayscale}.

\section{Method}
\label{sec:method}

\begin{figure*}[t]
  \centering
  \includegraphics[width=\textwidth]{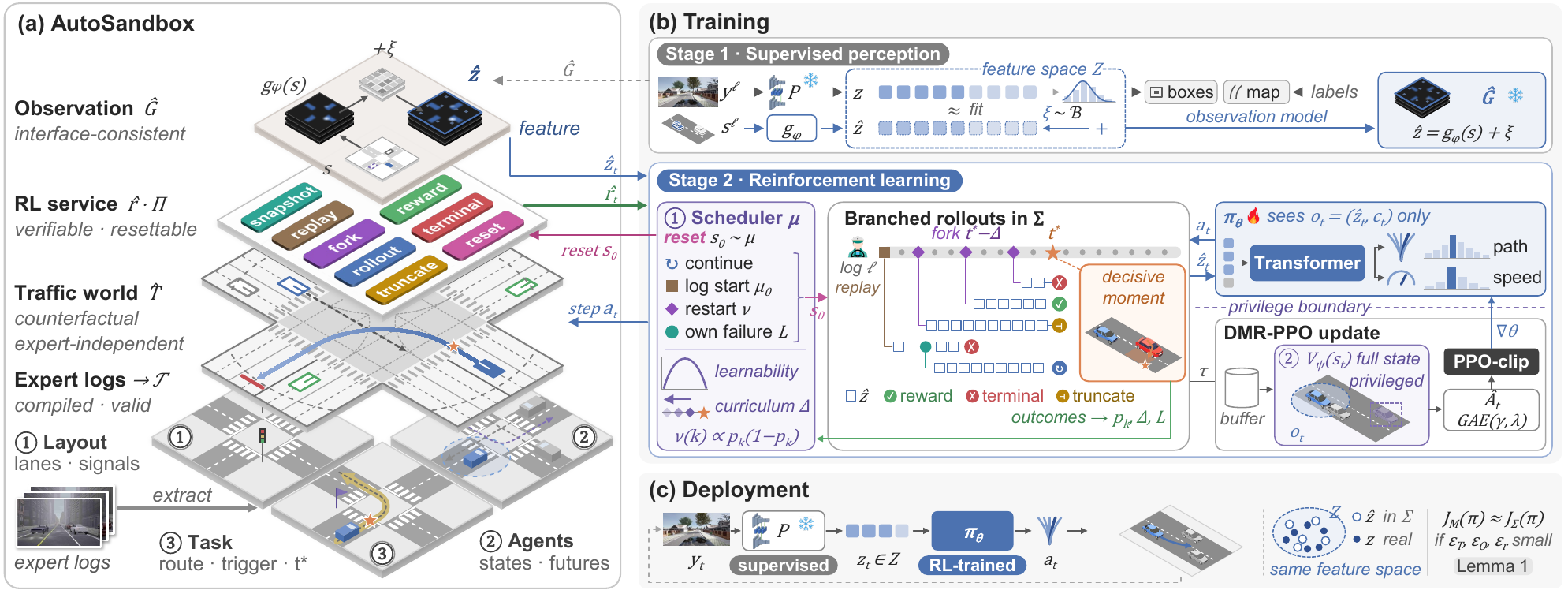}
  \caption{\textbf{Overview.} (a)~AutoSandbox compiles expert logs into a
  sandbox $\Sigma$: validated tasks, a traffic world, a rule-based reward, a
  state interface, and an observation model into perception features.
  (b)~Stage~1 fits the observation model to the frozen perception; stage~2
  trains the policy by RL in $\Sigma$ with DMR-PPO, where annotations reach only
  restarts and the critic. (c)~Deployment reads real features with unchanged
  weights (Lemma~\ref{lem:gap}).}
  \label{fig:overview}
\end{figure*}

We train an end-to-end driving policy by RL from annotated expert logs and a
pretrained perception backbone: \cref{sec:formulation} states the problem,
\cref{sec:sandbox} compiles the logs into a sandbox, and \cref{sec:dmr} trains
the policy in it with DMR-PPO (\cref{fig:overview}). 

\subsection{Problem Formulation}
\label{sec:formulation}

\textbf{Closed-loop driving as a POMDP.} We model deployment as a POMDP
$M=(\mathcal{S},\mathcal{A},T,r,\mathcal{Y},O,d_0,\gamma)$. A vectorized state
$s\in\mathcal{S}$ holds the ego vehicle, traffic agents, the map, the traffic
lights and the global navigation; we write $s=(x,h)$, with $x$ within the sensors' range
and line of sight, and $h$ hidden from the policy, such as occluded agents and
the futures of others. A frozen perception backbone $P$ maps sensor observations
$y\sim O(\cdot\mid s)$ to planning-interface features $z=P(y)\in\mathcal{Z}$.
The policy $\pi_\theta$ observes $o_t=(z_t,c_t)$, with $c_t$ the ego motion and
the navigation command, and selects an option $a_t\in\mathcal{A}$, a path and
a target speed that a fixed controller executes for one decision period. The deployed model is
$\pi_\theta\circ P$; learning updates only $\pi_\theta$, to maximize
\begin{equation}
  J_M(\pi)=\E\Big[\sum_{t\ge 0}\gamma^{t}\,r(s_t,a_t)\Big],
  \label{eq:deploy}
\end{equation}
with $s_0\sim d_0$, $a_t\sim\pi(\cdot\mid o_t)$ and
$s_{t+1}\sim T(\cdot\mid s_t,a_t)$. If $P$ was pre-trained with planning
losses, we call the setting RL post-training; otherwise, RL from scratch.

\textbf{Expert logs and annotations.} A log $\ell=(s^\ell_{0:H},y^\ell_{0:H})$
holds the vectorized states of one expert drive and synchronized sensor frames,
$\mathcal{D}=\{\ell_i\}_{i=1}^{N}$. \emph{Annotations} are what a learner can
read from a log: the full state $s^\ell_t$, including $h$, and its future. We
maximize $J_M$ from $\mathcal{D}$ and $P$ without access to $M$, under two
constraints: expert or teacher actions appear in no policy loss, whether as
labels, imitation rewards or KL targets; the deployed policy receives only
$o_t$. The learner thus knows more than the policy observes, an
\emph{observation--privilege asymmetry}.

\textbf{Sandbox surrogate objective.} Since $M$ is unavailable, we follow
\citet{shen2026plan} and optimize a surrogate objective in a sandbox $\Sigma$
compiled from $\mathcal{D}$,
\begin{equation}
  J_{\Sigma}^{\mu}(\pi)=\E_{s_0\sim\mu}\Big[\sum_{t\ge 0}\gamma^{t}\,\hat r(s_t,a_t)\Big],
  \label{eq:surrogate}
\end{equation}
where trajectories follow the sandbox transition $\hat T$ and observation model
$\hat G$, a hat marks a sandbox counterpart, and the learner chooses the start
distribution $\mu$. With $G$ the deployment channel $s\mapsto z$, let
$\epsilon_T=\sup\TV(T,\hat T)$, $\epsilon_O=\sup\TV(G,\hat G)$ and
$\epsilon_r=\sup|r-\hat r|$ over actions and the domain of validity $\Sval$ of
the sandbox world.

\begin{lemma}[Surrogate gap]
  \label{lem:gap}
  Let $|r|,|\hat r|\le\Rmax$. For every policy $\pi(a_t\mid o_t)$ and episodes
  that stay in $\Sval$,
  \begin{equation*}
    \big|J_M(\pi)-J_{\Sigma}^{d_0}(\pi)\big|\le
    \frac{\epsilon_r}{1-\gamma}+\frac{2\Rmax\,(\gamma\epsilon_T+\epsilon_O)}{(1-\gamma)^2}.
  \end{equation*}
\end{lemma}

This simulation lemma \citep{10.1023/A:1017984413808} only names the errors to
control; $\epsilon_T$ and $\epsilon_O$ are not measured. The sandbox constrains
them, and DMR-PPO treats the start distribution (proof in \cref{app:theory}).

\subsection{Sandbox Architecture}
\label{sec:sandbox}

AutoSandbox compiles $\mathcal{D}$ into an environment
$\Sigma=(\mathcal{T},\hat T,\hat r,\hat G,\Pi)$ in which the next state responds to the
action, the reward is verifiable, experience is cheap, and the interface
matches deployment. As in environments for software-engineering
agents \citep{pmlr-v267-pan25g,jain2025regym}, task instances come first, then
the environment and its verifier; properties are set in bold italics and
measured in \cref{sec:exp-asym}.

\textbf{Task instances.} Each log is compiled into a task: the map, the route
that the policy receives at deployment, the agent trajectories, the scenario
triggers, the horizon $H$ and valid start frames, so the task set grows with
the logs (\prop{compiled from logs}). The expert's completion of the route
certifies solvability but is not itself a training target (\prop{valid});
invalid logs and start frames are filtered out (\cref{app:sandbox}).

\textbf{Closed-loop world.} $\hat T$ advances the ego vehicle with a tracking
controller and a dynamic single-track model
\citep{wang2026planningdifferentiablecontrolintheloopendtoend}. Other agents
replay the log until the ego vehicle departs from it and then react, for
example by car following and yielding; background traffic is regenerated by
rules that ignore the expert trajectory, so the world does not clear the road
for the expert. An episode is truncated when the state leaves the domain of validity
$\Sval\subset\mathcal{S}$ near the log (\prop{counterfactually valid}).

\textbf{Rule-based reward.} The reward and the terminations are programs on the
vectorized state, invisible to the policy; collisions and lane and direction
violations are computed from bounding boxes and map geometry, so the reward is
verifiable \citep{lambert2025tulu} (\prop{verifiable reward}):
\begin{equation}
  \hat r(s,a)=\prog(s,a)\cdot f(s)-r_{\mathrm{fail}}\,\ind_{\mathrm{fail}}(s,a),
  \label{eq:reward}
\end{equation}
where $\prog$ is the progress along the route, $f\in[0,1]$ is the product of lane,
direction and speed compliance factors, and each failure termination, such as a
collision, costs $r_{\mathrm{fail}}$.

\textbf{Perception-space observation model.} The observation model maps
sandbox states into the feature space of $P$,
\begin{equation}
  \hat z=g_\phi(s)+\xi,\qquad \xi\sim\mathcal{B}(\cdot\mid s),
  \label{eq:obs}
\end{equation}
where $g_\phi$ is fitted on paired log data $\{(s^\ell_t,P(y^\ell_t))\}$, the
only use of sensor frames, and $\xi$ is drawn from a bank $\mathcal{B}$ of real
residuals binned by context such as class and distance. The policy reads $\hat
z$ in training and $z=P(y)$ at deployment with unchanged weights
(\prop{interface-consistent}); additional sensor frames can post-train $g_\phi$
and $\mathcal{B}$ without changing the tasks (perception post-training,
\cref{app:obs}).

\textbf{State interface.} Sandbox states are batched tensors that can start
from any annotated frame and be snapshotted, forked and replayed bit-exactly
(\prop{resettable}). The expert stays out of the learning signal
(\prop{expert-independent}): its actions appear in no loss, the world does not
make way for it, and annotations reach learning only through restarts and the
critic.

\subsection{DMR-PPO: Learning under Observation--Privilege Asymmetry}
\label{sec:dmr}

Annotations can enter learning through two channels: the start distribution
$\mu$ of \cref{eq:surrogate}, which addresses coverage, since the seconds that
decide an episode are rarely reached from the policy's own starts; and the
critic input, which addresses credit assignment. Both can bias a partially observable
policy; we state when they do not, bound the bias when they do, and derive
DMR-PPO.

\textbf{Restart distributions and posterior shift.} The learner mixes log
starts $\mu_0$, which approximate $d_0$, with a restart distribution $\nu$
selected from annotations:
\begin{equation}
  \mu=(1-w)\,\mu_0+w\,\nu.
  \label{eq:mix}
\end{equation}
To isolate $\mu$, let $\hat T=T$, $\hat G=G$, $\hat r=r$ and $o=x$, and let
$\Prob_d(o,h)$ and $\Prob_\mu(o,h)$ be the discounted occupancies of the current
policy at deployment and under $\mu$. We assume \emph{matched starts},
$\Prob_{\mu_0}(o,h)=\Prob_d(o,h)$, which holds only approximately
(\cref{app:t1}); \emph{bounded rewards}, $|r|\le\Rmax$; and
\emph{forgetting}: for any initial action and any subsequent policy, the
expected rewards $m$ decisions after
$(x,h)$ and $(x,h')$ differ by at most $2\Rmax(\kappa^m+\delta)$, $\kappa<1$,
where $\delta$ bounds the difference in termination probability due to $h$. As in
filtering \citep[\S4.3]{cappe2005inference}, a hidden agent then matters only for
a few seconds, unless it ends the episode. The remaining time of a red light
violates forgetting, so a rule handles red lights (\cref{app:reward}).

\begin{proposition}[Coverage and bias are coupled]
  \label{prop:shift}
  Under matched starts, let
  $\beta(o)=w\,\Prob_\nu(o)/\big((1-w)\Prob_d(o)+w\,\Prob_\nu(o)\big)$ and
  $\TV_\nu(o)=\TV\big(\Prob_\nu(\cdot\mid o),\Prob_d(\cdot\mid o)\big)$. Then
  \begin{equation*}
    \TV\big(\Prob_\mu(\cdot\mid o),\Prob_d(\cdot\mid o)\big)=\beta(o)\,\TV_\nu(o).
  \end{equation*}
\end{proposition}

The restart share $\beta(o)$ among training visits to $o$ measures the coverage
that restarts provide, in the sense of the distribution mismatch coefficient
\citep{645531.656005,NIPS2003_3837a451,JMLR:v22:19-736}; it also scales the
bias. Aligning $\nu$ with the deployment posterior removes the bias; tuning $w$
only trades it against coverage.

\begin{proposition}[Decision bias and its decay]
  \label{prop:bound}
  Assume matched starts, bounded rewards and forgetting. For the current
  policy $\pi$ with action-value function
  $Q^\pi$, let $Q_d(o,a)=\E_d[Q^\pi(s,a)\mid o]$,
  $Q_\mu(o,a)=\E_\mu[Q^\pi(s,a)\mid o]$, and let
  $a_\mu(o)\in\arg\max_a Q_\mu(o,a)$ be the action that an improvement step
  computed from training data selects at $o$. Then
  \begin{equation*}
    \max_a Q_d(o,a)-Q_d(o,a_\mu)
    \le 4\Rmax\,\beta\,\TV_\nu\Big[\tfrac{1}{1-\gamma\kappa}+\tfrac{\delta}{1-\gamma}\Big].
  \end{equation*}
  Moreover, $m$ decisions after a restart, the expected reward differs from
  that after a restart with $h$ redrawn from $\Prob_d(\cdot\mid o_0)$ by at
  most
  $2\Rmax(\kappa^m+\delta)\,\E_{o_0\sim\nu}\big[\TV\big(\nu(\cdot\mid o_0),\Prob_d(\cdot\mid o_0)\big)\big]$.
\end{proposition}

The bias is thus confined to decisions taken while a relevant agent is out of
view, and decays after each restart to a floor set by $\delta$, not to zero
(\cref{app:theory}).

\begin{figure}[t]
  \centering
  \includegraphics[width=\columnwidth]{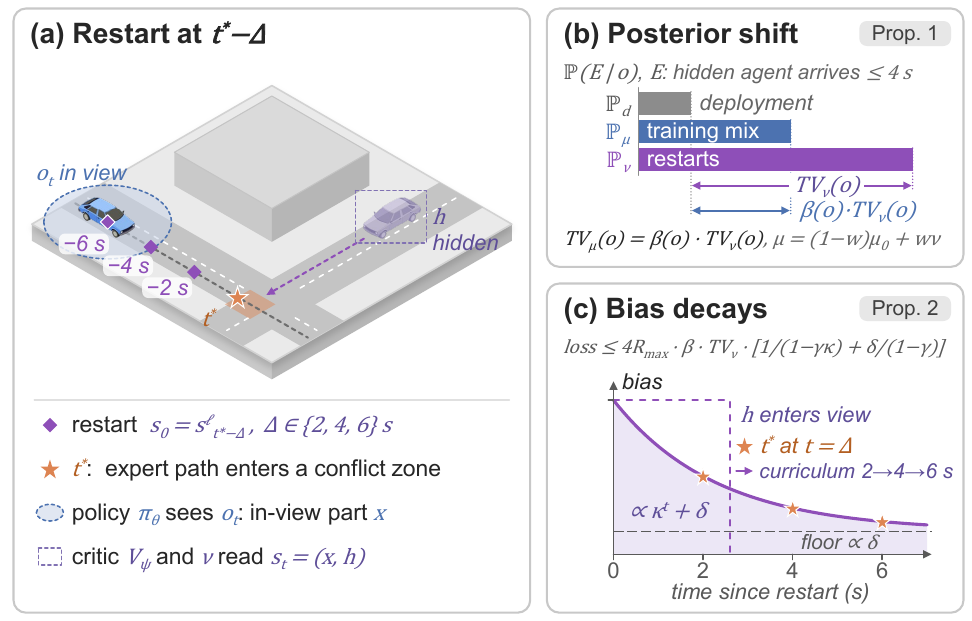}
  \caption{\textbf{Decisive-moment restarts} (schematic). (a)~Restart
  $\Delta$ seconds before $\tstar$; the critic and $\nu$ read the hidden agent
  $h$, the policy does not. (b)~Selecting on $h$ shifts the posterior, scaled
  by $\beta(o)$ (Proposition~\ref{prop:shift}). (c)~The bias decays to a floor
  (Proposition~\ref{prop:bound}).}
  \label{fig:restart}
\end{figure}

\textbf{Decisive-moment restarts.} The decisive moment $\tstar(\ell)$ is
defined from log geometry alone, without its outcome: the first time the
expert path enters the conflict zone of a moving agent or approaches a slow or
static object in its corridor. The restart set $\mathcal{K}$ holds logged
states $s^\ell_{\tstar-\Delta}$, $\Delta\in\{2,4,6\}\,\mathrm{s}$, and perturbed
launches from standstill; states are taken, actions never. Entries are sampled
by learnability \citep{pmlr-v139-jiang21b,11127813},
\begin{equation}
  \nu(k)\propto p_k(1-p_k),\qquad k\in\mathcal{K},
  \label{eq:learnability}
\end{equation}
with $p_k$ the current success rate of entry $k$. The scheduler also continues
episodes, draws from log starts, and draws from a failure buffer $L$ that
records the policy's own decisive states shortly before a collision or a
failure to yield; a curriculum moves $\Delta$ from $2$ to $6\,\mathrm{s}$
(\cref{app:theory,app:impl}). Selecting by geometry keeps $\nu$ independent of
outcomes, and by the second bound of Proposition~\ref{prop:bound}, restarting
$\Delta$ seconds early lets the selection bias decay before the policy meets
the agent that decides the episode (\cref{fig:restart}); \cref{sec:exp-asym}
measures this shift (\cref{app:t1}).

\textbf{Asymmetric critic on annotations.} As in asymmetric actor--critic
\citep{Pinto-RSS-18}, the critic $V_\psi$ reads the full current state $s_t$,
including $h$, but neither the logged future nor $o_t$. Advantages use
generalized advantage estimation \citep{schulman2016gae} with the residual
$\delta^V_t=\hat r_t+\gamma V_\psi(s_{t+1})-V_\psi(s_t)$; the rest of PPO
\citep{schulman2017proximalpolicyoptimizationalgorithms} is unchanged, and the
policy starts from random initialization (Algorithm~D1 in \cref{app:impl}).

\begin{proposition}[When the critic does not bias the policy]
  \label{prop:critic}
  (i)~If the critic input $u_t$ satisfies $u_t\perp a_t\mid o_t$, then
  $\E\big[\nabla_\theta\log\pi_\theta(a_t\mid o_t)\,b(u_t)\big]=0$, so $b(u_t)$
  is an unbiased baseline. (ii)~If, in addition, $o_t$ depends only on $s_t$ and
  on noise drawn afresh at each step, then $V^\pi(s_t)$ is well defined and the
  bootstrapped target in $\delta^V_t$ is unbiased.
\end{proposition}

The current state satisfies (i), whereas the realized future of agents that
react to the ego vehicle would not; since the residuals $\xi$ persist across
decisions, (ii) holds only approximately. A test for action leakage checks (i)
(\cref{sec:exp-asym,app:t2}).

\section{Experiments}
\label{sec:experiments}

We evaluate on Bench2Drive in two settings, RL from scratch on a
sparse perception backbone (\cref{sec:exp-scratch}) and RL post-training on a
dense one (\cref{sec:exp-post}); ablate the components
(\cref{sec:exp-ablation}); measure the asymmetry and audit the sandbox
(\cref{sec:exp-asym}); and account for compute (\cref{sec:exp-compute}).

\subsection{Experimental Setup}
\label{sec:exp-setup}

\textbf{Benchmark and data.} We evaluate closed-loop driving on the 220 routes
of Bench2Drive \citep{NEURIPS2024_017761f9} in CARLA
\citep{pmlr-v78-dosovitskiy17a} with the official protocol, and report Driving
Score (DS), Success Rate (SR), Efficiency, Comfortness and the success rates of
five abilities. Methods on Bench2Drive train on data from one of two experts,
the Think2Drive RL expert 
\citep{10.1007/978-3-031-72995-9_9} or the rule-based PDM-Lite
\citep{10.1007/978-3-031-72943-0_15,zimmerlin2024hiddenbiasesendtoenddriving},
and scores differ substantially between the two; each of our instances is
therefore compared only with methods trained on data of the same expert
(\cref{tab:b2d}).

\textbf{Instances and protocol.} AutoSandbox-S trains a policy from scratch on
the frozen sparse perception of SparseDriveV2
(\citealp{10.1007/978-3-032-37362-5_24}; \cref{sec:exp-scratch}); AutoSandbox-T
post-trains on the frozen dense perception of TF++
(\citealp{10378409,zimmerlin2024hiddenbiasesendtoenddriving}; \cref{sec:exp-post}).
For reproducibility, each frozen backbone is the pretrained checkpoint publicly
released by its original authors, used without modification. As in TF++, a
perception-based rule handles stop signs (\cref{app:reward}). Both instances use
the same DMR-PPO hyperparameters and the same path vocabulary, clustered from
PDM-Lite trajectories (\cref{app:impl}), and train for 4,000 iterations on two RTX 3090 GPUs; 
each final checkpoint is evaluated once. AutoSandbox-T is trained with three seeds; the main text
reports seed 1, the highest DS (all in \cref{app:seeds}).

\subsection{RL from Scratch with Sparse Perception}
\label{sec:exp-scratch}

\begin{table*}[t]
  \caption{\textbf{Bench2Drive results.} Top block: methods trained on
  Think2Drive-expert data; bottom block: methods trained on PDM-Lite data.
  Training: imitation (IL), reward or preference optimization (RL), expert
  relabeling or takeover (DAgger), closed loop (CL), in a simulator (Sim.) or
  a learned world model (WM). Ability: multi-ability mean
  (\cref{tab:ability}). Best in bold and second underlined within each block.}
  \label{tab:b2d}
  \centering
  \footnotesize
  \setlength{\tabcolsep}{2.5pt}
  \resizebox{\textwidth}{!}{%
  \begin{tabular}{llccccccccccc}
    \toprule
    Method & Venue & IL & RL & DAgger & CL & Sim. & WM & DS\,$\uparrow$ & SR\,$\uparrow$ & Ability\,$\uparrow$ & Effic.\,$\uparrow$ & Comf.\,$\uparrow$ \\
    \midrule
    ORION \citep{11445650} & ICCV'25 & \cmark & \xmark & \xmark & \xmark & \xmark & \xmark & 77.74 & 54.62 & 54.72 & 151.48 & 17.38 \\
    HiP-AD \citep{11445254} & ICCV'25 & \cmark & \xmark & \xmark & \xmark & \xmark & \xmark & 86.77 & 69.09 & 65.98 & 203.12 & 19.36 \\
    SparseDriveV2 \citep{10.1007/978-3-032-37362-5_24} & ECCV'26 & \cmark & \xmark & \xmark & \xmark & \xmark & \xmark & \underline{89.15} & \underline{70.00} & 67.67 & 199.84 & 18.32 \\
    DriveDPO \citep{shang2025drivedpo} & NeurIPS'25 & \cmark & \cmark & \xmark & \xmark & \xmark & \xmark & 62.02 & 30.62 & -- & 166.80 & 26.79 \\
    MindDriver \citep{Zhang_2026_CVPR} & CVPR'26 & \cmark & \cmark & \xmark & \xmark & \xmark & \xmark & 65.48 & 39.55 & -- & 143.21 & 34.63 \\
    VDRive \citep{guo2026vdriveleveragingreinforcedvla} & arXiv'26 & \cmark & \cmark & \xmark & \xmark & \xmark & \xmark & 66.25 & 50.51 & 45.65 & 110.23 & 22.90 \\
    ReCogDrive \citep{li2026recogdrive} & ICLR'26 & \cmark & \cmark & \xmark & \xmark & \xmark & \xmark & 71.36 & 45.45 & 42.03 & 138.18 & 17.45 \\
    PerlAD \citep{11447377} & RA-L'26 & \cmark & \cmark & \xmark & \xmark & \xmark & \xmark & 78.70 & 57.27 & 57.20 & 181.16 & 22.37 \\
    TakeAD \citep{11299409} & RA-L'26 & \cmark & \cmark & \cmark & \cmark & \cmark & \xmark & 71.39 & 40.83 & 43.00 & 193.30 & 22.89 \\
    I2R-AD \citep{11792577} & RA-L'27 & \cmark & \cmark & \xmark & \cmark & \cmark & \xmark & 62.58 & 25.13 & -- & 169.21 & \textbf{55.15} \\
    MindDrive \citep{10.1007/978-3-032-37026-6_28} & ECCV'26 & \cmark & \cmark & \xmark & \cmark & \cmark & \xmark & 78.04 & 55.09 & 56.94 & -- & -- \\
    Raw2Drive \citep{NEURIPS2025_c2915bc5} & NeurIPS'25 & \cmark & \cmark & \xmark & \cmark & \cmark & \cmark & 71.36 & 50.24 & 53.34 & \underline{214.17} & 22.42 \\
    GeRo (on ORION) \citep{yasarla2026generative} & NeurIPS'26 & \cmark & \cmark & \xmark & \cmark & \xmark & \cmark & 81.90 & 60.10 & 66.49 & 176.51 & 40.22 \\
    Crisp-Drive \citep{han2026longhorizonconsistentinteractionawareworld} & arXiv'26 & \xmark & \cmark & \xmark & \cmark & \cmark & \cmark & 84.12 & 63.21 & 65.04 & 192.27 & \underline{49.51} \\
    MAPLE \citep{yasarla2026maple} & NeurIPS'26 & \cmark & \cmark & \xmark & \cmark & \xmark & \cmark & 85.2 & 67.5 & \underline{70.6} & 184.3 & 37.9 \\
    CRAFT (on HiP-AD) \citep{chen2026craft} & NeurIPS'26 & \cmark & \cmark & \xmark & \cmark & \cmark & \xmark & 75.79 & 56.36 & 55.20 & -- & -- \\
    \rowcolor{gray!12}
    \textbf{AutoSandbox-S} (ours) & -- & \xmark & \cmark & \xmark & \cmark & \xmark & \xmark & \textbf{90.41}\,\dup{1.26} & \textbf{75.91}\,\dup{5.91} & \textbf{76.43}\,\dup{8.76} & \textbf{215.21}\,\dup{15.37} & 23.42\,\dup{5.10} \\
    \midrule
    TF++ \citep{zimmerlin2024hiddenbiasesendtoenddriving} & CVPRW'24 & \cmark & \xmark & \xmark & \xmark & \xmark & \xmark & 84.21 & 67.27 & 64.39 & 245.10 & 25.48 \\
    DiffRefiner (frozen perception) \citep{Yin_Ju_Guo_Cheng_2026} & AAAI'26 & \cmark & \xmark & \xmark & \xmark & \xmark & \xmark & 87.1 & 71.4 & 69.0 & -- & -- \\
    BridgeDrive (frozen TF++) \citep{ICLR2026_d4e8355b} & ICLR'26 & \cmark & \xmark & \xmark & \xmark & \xmark & \xmark & 87.99 & \underline{74.99} & \underline{73.15} & 236.49 & 20.98 \\
    R2SE (6-adapter ens.) \citep{11353028} & TPAMI'26 & \cmark & \cmark & \xmark & \xmark & \cmark & \xmark & 86.28 & 69.54 & 67.76 & 243.89 & 23.26 \\
    SimLingo \citep{11094118} & CVPR'25 & \cmark & \xmark & \xmark & \xmark & \xmark & \xmark & 85.07 & 67.27 & 67.03 & \underline{259.23} & \underline{33.67} \\
    AutoMoT \citep{pmlr-v306-huang26cb} & ICML'26 & \cmark & \xmark & \xmark & \xmark & \xmark & \xmark & 87.34 & 70.00 & -- & -- & -- \\
    CLEAR \citep{shi2026clearclosedloopreinforcementlearning} & arXiv'26 & \cmark & \cmark & \xmark & \cmark & \cmark & \xmark & 86.8 & 69.5 & 69.8 & \textbf{275.4} & 25.7 \\
    TakeVLA \citep{gao2026learningmistakesposttrainingdriving} & arXiv'26 & \cmark & \cmark & \cmark & \cmark & \cmark & \xmark & 89.72 & 73.73 & 71.05 & 249.01 & 30.27 \\
    RoG-DAgger \citep{zhong2026rogdaggerrolloutguidedposttrainingendtoend} & arXiv'26 & \cmark & \xmark & \cmark & \cmark & \cmark & \xmark & \textbf{90.11} & 73.29 & 70.25 & 242.84 & \textbf{35.10} \\
    \rowcolor{gray!12}
    \textbf{AutoSandbox-T} (ours) & -- & \cmark & \cmark & \xmark & \cmark & \xmark & \xmark & \underline{89.76}\,\dup{5.55} & \textbf{76.82}\,\dup{9.55} & \textbf{75.72}\,\dup{11.33} & 228.94\,\ddown{16.16} & 28.59\,\dup{3.11} \\
    \bottomrule
  \end{tabular}}
\end{table*}

We compile tasks from the 903 clips ($6.28\,\mathrm{h}$) of the Bench2Drive
base set, the training data of the top block of \cref{tab:b2d}. The policy
trains only on the base set; the observation model also uses images of full-set clips
(\cref{app:obs}). SparseDriveV2
\citep{10.1007/978-3-032-37362-5_24} is trained in two stages: perception alone,
then perception and imitation-based planning jointly. We freeze the perception
model from the first stage, whose features are not shaped by any planning loss,
and train the policy from random initialization (\cref{app:obs}). AutoSandbox-S
achieves the highest DS and SR in this block. It outperforms MAPLE
\citep{yasarla2026maple}, the strongest other RL method in the block, without
imitation, DAgger, or rollouts in a simulator or learned world model. Its DS is
on par with that of SparseDriveV2; the gain lies in
SR and in Give Way and Merging (\cref{tab:ability}). Overtaking stays weak: the
policy squeezes past obstacles with a partial lateral offset, which fails when
an obstacle blocks the whole lane. Nor does the policy inherit the expert's
style: it passes parked obstacles through short gaps in oncoming traffic
and brakes at the first motion of a car pulling out, where the expert stops and
waits (\cref{fig:teaser}b, \cref{app:case}).

\subsection{RL Post-Training with Dense Perception}
\label{sec:exp-post}

We compile tasks from 5,059 routes ($40.5\,\mathrm{h}$) of the PDM-Lite logs
released with carla\_garage. TF++
\citep{10378409,zimmerlin2024hiddenbiasesendtoenddriving} trains its whole
network, perception included, by imitation, making this the RL post-training
setting; we
freeze the released model of seed 2, discard its planning heads and train a new
policy from random initialization. On the same perception, AutoSandbox-T is well
above the imitation-learned planner of TF++ and has the highest DS, SR and mean
ability among methods built on TF++ perception, including planners imitation-learned on frozen perception of TF++ or of its
architecture \citep{ICLR2026_d4e8355b,Yin_Ju_Guo_Cheng_2026} and GRPO-trained
adapters
\citep{11353028}. Without an imitation loss or DAgger, it is above online PPO in CARLA
\citep{shi2026clearclosedloopreinforcementlearning} and on par with two VLAs
post-trained with expert takeover and DAgger
\citep{gao2026learningmistakesposttrainingdriving,zhong2026rogdaggerrolloutguidedposttrainingendtoend},
with the highest SR of the block. Give Way is its weakest ability, and Emergency
Brake the only one below TF++ (Longest6~v2 in \cref{app:longest6}).

\subsection{Case Study: Beyond the Expert}
\label{sec:exp-case}

\begin{figure}[t]
  \centering
  \includegraphics[width=\columnwidth]{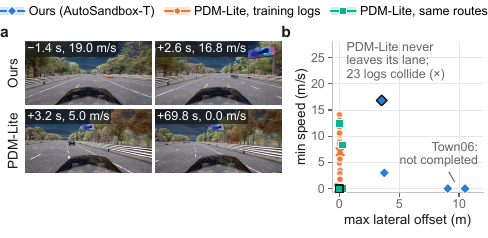}
  \caption{\textbf{Leaving the expert's lane} (AutoSandbox-T,
  MergerIntoSlowTrafficV2). (a)~Route 24092; time since the first merging car
  enters the ego lane, and ego speed. (b)~One point per route or training log;
  crosses: collisions.}
  \label{fig:case-merge}
\end{figure}

In MergerIntoSlowTrafficV2, scripted on-ramp traffic merges into the ego lane
without yielding. PDM-Lite keeps its lane in all 93 training logs, and 23 of
them, from two routes, end in a collision. Trained only on these logs,
AutoSandbox-T moves one lane over before the merge on three of five routes
(\cref{fig:case-merge}), a maneuver absent from the logs that it also makes in
HighwayCutIn, where keeping the lane is safe. It stalls on two of the three
Town06 routes, where traffic merges from the left. The case is selected: over
all routes, it avoids the fault of PDM-Lite on 14 of 20 routes but has its own
on 41 others (\cref{app:case}).

\subsection{Ablations}
\label{sec:exp-ablation}

\begin{table}[t]
  \caption{\textbf{Ablations}; shaded rows are the final models. Restart:
  decisive-moment restarts (\xmark: log starts; 2\,s: no earlier lead);
  Buffer: failure buffer;
  Critic: asymmetric critic (\xmark: observation only); Resid.: real residuals
  (\xmark: rendered features only).}
  \label{tab:ablation}
  \centering
  \small
  \setlength{\tabcolsep}{5pt}
  \begin{tabular}{ccccccc}
    \toprule
    \multicolumn{3}{c}{DMR-PPO} & Obs. & & & \\
    \cmidrule(r){1-3}\cmidrule(lr){4-4}
    Restart & Buffer & Critic & Resid. & DS\,$\uparrow$ & SR\,$\uparrow$ & Ability\,$\uparrow$ \\
    \midrule
    \multicolumn{7}{l}{\textit{AutoSandbox-S}} \\
    \multicolumn{3}{c}{behavior cloning} & -- & 63.11 & 35.91 & 42.83 \\
    \xmark & \xmark & \xmark & \cmark & 85.63 & 65.45 & 64.72 \\
    \xmark & \cmark & \cmark & \cmark & 87.44 & 70.00 & 72.14 \\
    2\,s & \cmark & \cmark & \cmark & 87.11 & 72.27 & 69.53 \\
    \cmark & \xmark & \cmark & \cmark & 85.61 & 66.82 & 69.76 \\
    \cmark & \cmark & \xmark & \cmark & 88.75 & 72.73 & 74.40 \\
    \cmark & \cmark & \cmark & \xmark & 73.76 & 43.18 & 50.30 \\
    \rowcolor{gray!12}
    \cmark & \cmark & \cmark & \cmark & \textbf{90.41} & \textbf{75.91} & \textbf{76.43} \\
    \midrule
    \multicolumn{7}{l}{\textit{AutoSandbox-T}} \\
    \cmark & \cmark & \cmark & \xmark & 79.05 & 55.91 & 57.63 \\
    \rowcolor{gray!12}
    \cmark & \cmark & \cmark & \cmark & \textbf{89.76} & \textbf{76.82} & \textbf{75.72} \\
    \bottomrule
  \end{tabular}
\end{table}

Each variant changes only the marked components of a final model
(\cref{tab:ablation});
differences are paired by route, and we call one a change only when its
bootstrap 95\% interval excludes zero (\cref{app:ablation-full}). Without
decisive-moment restarts, DS drops, mostly in Merging, Traffic Sign and
Emergency Brake: RL then rarely practices conflicts. Restarts kept at a
$2\,\mathrm{s}$ lead lose as much (\cref{sec:exp-asym}); without the failure
buffer, DS drops further. Plain PPO loses no more, yet is already on par with
MAPLE, the strongest RL method in \cref{tab:b2d}: the sandbox and DMR-PPO
contribute separately. Behavior cloning with the same network, inputs, actions
and controller loses 27.3 DS (\cref{app:bc}). Among the components, real
residuals matter most: without them DS drops by 16.7 and 10.7, although both
policies train better in the sandbox: rendered features differ too much from
real ones (\prop{interface-consistent}).

\subsection{Measuring the Observation--Privilege Asymmetry and Sandbox Audit}
\label{sec:exp-asym}

\begin{figure}[t]
  \centering
  \includegraphics[width=\columnwidth]{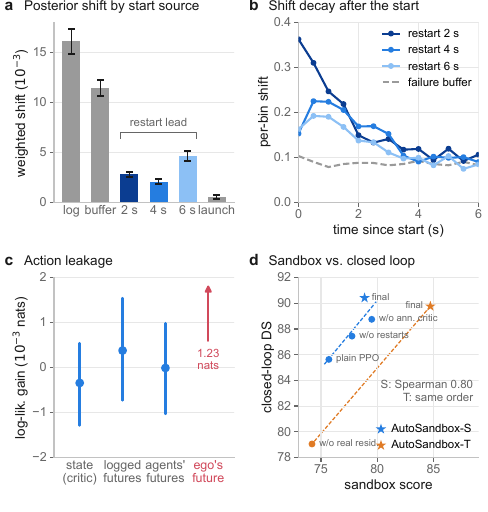}
  \caption{\textbf{Asymmetry and sandbox audit.} (a--c)~AutoSandbox-S:
  posterior shift of a hidden agent by start source (a) and over time since the
  start (b), and action leakage of candidate critic inputs (c), with the ego
  vehicle's own future as a positive control. (d)~Sandbox score against
  closed-loop DS for six checkpoints of \cref{tab:ablation}. Error bars: 95\%
  intervals.}
  \label{fig:t1t2}
\end{figure}

We measure both channels of \cref{sec:dmr} on the final AutoSandbox-S policy,
frozen and rolled out both from the training mixture of starts and, as a
stand-in for deployment, from route starts (\cref{app:t1,app:t2}). Although restarts are
selected on annotations, log starts and the failure buffer carry most of the
weighted posterior shift (\cref{fig:t1t2}a), and their shift reflects the covariate difference
between their states and route starts rather than annotation-based selection:
matched starts hold only approximately. Right after a
restart the shift is large, but it decays to the level of these sources, in line
with Proposition~\ref{prop:bound} (\cref{fig:t1t2}b): restarted 4 or
$6\,\mathrm{s}$ early, the policy meets the decisive agent with little selection
bias, while a $2\,\mathrm{s}$ lead leaves about half of it. Neither the full state that the critic reads nor the
logged futures tell a classifier anything about the policy's action beyond its
observation, while the ego vehicle's realized future does
(\cref{fig:t1t2}c): the critic is an unbiased baseline in the sense of
Proposition~\ref{prop:critic}(i). The audit of the seven sandbox properties on both
instances (\cref{app:audit}) adds three findings. First, tasks compile from the
logs almost without loss, and world errors rarely cause the replayed expert to be
penalized. Second, the sandbox score correlates with closed-loop DS (Spearman
0.80, $n=4$; \cref{fig:t1t2}d) but ranks the variant without the asymmetric
critic above the final model, so we evaluate every model in closed loop. Third,
while the ego vehicle moves, the policy makes the same stop-or-go decision on
rendered and real features in over 97\% of states. At standstill, AutoSandbox-S
does so in only 53.1\% of states, against 83.6\% between two renderings of the
same state.

\subsection{Compute Accounting}
\label{sec:exp-compute}

\begin{table}[t]
  \caption{\textbf{RL training compute.} Params: parameters trained by RL, with
  the frozen perception or base model in parentheses; GPU-h: GPU-hours of the RL
  stage; Steps: environment steps. $\sim$: estimate;
  $\ge$, $>$: lower bound (\cref{app:compute}).}
  \label{tab:compute}
  \centering
  \scriptsize
  \setlength{\tabcolsep}{2.4pt}
  \begin{tabular}{@{}lcccc@{}}
    \toprule
    Method & Params & GPU-h & Steps & Steps\,/\,GPU-h \\
    \midrule
    Think2Drive$^{\dagger}$ & 104\,M & 72 (A6000) & ${\sim}5\times10^{5}$ & ${\sim}6.9\times10^{3}$ \\
    CaRL$^{\dagger}$ & 2\,M & 1,344 (A100) & $3\times10^{8}$ & $2.2\times10^{5}$ \\
    DriveZero teacher$^{\dagger}$ & 5.7\,M & 2,016 & ${\sim}5.2\times10^{10}$ & ${\sim}2.6\times10^{7}$ \\
    Raw2Drive$^{\ddagger}$ & $>$\,100\,M & 1,536 (H800) & -- & -- \\
    RAD$^{\S}$ & $\ge$\,10\,M & -- & ${\ge}\,3.2\times10^{5}$ & -- \\
    I2R-AD$^{\S}$ & -- & 768 (4090D) & $2\times10^{6}$ & $2.6\times10^{3}$ \\
    MindDrive$^{\S}$ & 2\,M (0.5\,B) & ${\sim}$768 (A800) & ${\sim}2\times10^{5}$ & ${\sim}2.6\times10^{2}$ \\
    CRAFT$^{\S}$ & head (97\,M) & ${\sim}$64 (4090D) & ${\sim}1\times10^{5}$ & ${\sim}1.6\times10^{3}$ \\
    CLEAR$^{\S}$ & head (1\,B) & 5,760 & $1\times10^{8}$ & $1.7\times10^{4}$ \\
    \rowcolor{gray!12}
    \textbf{AutoSandbox-S} & 0.7\,M (76\,M) & 22 (3090) & $9.8\times10^{8}$ & $4.4\times10^{7}$ \\
    \rowcolor{gray!12}
    \textbf{AutoSandbox-T} & 0.6\,M (107\,M) & 24 (3090) & $9.8\times10^{8}$ & $4.0\times10^{7}$ \\
    \bottomrule
  \end{tabular}
  \par\vspace{3pt}
  \parbox{\columnwidth}{\scriptsize
  RL rolls out with $^{\dagger}$privileged input, $^{\ddagger}$in a learned
  world model, or $^{\S}$in a simulator or reconstructed scenes; ours rolls out
  in a sandbox compiled from logs.}
\end{table}

\Cref{tab:compute} compares representative RL methods for driving
\citep{10.1007/978-3-031-72995-9_9,jaeger2025carl,he2026drivezeroendtoenddrivinghuman,NEURIPS2025_c2915bc5,NEURIPS2025_2ed3a566,11792577,10.1007/978-3-032-37026-6_28,chen2026craft,shi2026clearclosedloopreinforcementlearning}.
AutoSandbox is the only one that neither reads privileged input nor rolls out
in a simulator, reconstructed scenes or a learned world model, and it trains
with 55--70$\times$ fewer GPU-hours than CaRL and Raw2Drive while collecting
more environment steps than any method except the privileged DriveZero
teacher. Our GPU-hours exclude the pre-training of the frozen perception, about
580 GPU-hours for TF++ and an estimated 400 for SparseDriveV2; DriveZero, which
also trains perception and policy separately, spends about 2,000 GPU-hours on
its RL teacher alone. GPU types and step rates differ, so these comparisons are
approximate (\cref{app:compute}).

\section{Conclusion}
\label{sec:conclusion}

We treat driving logs as tasks rather than targets. AutoSandbox compiles
annotated expert logs into a sandbox in the feature space of a frozen perception
backbone, and DMR-PPO lets annotations that the policy cannot see guide learning
through restarts and the critic, with a bounded bias. Without imitating expert
actions, RL from scratch on sparse perception and RL post-training on dense
perception both score above the imitation-learned source models of their
backbones on Bench2Drive, each in 22--24 GPU-hours.

\clearpage
\section*{Impact Statement}

This work aims to make reinforcement learning of end-to-end driving policies
affordable and to reduce their dependence on imitating expert drivers. Lower
training cost can widen access to this research, including for groups without
large compute budgets. It also carries a risk: policies that score well in
simulation become easier to produce and may be deployed without adequate
validation. All results in this paper are closed-loop scores in simulation and
are not evidence of road safety. Such policies need extensive validation and
independent safety mechanisms before any use on public roads.

\bibliography{example_paper}

\begin{thebibliography}{120}
\providecommand{\natexlab}[1]{#1}
\providecommand{\url}[1]{\texttt{#1}}
\expandafter\ifx\csname urlstyle\endcsname\relax
  \providecommand{\doi}[1]{doi: #1}\else
  \providecommand{\doi}{doi: \begingroup \urlstyle{rm}\Url}\fi

\bibitem[Agarwal et~al.(2021)Agarwal, Kakade, Lee, and Mahajan]{JMLR:v22:19-736}
Agarwal, A., Kakade, S.~M., Lee, J.~D., and Mahajan, G.
\newblock On the theory of policy gradient methods: Optimality, approximation, and distribution shift.
\newblock \emph{Journal of Machine Learning Research}, 22\penalty0 (98):\penalty0 1--76, 2021.

\bibitem[Arai et~al.(2024)Arai, Ishihara, Takahashi, and Yamaguchi]{arai2024actbenchactioncontrollableworld}
Arai, H., Ishihara, K., Takahashi, T., and Yamaguchi, Y.
\newblock {ACT}-bench: Towards action controllable world models for autonomous driving.
\newblock arXiv preprint arXiv:2412.05337, 2024.

\bibitem[Bagnell et~al.(2003)Bagnell, Kakade, Schneider, and Ng]{NIPS2003_3837a451}
Bagnell, J., Kakade, S.~M., Schneider, J., and Ng, A.
\newblock Policy search by dynamic programming.
\newblock In \emph{Advances in Neural Information Processing Systems}, volume~16. MIT Press, 2003.

\bibitem[Baisero \& Amato(2022)Baisero and Amato]{3535850.3535857}
Baisero, A. and Amato, C.
\newblock Unbiased asymmetric reinforcement learning under partial observability.
\newblock In \emph{Proceedings of the 21st International Conference on Autonomous Agents and Multiagent Systems}, AAMAS '22, pp.\  44–52, Richland, SC, 2022. International Foundation for Autonomous Agents and Multiagent Systems.
\newblock ISBN 9781450392136.

\bibitem[Bauza et~al.(2025)Bauza, Chen, Dalibard, Gileadi, Hafner, Martins, Moore, Pevceviciute, Laurens, Rao, Zambelli, Riedmiller, Scholz, Bousmalis, Nori, and Heess]{11127813}
Bauza, M., Chen, J.~E., Dalibard, V., Gileadi, N., Hafner, R., Martins, M.~F., Moore, J., Pevceviciute, R., Laurens, A., Rao, D., Zambelli, M., Riedmiller, M., Scholz, J., Bousmalis, K., Nori, F., and Heess, N.
\newblock {DemoStart}: Demonstration-led auto-curriculum applied to sim-to-real with multi-fingered robots.
\newblock In \emph{2025 IEEE International Conference on Robotics and Automation (ICRA)}, pp.\  6756--6763, 2025.
\newblock \doi{10.1109/ICRA55743.2025.11127813}.

\bibitem[Ben-David et~al.(2010)Ben-David, Blitzer, Crammer, Kulesza, Pereira, and Vaughan]{bendavid2010theory}
Ben-David, S., Blitzer, J., Crammer, K., Kulesza, A., Pereira, F., and Vaughan, J.~W.
\newblock A theory of learning from different domains.
\newblock \emph{Machine learning}, 79\penalty0 (1):\penalty0 151--175, 2010.

\bibitem[Capp{\'e} et~al.(2005)Capp{\'e}, Moulines, and Ryd{\'e}n]{cappe2005inference}
Capp{\'e}, O., Moulines, E., and Ryd{\'e}n, T.
\newblock \emph{Inference in Hidden {Markov} Models}.
\newblock Springer Series in Statistics. Springer New York, 2005.
\newblock ISBN 978-0-387-28982-3.
\newblock \doi{10.1007/0-387-28982-8}.

\bibitem[Chen et~al.(2025)Chen, Sun, Cheng, and Zheng]{chen2025riftgrouprelativerlfinetuning}
Chen, K., Sun, W., Cheng, H., and Zheng, S.
\newblock {RIFT}: Group-relative {RL} fine-tuning for realistic and controllable traffic simulation.
\newblock arXiv preprint arXiv:2505.03344, 2025.

\bibitem[Chen et~al.(2026)Chen, Ye, Wang, Sun, Zhao, Cheng, and Zheng]{chen2026craft}
Chen, K., Ye, N., Wang, Y., Sun, W., Zhao, D., Cheng, H., and Zheng, S.
\newblock {CRAFT}: Counterfactual-to-interactive reinforcement fine-tuning for driving policies.
\newblock In \emph{The Fortieth Annual Conference on Neural Information Processing Systems}, 2026.

\bibitem[Chitta et~al.(2023)Chitta, Prakash, Jaeger, Yu, Renz, and Geiger]{9863660}
Chitta, K., Prakash, A., Jaeger, B., Yu, Z., Renz, K., and Geiger, A.
\newblock {TransFuser}: Imitation with transformer-based sensor fusion for autonomous driving.
\newblock \emph{IEEE Transactions on Pattern Analysis and Machine Intelligence}, 45\penalty0 (11):\penalty0 12878--12895, 2023.
\newblock \doi{10.1109/TPAMI.2022.3200245}.

\bibitem[Cornelisse et~al.(2025)Cornelisse, Pandya, Joseph, Suárez, and Vinitsky]{cornelisse2025buildingreliablesimdriving}
Cornelisse, D., Pandya, A., Joseph, K., Suárez, J., and Vinitsky, E.
\newblock Building reliable sim driving agents by scaling self-play.
\newblock arXiv preprint arXiv:2502.14706, 2025.

\bibitem[Cusumano-Towner et~al.(2025)Cusumano-Towner, Hafner, Hertzberg, Huval, Petrenko, Vinitsky, Wijmans, Killian, Bowers, Sener, Krähenbühl, and Koltun]{cusumanotowner2025robustautonomyemergesselfplay}
Cusumano-Towner, M., Hafner, D., Hertzberg, A., Huval, B., Petrenko, A., Vinitsky, E., Wijmans, E., Killian, T., Bowers, S., Sener, O., Krähenbühl, P., and Koltun, V.
\newblock Robust autonomy emerges from self-play.
\newblock arXiv preprint arXiv:2502.03349, 2025.

\bibitem[Da~Col et~al.(2026)Da~Col, Igl, Karkus, Chitta, Ivanovic, Pavone, Schindler, and Sakaridis]{dacol2026optedonpolicyfinetuningendtoend}
Da~Col, D., Igl, M., Karkus, P., Chitta, K., Ivanovic, B., Pavone, M., Schindler, K., and Sakaridis, C.
\newblock {OPTED}: On-policy fine-tuning for end-to-end driving using a render-free teacher.
\newblock arXiv preprint arXiv:2609.20756, 2026.

\bibitem[de~Haan et~al.(2019)de~Haan, Jayaraman, and Levine]{NEURIPS2019_94701864}
de~Haan, P., Jayaraman, D., and Levine, S.
\newblock Causal confusion in imitation learning.
\newblock In \emph{Advances in Neural Information Processing Systems}, volume~32. Curran Associates, Inc., 2019.

\bibitem[Delavari et~al.(2026)Delavari, Khanzada, and Kwon]{11658861}
Delavari, E., Khanzada, F.~K., and Kwon, J.
\newblock A comprehensive review of reinforcement learning for autonomous driving in the {CARLA} simulator.
\newblock \emph{IEEE Access}, 14:\penalty0 132298--132330, 2026.
\newblock \doi{10.1109/ACCESS.2026.3724381}.

\bibitem[Dosovitskiy et~al.(2017)Dosovitskiy, Ros, Codevilla, Lopez, and Koltun]{pmlr-v78-dosovitskiy17a}
Dosovitskiy, A., Ros, G., Codevilla, F., Lopez, A., and Koltun, V.
\newblock {CARLA}: {An} open urban driving simulator.
\newblock In \emph{Proceedings of the 1st Annual Conference on Robot Learning}, volume~78 of \emph{Proceedings of Machine Learning Research}, pp.\  1--16. PMLR, 13--15 Nov 2017.

\bibitem[Fang et~al.(2025)Fang, Cui, Liang, Lv, Hang, and Sun]{fang2025corevladualstageendtoendautonomous}
Fang, S., Cui, Y., Liang, H., Lv, C., Hang, P., and Sun, J.
\newblock {CoReVLA}: A dual-stage end-to-end autonomous driving framework for long-tail scenarios via collect-and-refine.
\newblock arXiv preprint arXiv:2509.15968, 2025.

\bibitem[Feng et~al.(2026)Feng, Gao, Zablocki, Li, Li, Liu, Cord, and Alahi]{feng2026rap}
Feng, L., Gao, Y., Zablocki, E., Li, Q., Li, W., Liu, S., Cord, M., and Alahi, A.
\newblock {RAP}: {3D} rasterization augmented end-to-end planning.
\newblock In \emph{The Fourteenth International Conference on Learning Representations}, 2026.

\bibitem[Fu et~al.(2025)Fu, Zhang, Zhao, Cui, Liang, Zhang, Zhang, Xie, Wang, and Bai]{11445650}
Fu, H., Zhang, D., Zhao, Z., Cui, J., Liang, D., Zhang, C., Zhang, D., Xie, H., Wang, B., and Bai, X.
\newblock Orion: A holistic end-to-end autonomous driving framework by vision-language instructed action generation.
\newblock In \emph{2025 IEEE/CVF International Conference on Computer Vision (ICCV)}, pp.\  24823--24834, 2025.

\bibitem[Fu et~al.(2026)Fu, Zhang, Zhao, Cui, Xie, Wang, Chen, Ye, Liang, and Bai]{10.1007/978-3-032-37026-6_28}
Fu, H., Zhang, D., Zhao, Z., Cui, J., Xie, H., Wang, B., Chen, G., Ye, H., Liang, D., and Bai, X.
\newblock {MindDrive}: A vision-language-action model for autonomous driving via online reinforcement learning.
\newblock In \emph{Computer Vision -- ECCV 2026}, pp.\  503--522, Cham, 2026. Springer Nature Switzerland.
\newblock ISBN 978-3-032-37026-6.

\bibitem[Gao et~al.(2025)Gao, Chen, Jiang, Liao, Shi, Guo, Pu, yin, Li, zhang, zhang, Liu, Zhang, and Wang]{NEURIPS2025_2ed3a566}
Gao, H., Chen, S., Jiang, B., Liao, B., Shi, Y., Guo, X., Pu, Y., yin, h., Li, X., zhang, x., zhang, y., Liu, W., Zhang, Q., and Wang, X.
\newblock {RAD}: Training an end-to-end driving policy via large-scale {3DGS}-based reinforcement learning.
\newblock In \emph{Advances in Neural Information Processing Systems}, volume 38, Main Conference, pp.\  32551--32576. Curran Associates, Inc., 2025.
\newblock \doi{10.52202/085713-1092}.

\bibitem[Gao et~al.(2026{\natexlab{a}})Gao, Chen, Zhu, Song, Liu, Zhang, and Wang]{11773351}
Gao, H., Chen, S., Zhu, Y., Song, Y., Liu, W., Zhang, Q., and Wang, X.
\newblock {RAD}-2: Scaling reinforcement learning in a generator-discriminator framework.
\newblock \emph{IEEE Transactions on Pattern Analysis and Machine Intelligence}, pp.\  1--18, 2026{\natexlab{a}}.
\newblock \doi{10.1109/TPAMI.2026.3749808}.

\bibitem[Gao et~al.(2026{\natexlab{b}})Gao, Liu, Zhang, Zheng, Tian, Li, Ye, Chen, Ding, and Zhao]{gao2026learningmistakesposttrainingdriving}
Gao, Y., Liu, D., Zhang, Q., Zheng, Y., Tian, H., Li, G., Ye, H., Chen, L., Ding, D.-W., and Zhao, D.
\newblock Learning from mistakes: Post-training for driving {VLA} with takeover data.
\newblock arXiv preprint arXiv:2603.14972, 2026{\natexlab{b}}.

\bibitem[Gao et~al.(2026{\natexlab{c}})Gao, Zhang, Liu, Xia, Li, Ma, Chen, Ye, Chen, Ding, and Zhao]{11447377}
Gao, Y., Zhang, Q., Liu, D., Xia, Z., Li, G., Ma, K., Chen, G., Ye, H., Chen, L., Ding, D.-W., and Zhao, D.
\newblock {PerlAD}: Towards enhanced closed-loop end-to-end autonomous driving with pseudo-simulation-based reinforcement learning.
\newblock \emph{IEEE Robotics and Automation Letters}, 11\penalty0 (5):\penalty0 5821--5828, 2026{\natexlab{c}}.
\newblock \doi{10.1109/LRA.2026.3675928}.

\bibitem[Gerstenecker et~al.(2025)Gerstenecker, Geiger, and Renz]{gerstenecker2025plant20exposingbiases}
Gerstenecker, S., Geiger, A., and Renz, K.
\newblock {PlanT} 2.0: Exposing biases and structural flaws in closed-loop driving.
\newblock arXiv preprint arXiv:2511.07292, 2025.

\bibitem[Grislain et~al.(2025)Grislain, Vuorio, Lu, and Whiteson]{11247054}
Grislain, C., Vuorio, R., Lu, C., and Whiteson, S.
\newblock {IGDrivSim}: A benchmark for the imitation gap in autonomous driving.
\newblock In \emph{2025 IEEE/RSJ International Conference on Intelligent Robots and Systems (IROS)}, pp.\  10764--10769, 2025.

\bibitem[Guo et~al.(2025)Guo, Yang, Zhang, Song, Wang, Zhu, Xu, Zhang, Ma, Bi, Zhang, Yu, Wu, Wu, Gou, Shao, Li, Gao, Liu, Xue, Wang, Wu, Feng, Lu, Zhao, Deng, Ruan, Dai, Chen, Ji, Li, Lin, Dai, Luo, Hao, Chen, Li, Zhang, Xu, Ding, Gao, Qu, Li, Guo, Li, Chen, Yuan, Tu, Qiu, Li, Cai, Ni, Liang, Chen, Dong, Hu, You, Gao, Guan, Huang, Yu, Wang, Zhang, Zhao, Wang, Zhang, Xu, Xia, Zhang, Zhang, Tang, Zhou, Li, Wang, Li, Tian, Huang, Zhang, Wang, Chen, Du, Ge, Zhang, Pan, Wang, Chen, Jin, Chen, Lu, Zhou, Chen, Ye, Wang, Yu, Zhou, Pan, Li, Zhou, Wu, Yun, Pei, Sun, Wang, Zeng, Liu, Liang, Gao, Yu, Zhang, Xiao, An, Liu, Wang, Chen, Nie, Cheng, Liu, Xie, Liu, Yang, Li, Su, Lin, Li, Jin, Shen, Chen, Sun, Wang, Song, Zhou, Wang, Shan, Li, Wang, Wei, Zhang, Xu, Li, Zhao, Sun, Wang, Yu, Zhang, Shi, Xiong, He, Piao, Wang, Tan, Ma, Liu, Guo, Ou, Wang, Gong, Zou, He, Xiong, Luo, You, Liu, Zhou, Zhu, Huang, Li, Zheng, Zhu, Ma, Tang, Zha, Yan, Ren, Ren, Sha, Fu, Xu, Xie, Zhang, Hao, Ma, Yan, Wu, Gu, Zhu, Liu, Li, Xie, Song, Pan, Huang, Xu, Zhang, and Zhang]{guo2025deepseekr1}
Guo, D., Yang, D., Zhang, H., Song, J., Wang, P., Zhu, Q., Xu, R., Zhang, R., Ma, S., Bi, X., Zhang, X., Yu, X., Wu, Y., Wu, Z.~F., Gou, Z., Shao, Z., Li, Z., Gao, Z., Liu, A., Xue, B., Wang, B., Wu, B., Feng, B., Lu, C., Zhao, C., Deng, C., Ruan, C., Dai, D., Chen, D., Ji, D., Li, E., Lin, F., Dai, F., Luo, F., Hao, G., Chen, G., Li, G., Zhang, H., Xu, H., Ding, H., Gao, H., Qu, H., Li, H., Guo, J., Li, J., Chen, J., Yuan, J., Tu, J., Qiu, J., Li, J., Cai, J.~L., Ni, J., Liang, J., Chen, J., Dong, K., Hu, K., You, K., Gao, K., Guan, K., Huang, K., Yu, K., Wang, L., Zhang, L., Zhao, L., Wang, L., Zhang, L., Xu, L., Xia, L., Zhang, M., Zhang, M., Tang, M., Zhou, M., Li, M., Wang, M., Li, M., Tian, N., Huang, P., Zhang, P., Wang, Q., Chen, Q., Du, Q., Ge, R., Zhang, R., Pan, R., Wang, R., Chen, R.~J., Jin, R.~L., Chen, R., Lu, S., Zhou, S., Chen, S., Ye, S., Wang, S., Yu, S., Zhou, S., Pan, S., Li, S.~S., Zhou, S., Wu, S., Yun, T., Pei, T., Sun, T., Wang, T., Zeng, W., Liu, W., Liang, W., Gao, W., Yu, W., Zhang, W., Xiao, W.~L., An, W., Liu, X., Wang, X., Chen, X., Nie, X., Cheng, X., Liu, X., Xie, X., Liu, X., Yang, X., Li, X., Su, X., Lin, X., Li, X.~Q., Jin, X., Shen, X., Chen, X., Sun, X., Wang, X., Song, X., Zhou, X., Wang, X., Shan, X., Li, Y.~K., Wang, Y.~Q., Wei, Y.~X., Zhang, Y., Xu, Y., Li, Y., Zhao, Y., Sun, Y., Wang, Y., Yu, Y., Zhang, Y., Shi, Y., Xiong, Y., He, Y., Piao, Y., Wang, Y., Tan, Y., Ma, Y., Liu, Y., Guo, Y., Ou, Y., Wang, Y., Gong, Y., Zou, Y., He, Y., Xiong, Y., Luo, Y., You, Y., Liu, Y., Zhou, Y., Zhu, Y.~X., Huang, Y., Li, Y., Zheng, Y., Zhu, Y., Ma, Y., Tang, Y., Zha, Y., Yan, Y., Ren, Z.~Z., Ren, Z., Sha, Z., Fu, Z., Xu, Z., Xie, Z., Zhang, Z., Hao, Z., Ma, Z., Yan, Z., Wu, Z., Gu, Z., Zhu, Z., Liu, Z., Li, Z., Xie, Z., Song, Z., Pan, Z., Huang, Z., Xu, Z., Zhang, Z., and Zhang, Z.
\newblock {DeepSeek-R1} incentivizes reasoning in {LLMs} through reinforcement learning.
\newblock \emph{Nature}, 645\penalty0 (8081):\penalty0 633--638, September 2025.
\newblock ISSN 1476-4687.
\newblock \doi{10.1038/s41586-025-09422-z}.

\bibitem[Guo \& Zhang(2026)Guo and Zhang]{guo2026vdriveleveragingreinforcedvla}
Guo, Z. and Zhang, Z.
\newblock {VDRive}: Leveraging reinforced {VLA} and diffusion policy for end-to-end autonomous driving.
\newblock arXiv preprint arXiv:2510.15446, 2026.

\bibitem[Hafner et~al.(2025)Hafner, Pasukonis, Ba, and Lillicrap]{hafner2025dreamerv3}
Hafner, D., Pasukonis, J., Ba, J., and Lillicrap, T.
\newblock Mastering diverse control tasks through world models.
\newblock \emph{Nature}, 640\penalty0 (8059):\penalty0 647--653, April 2025.
\newblock ISSN 1476-4687.
\newblock \doi{10.1038/s41586-025-08744-2}.

\bibitem[Han et~al.(2026)Han, Wu, Yang, Wang, Jiang, Xiao, and Hu]{han2026longhorizonconsistentinteractionawareworld}
Han, Y., Wu, K., Yang, L., Wang, Z., Jiang, C., Xiao, Y., and Hu, L.
\newblock Long-horizon consistent and interaction-aware world models for multi-style end-to-end driving.
\newblock arXiv preprint arXiv:2609.03225, 2026.

\bibitem[He et~al.(2026)He, Hu, Su, Zhang, Liu, Li, Tian, Shen, Li, Li, Yang, Huang, Zhang, Chen, Zhang, Dai, Dai, Liu, Huang, and Wang]{he2026drivezeroendtoenddrivinghuman}
He, H., Hu, C., Su, Z., Zhang, H., Liu, H., Li, J., Tian, H., Shen, Z., Li, H., Li, Z., Yang, Y., Huang, B., Zhang, S., Chen, K., Zhang, X., Dai, W., Dai, H., Liu, S., Huang, Z., and Wang, N.
\newblock {DriveZero}: End-to-end driving beyond human demonstrations.
\newblock arXiv preprint arXiv:2609.06055, 2026.

\bibitem[Hu et~al.(2023)Hu, Yang, Chen, Li, Sima, Zhu, Chai, Du, Lin, Wang, Lu, Jia, Liu, Dai, Qiao, and Li]{10205112}
Hu, Y., Yang, J., Chen, L., Li, K., Sima, C., Zhu, X., Chai, S., Du, S., Lin, T., Wang, W., Lu, L., Jia, X., Liu, Q., Dai, J., Qiao, Y., and Li, H.
\newblock Planning-oriented autonomous driving.
\newblock In \emph{2023 IEEE/CVF Conference on Computer Vision and Pattern Recognition (CVPR)}, pp.\  17853--17862, 2023.

\bibitem[Huang et~al.(2026{\natexlab{a}})Huang, Huang, Chua, Fang, Chen, Zhang, Wang, Tian, and Lv]{huang2026occwam}
Huang, Q., Huang, W., Chua, C., Fang, S., Chen, Z., Zhang, S., Wang, Z., Tian, D., and Lv, C.
\newblock Occwam: Occupancy world-action models with joint scene-to-ego flow matching.
\newblock \emph{arXiv preprint arXiv:2610.17688}, 2026{\natexlab{a}}.

\bibitem[Huang et~al.(2026{\natexlab{b}})Huang, Zhang, Huang, Wang, Mao, Chua, Chen, Chen, and Lv]{pmlr-v306-huang26cb}
Huang, W., Zhang, S., Huang, Q., Wang, Z., Mao, Z., Chua, C., Chen, Z., Chen, L., and Lv, C.
\newblock {A}uto{M}o{T}: A unified vision-language-action model with asynchronous mixture -of-transformers for end-to-end autonomous driving.
\newblock In \emph{Proceedings of the 43rd International Conference on Machine Learning}, volume 306 of \emph{Proceedings of Machine Learning Research}, pp.\  48312--48326. PMLR, 06--11 Jul 2026{\natexlab{b}}.

\bibitem[Hui et~al.(2022)Hui, Belkin, and Nakkiran]{hui2022limitations}
Hui, L., Belkin, M., and Nakkiran, P.
\newblock Limitations of neural collapse for understanding generalization in deep learning.
\newblock arXiv preprint arXiv:2202.08384, 2022.

\bibitem[Jaeger et~al.(2023)Jaeger, Chitta, and Geiger]{10378409}
Jaeger, B., Chitta, K., and Geiger, A.
\newblock Hidden biases of end-to-end driving models.
\newblock In \emph{2023 IEEE/CVF International Conference on Computer Vision (ICCV)}, pp.\  8206--8215, 2023.

\bibitem[Jaeger et~al.(2025)Jaeger, Dauner, Bei{\ss}wenger, Gerstenecker, Chitta, and Geiger]{jaeger2025carl}
Jaeger, B., Dauner, D., Bei{\ss}wenger, J., Gerstenecker, S., Chitta, K., and Geiger, A.
\newblock Ca{RL}: Learning scalable planning policies with simple rewards.
\newblock In \emph{9th Annual Conference on Robot Learning}, 2025.

\bibitem[Jain et~al.(2025)Jain, Singh, Shetty, Zhang, Zheng, Sen, and Stoica]{jain2025regym}
Jain, N., Singh, J., Shetty, M., Zhang, T., Zheng, L., Sen, K., and Stoica, I.
\newblock {R2E}-gym: Procedural environment generation and hybrid verifiers for scaling open-weights {SWE} agents.
\newblock In \emph{Second Conference on Language Modeling}, 2025.

\bibitem[Jia et~al.(2024)Jia, Yang, Li, Zhang, and Yan]{NEURIPS2024_017761f9}
Jia, X., Yang, Z., Li, Q., Zhang, Z., and Yan, J.
\newblock {Bench2Drive}: Towards multi-ability benchmarking of closed-loop end-to-end autonomous driving.
\newblock In \emph{Advances in Neural Information Processing Systems}, volume~37, pp.\  819--844. Curran Associates, Inc., 2024.
\newblock \doi{10.52202/079017-0025}.

\bibitem[Jiang et~al.(2023)Jiang, Chen, Xu, Liao, Chen, Zhou, Zhang, Liu, Huang, and Wang]{10377337}
Jiang, B., Chen, S., Xu, Q., Liao, B., Chen, J., Zhou, H., Zhang, Q., Liu, W., Huang, C., and Wang, X.
\newblock {VAD}: Vectorized scene representation for efficient autonomous driving.
\newblock In \emph{2023 IEEE/CVF International Conference on Computer Vision (ICCV)}, pp.\  8306--8316, 2023.

\bibitem[Jiang et~al.(2025)Jiang, Chen, Zhang, Liu, and Wang]{jiang2025alphadriveunleashingpowervlms}
Jiang, B., Chen, S., Zhang, Q., Liu, W., and Wang, X.
\newblock {AlphaDrive}: Unleashing the power of {VLMs} in autonomous driving via reinforcement learning and reasoning.
\newblock arXiv preprint arXiv:2503.07608, 2025.

\bibitem[Jiang et~al.(2021)Jiang, Grefenstette, and Rockt{\"a}schel]{pmlr-v139-jiang21b}
Jiang, M., Grefenstette, E., and Rockt{\"a}schel, T.
\newblock Prioritized level replay.
\newblock In \emph{Proceedings of the 38th International Conference on Machine Learning}, volume 139 of \emph{Proceedings of Machine Learning Research}, pp.\  4940--4950. PMLR, 18--24 Jul 2021.

\bibitem[Jiang et~al.(2022)Jiang, Dennis, Parker-Holder, Lupu, K\"{u}ttler, Grefenstette, Rockt\"{a}schel, and Foerster]{NEURIPS2022_d3e2d61a}
Jiang, M., Dennis, M., Parker-Holder, J., Lupu, A., K\"{u}ttler, H., Grefenstette, E., Rockt\"{a}schel, T., and Foerster, J.
\newblock Grounding aleatoric uncertainty for unsupervised environment design.
\newblock In \emph{Advances in Neural Information Processing Systems}, volume~35, pp.\  32868--32881. Curran Associates, Inc., 2022.
\newblock \doi{10.52202/068431-2382}.

\bibitem[Kakade \& Langford(2002)Kakade and Langford]{645531.656005}
Kakade, S. and Langford, J.
\newblock Approximately optimal approximate reinforcement learning.
\newblock In \emph{Proceedings of the Nineteenth International Conference on Machine Learning}, ICML '02, pp.\  267–274, San Francisco, CA, USA, 2002. Morgan Kaufmann Publishers Inc.
\newblock ISBN 1558608737.

\bibitem[Karnchanachari et~al.(2024)Karnchanachari, Geromichalos, Tan, Li, Eriksen, Yaghoubi, Mehdipour, Bernasconi, Fong, Guo, and Caesar]{10610077}
Karnchanachari, N., Geromichalos, D., Tan, K.~S., Li, N., Eriksen, C., Yaghoubi, S., Mehdipour, N., Bernasconi, G., Fong, W.~K., Guo, Y., and Caesar, H.
\newblock Towards learning-based planning: The {nuPlan} benchmark for real-world autonomous driving.
\newblock In \emph{2024 IEEE International Conference on Robotics and Automation (ICRA)}, pp.\  629--636, 2024.
\newblock \doi{10.1109/ICRA57147.2024.10610077}.

\bibitem[Kazemkhani et~al.(2025)Kazemkhani, Pandya, Cornelisse, Shacklett, and Vinitsky]{ICLR2025_3107ddd4}
Kazemkhani, S., Pandya, A., Cornelisse, D., Shacklett, B., and Vinitsky, E.
\newblock {GPUDrive}: Data-driven, multi-agent driving simulation at 1 million {FPS}.
\newblock In \emph{International Conference on Learning Representations}, volume 2025, pp.\  19320--19336, 2025.

\bibitem[Kearns \& Singh(2002)Kearns and Singh]{10.1023/A:1017984413808}
Kearns, M. and Singh, S.
\newblock Near-optimal reinforcement learning in polynomial time.
\newblock \emph{Machine learning}, 49\penalty0 (2):\penalty0 209--232, 2002.

\bibitem[Kirichenko et~al.(2022)Kirichenko, Izmailov, and Wilson]{kirichenko2023last}
Kirichenko, P., Izmailov, P., and Wilson, A.~G.
\newblock Last layer re-training is sufficient for robustness to spurious correlations.
\newblock In \emph{ICML 2022: Workshop on Spurious Correlations, Invariance and Stability}, 2022.

\bibitem[Lambert et~al.(2025)Lambert, Morrison, Pyatkin, Huang, Ivison, Brahman, Miranda, Liu, Dziri, Lyu, Gu, Malik, Graf, Hwang, Yang, Bras, Tafjord, Wilhelm, Soldaini, Smith, Wang, Dasigi, and Hajishirzi]{lambert2025tulu}
Lambert, N., Morrison, J., Pyatkin, V., Huang, S., Ivison, H., Brahman, F., Miranda, L. J.~V., Liu, A., Dziri, N., Lyu, X., Gu, Y., Malik, S., Graf, V., Hwang, J.~D., Yang, J., Bras, R.~L., Tafjord, O., Wilhelm, C., Soldaini, L., Smith, N.~A., Wang, Y., Dasigi, P., and Hajishirzi, H.
\newblock Tulu 3: Pushing frontiers in open language model post-training.
\newblock In \emph{Second Conference on Language Modeling}, 2025.

\bibitem[Li et~al.(2025)Li, Li, Wang, Ren, Wen, Li, Xu, Zhan, Jia, Lang, Xu, and Zhao]{li2025learningpersonalizeddrivingstyles}
Li, D., Li, C., Wang, Y., Ren, J., Wen, X., Li, P., Xu, L., Zhan, K., Jia, P., Lang, X., Xu, N., and Zhao, H.
\newblock Learning personalized driving styles via reinforcement learning from human feedback.
\newblock arXiv preprint arXiv:2503.10434, 2025.

\bibitem[Li et~al.(2026{\natexlab{a}})Li, Shu, Yin, Xu, Jia, Liang, Zhong, Li, Lu, Yue, Xu, Zhang, Long, Kong, and Zhang]{li2026eponaxrecipestrainingdeploying}
Li, M., Shu, Z., Yin, W., Xu, J., Jia, M., Liang, A., Zhong, Z., Li, S., Lu, D., Yue, L., Xu, Z., Zhang, K., Long, X.-X., Kong, L., and Zhang, Q.
\newblock {EponaX}: Recipes for training and deploying world-action models in the real world.
\newblock arXiv preprint arXiv:2611.35081, 2026{\natexlab{a}}.

\bibitem[Li et~al.(2024)Li, Jia, Wang, and Yan]{10.1007/978-3-031-72995-9_9}
Li, Q., Jia, X., Wang, S., and Yan, J.
\newblock {Think2Drive}: Efficient reinforcement learning by thinking with latent world model for autonomous driving (in {CARLA}-v2).
\newblock In \emph{Computer Vision -- ECCV 2024}, pp.\  142--158, Cham, 2024. Springer Nature Switzerland.
\newblock ISBN 978-3-031-72995-9.

\bibitem[Li et~al.(2026{\natexlab{b}})Li, Chen, Wang, Liu, Chitta, Yang, Lu, Ye, Qiu, Wang, Zou, Peng, Pan, Su, Bursuc, Li, Geiger, Su, and Li]{li2026worldengineeraposttraining}
Li, T., Chen, L., Wang, C., Liu, H., Chitta, K., Yang, Z., Lu, Y., Ye, N., Qiu, Y., Wang, Y., Zou, L., Peng, J., Pan, J., Su, Z., Bursuc, A., Li, S.~E., Geiger, A., Su, P., and Li, H.
\newblock World engine: Towards the era of post-training for autonomous driving.
\newblock arXiv preprint arXiv:2606.19836, 2026{\natexlab{b}}.

\bibitem[Li et~al.(2026{\natexlab{c}})Li, Shang, Liu, Zhan, Wang, Wang, Chen, Wang, An, Tang, HOU, Fan, and Zhang]{ICLR2026_0d70423f}
Li, Y., Shang, S., Liu, W., Zhan, B., Wang, H., Wang, Y., Chen, Y., Wang, X., An, Y., Tang, C., HOU, L., Fan, L., and Zhang, Z.
\newblock {DriveVLA}-w0: World models amplify data scaling law in autonomous driving.
\newblock In \emph{International Conference on Learning Representations}, volume 2026, pp.\  7890--7911, 2026{\natexlab{c}}.

\bibitem[Li et~al.(2026{\natexlab{d}})Li, Tian, Zhu, Zhu, Lin, Xiong, and Zhao]{li2026drive}
Li, Y., Tian, M., Zhu, D., Zhu, J., Lin, Z., Xiong, Z., and Zhao, X.
\newblock Drive-r1: Bridging reasoning and planning in vlms for autonomous driving with reinforcement learning.
\newblock In \emph{Proceedings of the AAAI Conference on Artificial Intelligence}, volume~40, pp.\  6708--6716, 2026{\natexlab{d}}.

\bibitem[Li et~al.(2026{\natexlab{e}})Li, Xiong, Guo, Li, Yan, Xu, Zhou, Chen, Sun, WANG, Ma, Chen, Ye, Liu, and Wang]{li2026recogdrive}
Li, Y., Xiong, K., Guo, X., Li, F., Yan, S., Xu, G., Zhou, L., Chen, L., Sun, H., WANG, B., Ma, K., Chen, G., Ye, H., Liu, W., and Wang, X.
\newblock {ReCogDrive}: A reinforced cognitive framework for end-to-end autonomous driving.
\newblock In \emph{The Fourteenth International Conference on Learning Representations}, 2026{\natexlab{e}}.

\bibitem[Li et~al.(2026{\natexlab{f}})Li, Chang, Yao, Sun, Wang, Shen, Chen, Song, Li, Wu, Lan, and Alvarez]{li2026zerohumandemonstrationendtoendautonomous}
Li, Z., Chang, N., Yao, W., Sun, X., Wang, Z., Shen, M., Chen, J., Song, J., Li, K., Wu, Z., Lan, S., and Alvarez, J.~M.
\newblock Zero-human demonstration end-to-end autonomous driving with trajectory scorer.
\newblock arXiv preprint arXiv:2510.24108, 2026{\natexlab{f}}.

\bibitem[Lian et~al.(2026)Lian, Wang, Yan, Lin, Zhang, Chen, and Hu]{11698054}
Lian, Z., Wang, H., Yan, X., Lin, W., Zhang, X., Chen, Y., and Hu, J.
\newblock { Fine-Tuning is Not Enough: A Parallel Framework for Collaborative Imitation and Reinforcement Learning in End-to-End Autonomous Driving }.
\newblock In \emph{2026 IEEE/CVF Conference on Computer Vision and Pattern Recognition- FINDINGS Track (CVPRF)}, pp.\  920--930, Los Alamitos, CA, USA, June 2026. IEEE Computer Society.
\newblock \doi{10.1109/CVPRF71909.2026.00093}.

\bibitem[Liang et~al.(2026)Liang, Kong, Yan, Liu, Yang, Huang, Yin, Zuo, Hu, Zhu, Lu, Liu, Jiang, Li, Li, Zhuo, Ng, Cottereau, Gao, Pan, Ooi, and Liu]{Liang_2026_CVPR}
Liang, A., Kong, L., Yan, T., Liu, H., Yang, Y., Huang, Z., Yin, W., Zuo, J., Hu, Y., Zhu, D., Lu, D., Liu, Y., Jiang, G., Li, L., Li, X., Zhuo, L., Ng, L.~X., Cottereau, B.~R., Gao, C., Pan, L., Ooi, W.~T., and Liu, Z.
\newblock {WorldLens}: Full-spectrum evaluations of driving world models in real world.
\newblock In \emph{Proceedings of the IEEE/CVF Conference on Computer Vision and Pattern Recognition (CVPR)}, pp.\  36385--36399, June 2026.

\bibitem[Liao et~al.(2025)Liao, Chen, Yin, Jiang, Wang, Yan, Zhang, Li, Zhang, Zhang, and Wang]{11094573}
Liao, B., Chen, S., Yin, H., Jiang, B., Wang, C., Yan, S., Zhang, X., Li, X., Zhang, Y., Zhang, Q., and Wang, X.
\newblock {DiffusionDrive}: Truncated diffusion model for end-to-end autonomous driving.
\newblock In \emph{2025 IEEE/CVF Conference on Computer Vision and Pattern Recognition (CVPR)}, pp.\  12037--12047, 2025.
\newblock \doi{10.1109/CVPR52734.2025.01124}.

\bibitem[Lin et~al.(2026)Lin, Zheng, Yang, Li, Chen, Deng, Chen, Zhang, Feng, Zhang, Liu, Cui, Wang, and Li]{lin2026roxdriveclosedloopreinforcementlearning}
Lin, H., Zheng, C., Yang, Y., Li, X., Chen, S., Deng, J., Chen, K., Zhang, D., Feng, J., Zhang, Y., Liu, X., Cui, S., Wang, B., and Li, Z.
\newblock {RoXDrive}: Closed-loop reinforcement learning for end-to-end autonomous driving via action-faithful rollouts.
\newblock arXiv preprint arXiv:2609.36851, 2026.

\bibitem[Liu et~al.(2026{\natexlab{a}})Liu, Gao, Qian, Zhang, Ye, Han, Zheng, Liu, Xia, Ding, Pan, and Zhao]{11299409}
Liu, D., Gao, Y., Qian, D., Zhang, Q., Ye, X., Han, J., Zheng, Y., Liu, X., Xia, Z., Ding, D., Pan, Y., and Zhao, D.
\newblock {TakeAD}: Preference-based post-optimization for end-to-end autonomous driving with expert takeover data.
\newblock \emph{IEEE Robotics and Automation Letters}, 11\penalty0 (2):\penalty0 1738--1745, 2026{\natexlab{a}}.
\newblock \doi{10.1109/LRA.2025.3643264}.

\bibitem[Liu et~al.(2026{\natexlab{b}})Liu, Li, Yang, Chen, Wang, Guo, Tian, Li, Li, and Lv]{11353028}
Liu, H., Li, T., Yang, H., Chen, L., Wang, C., Guo, K., Tian, H., Li, H., Li, H., and Lv, C.
\newblock Reinforced refinement with self-aware expansion for end-to-end autonomous driving.
\newblock \emph{IEEE Transactions on Pattern Analysis and Machine Intelligence}, 48\penalty0 (5):\penalty0 5774--5792, 2026{\natexlab{b}}.

\bibitem[Liu et~al.(2025)Liu, Liu, Liang, Li, Liu, Wang, Wan, ZHANG, and Ouyang]{NEURIPS2025_3a10c465}
Liu, J., Liu, G., Liang, J., Li, Y., Liu, J., Wang, X., Wan, P., ZHANG, D., and Ouyang, W.
\newblock Flow-{GRPO}: Training flow matching models via online {RL}.
\newblock In \emph{Advances in Neural Information Processing Systems}, volume 38, Main Conference, pp.\  40783--40818. Curran Associates, Inc., 2025.
\newblock \doi{10.52202/085713-1362}.

\bibitem[Liu et~al.(2026{\natexlab{c}})Liu, Chen, Li, Wang, Yang, Huang, YipinZhang, Huang, Cheng, and Yang]{ICLR2026_d4e8355b}
Liu, S., Chen, W., Li, W., Wang, Z., Yang, L., Huang, J., YipinZhang, Huang, Z., Cheng, Z., and Yang, H.
\newblock {BridgeDrive}: Diffusion bridge policy for closed-loop trajectory planning in autonomous driving.
\newblock In \emph{International Conference on Learning Representations}, volume 2026, pp.\  130989--131009, 2026{\natexlab{c}}.

\bibitem[Mao et~al.(2019)Mao, Venkatakrishnan, Schwarzkopf, and Alizadeh]{mao2018variance}
Mao, H., Venkatakrishnan, S.~B., Schwarzkopf, M., and Alizadeh, M.
\newblock Variance reduction for reinforcement learning in input-driven environments.
\newblock In \emph{International Conference on Learning Representations}, 2019.

\bibitem[Mesnard et~al.(2021)Mesnard, Weber, Viola, Thakoor, Saade, Harutyunyan, Dabney, Stepleton, Heess, Guez, Moulines, Hutter, Buesing, and Munos]{pmlr-v139-mesnard21a}
Mesnard, T., Weber, T., Viola, F., Thakoor, S., Saade, A., Harutyunyan, A., Dabney, W., Stepleton, T.~S., Heess, N., Guez, A., Moulines, E., Hutter, M., Buesing, L., and Munos, R.
\newblock Counterfactual credit assignment in model-free reinforcement learning.
\newblock In \emph{Proceedings of the 38th International Conference on Machine Learning}, volume 139 of \emph{Proceedings of Machine Learning Research}, pp.\  7654--7664. PMLR, 18--24 Jul 2021.

\bibitem[Nguyen et~al.(2026)Nguyen, Fauth, Jaeger, Dauner, Igl, Geiger, and Chitta]{nguyen2026lead}
Nguyen, L., Fauth, M., Jaeger, B., Dauner, D., Igl, M., Geiger, A., and Chitta, K.
\newblock {LEAD}: Minimizing learner-expert asymmetry in end-to-end driving.
\newblock In \emph{Conference on Computer Vision and Pattern Recognition 2026}, 2026.

\bibitem[Ni et~al.(2026)Ni, Zhao, Wang, Zhu, Qin, Chen, Jia, Huang, and Mei]{10.1007/978-3-032-37356-4_37}
Ni, C., Zhao, G., Wang, X., Zhu, Z., Qin, W., Chen, X., Jia, G., Huang, G., and Mei, W.
\newblock {ReconDreamer}-{RL}: Enhancing reinforcement learning via diffusion-based reconstruction.
\newblock In \emph{Computer Vision -- ECCV 2026}, pp.\  677--696, Cham, 2026. Springer Nature Switzerland.
\newblock ISBN 978-3-032-37356-4.

\bibitem[Noguchi \& Yamamoto(2026)Noguchi and Yamamoto]{11698071}
Noguchi, C. and Yamamoto, T.
\newblock { Pseudo-Expert Regularized Offline RL for End-to-End Autonomous Driving in Photorealistic Closed-Loop Environments }.
\newblock In \emph{2026 IEEE/CVF Conference on Computer Vision and Pattern Recognition- FINDINGS Track (CVPRF)}, pp.\  1096--1105, Los Alamitos, CA, USA, June 2026. IEEE Computer Society.
\newblock \doi{10.1109/CVPRF71909.2026.00110}.

\bibitem[Nota et~al.(2021)Nota, Thomas, and Silva]{pmlr-v139-nota21a}
Nota, C., Thomas, P., and Silva, B. C.~D.
\newblock Posterior value functions: Hindsight baselines for policy gradient methods.
\newblock In \emph{Proceedings of the 38th International Conference on Machine Learning}, volume 139 of \emph{Proceedings of Machine Learning Research}, pp.\  8238--8247. PMLR, 18--24 Jul 2021.

\bibitem[NVIDIA et~al.(2026)NVIDIA, Wang, Luo, Bai, Cao, Che, Chen, Chen, Diamond, Ding, Ding, Feng, Heinrich, Huang, Karkus, Li, Li, Lin, Liu, Liu, Liu, Liu, Lu, Mao, Molchanov, Pavao, Peng, Ranzinger, Schmerling, Shen, Shi, Tariq, Tian, Wekel, Weng, Xiao, Yang, Yang, You, Zeng, Zhang, Ivanovic, and Pavone]{nvidia2026alpamayor1bridgingreasoningaction}
NVIDIA, Wang, Y., Luo, W., Bai, J., Cao, Y., Che, T., Chen, K., Chen, Y., Diamond, J., Ding, Y., Ding, W., Feng, L., Heinrich, G., Huang, J., Karkus, P., Li, B., Li, P., Lin, T.-Y., Liu, D., Liu, M.-Y., Liu, L., Liu, Z., Lu, J., Mao, Y., Molchanov, P., Pavao, L., Peng, Z., Ranzinger, M., Schmerling, E., Shen, S., Shi, Y., Tariq, S., Tian, R., Wekel, T., Weng, X., Xiao, T., Yang, E., Yang, X., You, Y., Zeng, X., Zhang, W., Ivanovic, B., and Pavone, M.
\newblock Alpamayo-r1: Bridging reasoning and action prediction for generalizable autonomous driving in the long tail.
\newblock arXiv preprint arXiv:2511.00088, 2026.

\bibitem[Pan et~al.(2025)Pan, Wang, Neubig, Jaitly, Ji, Suhr, and Zhang]{pmlr-v267-pan25g}
Pan, J., Wang, X., Neubig, G., Jaitly, N., Ji, H., Suhr, A., and Zhang, Y.
\newblock Training software engineering agents and verifiers with {SWE}-gym.
\newblock In \emph{Proceedings of the 42nd International Conference on Machine Learning}, volume 267 of \emph{Proceedings of Machine Learning Research}, pp.\  47717--47737. PMLR, 13--19 Jul 2025.

\bibitem[Papyan et~al.(2020)Papyan, Han, and Donoho]{papyan2020prevalence}
Papyan, V., Han, X.~Y., and Donoho, D.~L.
\newblock Prevalence of neural collapse during the terminal phase of deep learning training.
\newblock \emph{Proceedings of the National Academy of Sciences}, 117\penalty0 (40):\penalty0 24652--24663, 2020.
\newblock \doi{10.1073/pnas.2015509117}.

\bibitem[Pinto et~al.(2018)Pinto, Andrychowicz, Welinder, Zaremba, and Abbeel]{Pinto-RSS-18}
Pinto, L., Andrychowicz, M., Welinder, P., Zaremba, W., and Abbeel, P.
\newblock Asymmetric actor critic for image-based robot learning.
\newblock In \emph{Proceedings of Robotics: Science and Systems}, Pittsburgh, Pennsylvania, June 2018.
\newblock \doi{10.15607/RSS.2018.XIV.008}.

\bibitem[Rawal et~al.(2026)Rawal, Gupta, Hu, and Zhan]{rawal2026nord}
Rawal, I., Gupta, S., Hu, Y., and Zhan, W.
\newblock No{RD}: A data-efficient vision-language-action model that drives without reasoning.
\newblock In \emph{Conference on Computer Vision and Pattern Recognition 2026}, 2026.

\bibitem[Renz et~al.(2025)Renz, Chen, Arani, and Sinavski]{11094118}
Renz, K., Chen, L., Arani, E., and Sinavski, O.
\newblock {SimLingo}: Vision-only closed-loop autonomous driving with language-action alignment.
\newblock In \emph{2025 IEEE/CVF Conference on Computer Vision and Pattern Recognition (CVPR)}, pp.\  11993--12003, 2025.
\newblock \doi{10.1109/CVPR52734.2025.01120}.

\bibitem[Rowe et~al.(2026)Rowe, Girgis, de~Schaetzen, Cornelisse, Grandhi, Heide, Vinitsky, Pal, and Paull]{rowe2026scalingselfplayendtoenddriving}
Rowe, L., Girgis, R., de~Schaetzen, R., Cornelisse, D., Grandhi, A., Heide, F., Vinitsky, E., Pal, C., and Paull, L.
\newblock Scaling self-play for end-to-end driving.
\newblock arXiv preprint arXiv:2606.19641, 2026.

\bibitem[Salimans \& Chen(2018)Salimans and Chen]{salimans2018learning}
Salimans, T. and Chen, R.
\newblock Learning montezuma's revenge from a single demonstration.
\newblock \emph{arXiv preprint arXiv:1812.03381}, 2018.

\bibitem[Schulman et~al.(2016)Schulman, Moritz, Levine, Jordan, and Abbeel]{schulman2016gae}
Schulman, J., Moritz, P., Levine, S., Jordan, M.~I., and Abbeel, P.
\newblock High-dimensional continuous control using generalized advantage estimation.
\newblock In \emph{International Conference on Learning Representations}, 2016.

\bibitem[Schulman et~al.(2017)Schulman, Wolski, Dhariwal, Radford, and Klimov]{schulman2017proximalpolicyoptimizationalgorithms}
Schulman, J., Wolski, F., Dhariwal, P., Radford, A., and Klimov, O.
\newblock Proximal policy optimization algorithms.
\newblock arXiv preprint arXiv:1707.06347, 2017.

\bibitem[Shang et~al.(2025)Shang, Chen, Wang, Li, and Zhang]{shang2025drivedpo}
Shang, S., Chen, Y., Wang, Y., Li, Y., and Zhang, Z.
\newblock Drive{DPO}: Policy learning via safety {DPO} for end-to-end autonomous driving.
\newblock In \emph{The Thirty-ninth Annual Conference on Neural Information Processing Systems}, 2025.

\bibitem[Shao et~al.(2024)Shao, Wang, Zhu, Xu, Song, Bi, Zhang, Zhang, Li, Wu, et~al.]{shao2024deepseekmath}
Shao, Z., Wang, P., Zhu, Q., Xu, R., Song, J., Bi, X., Zhang, H., Zhang, M., Li, Y., Wu, Y., et~al.
\newblock Deepseekmath: Pushing the limits of mathematical reasoning in open language models.
\newblock \emph{arXiv preprint arXiv:2402.03300}, 2024.

\bibitem[Shen et~al.(2026)Shen, Du, Guo, Luo, Peng, Zhou, Luo, and Li]{shen2026plan}
Shen, Z., Du, J., Guo, Z., Luo, H., Peng, L., Zhou, J.~T., Luo, H., and Li, T.
\newblock Plan in sandbox, navigate in open worlds: Learning physics-grounded abstracted experience for embodied navigation.
\newblock In \emph{Forty-third International Conference on Machine Learning}, 2026.

\bibitem[Shi et~al.(2026)Shi, Cai, Ghavamzadeh, and Porikli]{shi2026clearclosedloopreinforcementlearning}
Shi, Y., Cai, H., Ghavamzadeh, M., and Porikli, F.
\newblock {CLEAR}: Closed-loop reinforcement learning at scale for end-to-end autonomous driving.
\newblock arXiv preprint arXiv:2607.02841, 2026.

\bibitem[Sima et~al.(2024)Sima, Renz, Chitta, Chen, Zhang, Xie, Bei{\ss}wenger, Luo, Geiger, and Li]{10.1007/978-3-031-72943-0_15}
Sima, C., Renz, K., Chitta, K., Chen, L., Zhang, H., Xie, C., Bei{\ss}wenger, J., Luo, P., Geiger, A., and Li, H.
\newblock {DriveLM}: Driving with graph visual question answering.
\newblock In \emph{Computer Vision -- ECCV 2024}, pp.\  256--274, Cham, 2024. Springer Nature Switzerland.
\newblock ISBN 978-3-031-72943-0.

\bibitem[Song et~al.(2026)Song, Liu, Pan, Liao, Guo, Yang, Zhang, Xu, Jia, and Luo]{11585933}
Song, Z., Liu, L., Pan, H., Liao, B., Guo, M., Yang, L., Zhang, Y., Xu, S., Jia, C., and Luo, Y.
\newblock {DIVER}: Reinforced diffusion breaks imitation bottlenecks in end-to-end autonomous driving.
\newblock \emph{IEEE Transactions on Pattern Analysis and Machine Intelligence}, 48\penalty0 (11):\penalty0 13856--13872, 2026.
\newblock \doi{10.1109/TPAMI.2026.3708096}.

\bibitem[Sun et~al.(2026{\natexlab{a}})Sun, Xue, Long, Liu, Hu, Zheng, and Sebe]{sun2026risk}
Sun, J., Xue, F., Long, T., Liu, C., Hu, J.-F., Zheng, W.-S., and Sebe, N.
\newblock Risk-aware world model predictive control for generalizable end-to-end autonomous driving.
\newblock \emph{arXiv preprint arXiv:2602.23259}, 2026{\natexlab{a}}.

\bibitem[Sun et~al.(2025)Sun, Lin, Shi, Zhang, Wu, and Zheng]{11128800}
Sun, W., Lin, X., Shi, Y., Zhang, C., Wu, H., and Zheng, S.
\newblock {SparseDrive}: End-to-end autonomous driving via sparse scene representation.
\newblock In \emph{2025 IEEE International Conference on Robotics and Automation (ICRA)}, pp.\  8795--8801, 2025.

\bibitem[Sun et~al.(2026{\natexlab{b}})Sun, Lin, Chen, Pei, Li, Shi, and Zheng]{10.1007/978-3-032-37362-5_24}
Sun, W., Lin, X., Chen, K., Pei, Z., Li, X., Shi, Y., and Zheng, S.
\newblock {SparseDriveV2}: Scoring is all you need for end-to-end autonomous driving.
\newblock In \emph{Computer Vision -- ECCV 2026}, pp.\  446--463, Cham, 2026{\natexlab{b}}. Springer Nature Switzerland.
\newblock ISBN 978-3-032-37362-5.

\bibitem[Tang et~al.(2025)Tang, Xu, Meng, and Cheng]{11445254}
Tang, Y., Xu, Z., Meng, Z., and Cheng, E.
\newblock {HiP}-{AD}: Hierarchical and multi-granularity planning with deformable attention for autonomous driving in a single decoder.
\newblock In \emph{2025 IEEE/CVF International Conference on Computer Vision (ICCV)}, pp.\  25605--25615, 2025.
\newblock \doi{10.1109/ICCV51701.2025.02375}.

\bibitem[Tian et~al.(2026)Tian, Li, Liu, Yang, Qiu, Li, Wang, Gao, Zhang, Wang, Ye, Chen, and Li]{Tian_2026_CVPR}
Tian, H., Li, T., Liu, H., Yang, J., Qiu, Y., Li, G., Wang, J., Gao, Y., Zhang, Z., Wang, L., Ye, H., Chen, L., and Li, H.
\newblock {SimScale}: Learning to drive via real-world simulation at scale.
\newblock In \emph{Proceedings of the IEEE/CVF Conference on Computer Vision and Pattern Recognition (CVPR)}, pp.\  36365--36374, June 2026.

\bibitem[Uchendu et~al.(2023)Uchendu, Xiao, Lu, Zhu, Yan, Simon, Bennice, Fu, Ma, Jiao, Levine, and Hausman]{pmlr-v202-uchendu23a}
Uchendu, I., Xiao, T., Lu, Y., Zhu, B., Yan, M., Simon, J., Bennice, M., Fu, C., Ma, C., Jiao, J., Levine, S., and Hausman, K.
\newblock Jump-start reinforcement learning.
\newblock In \emph{Proceedings of the 40th International Conference on Machine Learning}, volume 202 of \emph{Proceedings of Machine Learning Research}, pp.\  34556--34583. PMLR, 23--29 Jul 2023.

\bibitem[Wang et~al.(2025)Wang, Fan, Wang, Chen, and Zhang]{wang2025freevs}
Wang, Q., Fan, L., Wang, Y., Chen, Y., and Zhang, Z.
\newblock Free{VS}: Generative view synthesis on free driving trajectory.
\newblock In \emph{The Thirteenth International Conference on Learning Representations}, 2025.

\bibitem[Wang et~al.(2024)Wang, Zhu, Huang, Chen, Zhu, and Lu]{10.1007/978-3-031-73195-2_4}
Wang, X., Zhu, Z., Huang, G., Chen, X., Zhu, J., and Lu, J.
\newblock {DriveDreamer}: Towards real-world-drive world models for autonomous driving.
\newblock In \emph{Computer Vision -- ECCV 2024}, pp.\  55--72, Cham, 2024. Springer Nature Switzerland.
\newblock ISBN 978-3-031-73195-2.

\bibitem[Wang et~al.(2026)Wang, Li, Shan, Mao, Huang, Chen, Liang, Yu, and Lv]{wang2026planningdifferentiablecontrolintheloopendtoend}
Wang, Z., Li, Z., Shan, Z., Mao, Z., Huang, Q., Chen, Z., Liang, J., Yu, H., and Lv, C.
\newblock Beyond planning: Differentiable control-in-the-loop end-to-end autonomous driving.
\newblock arXiv preprint arXiv:2610.18167, 2026.

\bibitem[Wolpert(1992)]{wolpert1992stacked}
Wolpert, D.~H.
\newblock Stacked generalization.
\newblock \emph{Neural networks}, 5\penalty0 (2):\penalty0 241--259, 1992.

\bibitem[Wu et~al.(2026)Wu, Rangesh, Li, Chang, Lee, Bonab, Wang, and Zhan]{wu2026terrazeroproceduraldrivingsimulation}
Wu, Z., Rangesh, A., Li, W., Chang, W.-J., Lee, Z., Bonab, S., Wang, T., and Zhan, W.
\newblock {TerraZero}: Procedural driving simulation for zero-demonstration self-play at scale.
\newblock arXiv preprint arXiv:2607.13028, 2026.

\bibitem[Xi et~al.(2024)Xi, Chen, Hong, Jin, Zheng, He, Ding, Liu, Guo, Wang, Guo, Shen, Fan, Zhou, Dou, Wang, Zhang, peng sun, Gui, Zhang, and Huang]{xi2024training}
Xi, Z., Chen, W., Hong, B., Jin, S., Zheng, R., He, W., Ding, Y., Liu, S., Guo, X., Wang, J., Guo, H., Shen, W., Fan, X., Zhou, Y., Dou, S., Wang, X., Zhang, X., peng sun, Gui, T., Zhang, Q., and Huang, X.
\newblock Training large language models for reasoning through reverse curriculum reinforcement learning.
\newblock In \emph{Forty-first International Conference on Machine Learning}, 2024.

\bibitem[Xiong et~al.(2026{\natexlab{a}})Xiong, Li, Wu, Rangesh, Bonde, Hall, Tang, Hu, and Zhan]{xiong2026terratransferdemonstrationfreeendtoendplanner}
Xiong, Z., Li, W., Wu, Z., Rangesh, A., Bonde, S., Hall, G., Tang, C., Hu, Y., and Zhan, W.
\newblock {TerraTransfer++}: Demonstration-free end-to-end planner.
\newblock arXiv preprint arXiv:2610.30319, 2026{\natexlab{a}}.

\bibitem[Xiong et~al.(2026{\natexlab{b}})Xiong, Li, Wu, Rangesh, Bonde, Hall, Tang, Hu, and Zhan]{xiong2026terratransferlearningendtoenddriving}
Xiong, Z., Li, W., Wu, Z., Rangesh, A., Bonde, S., Hall, G., Tang, C., Hu, Y., and Zhan, W.
\newblock {TerraTransfer}: Learning end-to-end driving policies without expert demonstrations.
\newblock arXiv preprint arXiv:2606.17386, 2026{\natexlab{b}}.

\bibitem[Yan et~al.(2026)Yan, Tang, Gui, Li, Zheng, Huang, Kong, Han, Zhou, Zhang, Zhan, Zhan, Xu, and Shen]{11697912}
Yan, T., Tang, T., Gui, X., Li, Y., Zheng, J., Huang, W., Kong, L., Han, W., Zhou, X., Zhang, X., Zhan, Y., Zhan, K., Xu, C.-z., and Shen, J.
\newblock { AD-R1: Closed-Loop Reinforcement Learning for End-to-End Autonomous Driving with Impartial World Models }.
\newblock In \emph{2026 IEEE/CVF Conference on Computer Vision and Pattern Recognition- FINDINGS Track (CVPRF)}, pp.\  1085--1095, Los Alamitos, CA, USA, June 2026. IEEE Computer Society.
\newblock \doi{10.1109/CVPRF71909.2026.00109}.

\bibitem[Yang et~al.(2025{\natexlab{a}})Yang, Chitta, Gao, Chen, Shao, Jia, Li, Geiger, Yue, and Chen]{NEURIPS2025_f502981c}
Yang, J., Chitta, K., Gao, S., Chen, L., Shao, Y., Jia, X., Li, H., Geiger, A., Yue, X., and Chen, L.
\newblock {ReSim}: Reliable world simulation for autonomous driving.
\newblock In \emph{Advances in Neural Information Processing Systems}, volume 38, Main Conference, pp.\  167710--167741. Curran Associates, Inc., 2025{\natexlab{a}}.
\newblock \doi{10.52202/085713-5591}.

\bibitem[Yang et~al.(2026{\natexlab{a}})Yang, Lu, Xia, Han, Gao, Zhang, Zhan, Lang, Zheng, and Zhang]{Yang_Lu_Xia_Han_Gao_Zhang_Zhan_Lang_Zheng_Zhang_2026}
Yang, P., Lu, B., Xia, Z., Han, C., Gao, Y., Zhang, T., Zhan, K., Lang, X., Zheng, Y., and Zhang, Q.
\newblock {WorldRFT}: Latent world model planning with reinforcement fine-tuning for autonomous driving.
\newblock \emph{Proceedings of the AAAI Conference on Artificial Intelligence}, 40\penalty0 (14):\penalty0 11649–11657, Mar. 2026{\natexlab{a}}.
\newblock \doi{10.1609/aaai.v40i14.38149}.

\bibitem[Yang et~al.(2026{\natexlab{b}})Yang, Zheng, Qian, Xing, Zhang, Wang, Zhang, Guo, Xia, Chen, Han, Xu, Pan, and Zhao]{yang2026dreameradefficientreinforcementlearning}
Yang, P., Zheng, Y., Qian, D., Xing, Z., Zhang, Q., Wang, L., Zhang, Y., Guo, S., Xia, Z., Chen, Q., Han, J., Xu, L., Pan, Y., and Zhao, D.
\newblock {DreamerAD}: Efficient reinforcement learning via latent world model for autonomous driving.
\newblock arXiv preprint arXiv:2603.24587, 2026{\natexlab{b}}.

\bibitem[Yang et~al.(2025{\natexlab{b}})Yang, Jia, Li, Yang, Yao, and Yan]{NEURIPS2025_c2915bc5}
Yang, Z., Jia, X., Li, Q., Yang, X., Yao, M., and Yan, J.
\newblock {Raw2Drive}: Reinforcement learning with aligned world models for end-to-end autonomous driving (in {CARLA} v2).
\newblock In \emph{Advances in Neural Information Processing Systems}, volume 38, Main Conference, pp.\  134122--134147. Curran Associates, Inc., 2025{\natexlab{b}}.
\newblock \doi{10.52202/085713-4471}.

\bibitem[Yasarla et~al.(2026{\natexlab{a}})Yasarla, Hegde, Cheng, Han, Shi, MeysamSadeghi, Ackermann, Liu, Desai, Porikli, Ghavamzadeh, and Cai]{yasarla2026maple}
Yasarla, R., Hegde, D., Cheng, H.-P., Han, S., Shi, Y., MeysamSadeghi, Ackermann, H., Liu, L., Desai, P., Porikli, F., Ghavamzadeh, M., and Cai, H.
\newblock {MAPLE}: Latent multi-agent play for end-to-end autonomous driving.
\newblock In \emph{The Fortieth Annual Conference on Neural Information Processing Systems}, 2026{\natexlab{a}}.

\bibitem[Yasarla et~al.(2026{\natexlab{b}})Yasarla, Hegde, Han, Cheng, Shi, MeysamSadeghi, Mahajan, Bhattacharyya, Liu, Garrepalli, Svantesson, Ghavamzadeh, Porikli, and Cai]{yasarla2026generative}
Yasarla, R., Hegde, D., Han, S., Cheng, H.-P., Shi, Y., MeysamSadeghi, Mahajan, S., Bhattacharyya, A., Liu, L., Garrepalli, R., Svantesson, T., Ghavamzadeh, M., Porikli, F., and Cai, H.
\newblock Generative scenario rollouts for end-to-end autonomous driving.
\newblock In \emph{The Fortieth Annual Conference on Neural Information Processing Systems}, 2026{\natexlab{b}}.

\bibitem[Yin et~al.(2026{\natexlab{a}})Yin, Ju, Guo, and Cheng]{Yin_Ju_Guo_Cheng_2026}
Yin, L., Ju, R., Guo, G., and Cheng, E.
\newblock {DiffRefiner}: Coarse to fine trajectory planning via diffusion refinement with semantic interaction for end to end autonomous driving.
\newblock \emph{Proceedings of the AAAI Conference on Artificial Intelligence}, 40\penalty0 (14):\penalty0 12009–12017, Mar. 2026{\natexlab{a}}.
\newblock \doi{10.1609/aaai.v40i14.38189}.

\bibitem[Yin et~al.(2026{\natexlab{b}})Yin, Ramzi, Lafon, Charraut, Bares, Xu, Éloi Zablocki, Boulch, Buhet, Bursuc, and Cord]{yin2026picturaperspectiveviewselfplayscale}
Yin, Y., Ramzi, E., Lafon, M., Charraut, V., Bares, V., Xu, Y., Éloi Zablocki, Boulch, A., Buhet, T., Bursuc, A., and Cord, M.
\newblock Pictura: Perspective-view self-play at scale for driving.
\newblock arXiv preprint arXiv:2607.26005, 2026{\natexlab{b}}.

\bibitem[Yin et~al.(2027)Yin, Lin, Zeng, Hu, Tian, and Zhou]{11792577}
Yin, Z., Lin, Z., Zeng, J., Hu, R., Tian, Y., and Zhou, Y.
\newblock {I2R}-{AD}: Imitation learning-assisted closed-loop reinforcement learning for end-to-end autonomous driving.
\newblock \emph{IEEE Robotics and Automation Letters}, 12\penalty0 (1):\penalty0 318--325, 2027.
\newblock \doi{10.1109/LRA.2026.3752303}.

\bibitem[Zhang et~al.(2025{\natexlab{a}})Zhang, Liang, Guo, Lu, Wang, Xiong, Miao, and Wang]{11093346}
Zhang, D., Liang, J., Guo, K., Lu, S., Wang, Q., Xiong, R., Miao, Z., and Wang, Y.
\newblock {CarPlanner}: Consistent auto-regressive trajectory planning for large-scale reinforcement learning in autonomous driving.
\newblock In \emph{2025 IEEE/CVF Conference on Computer Vision and Pattern Recognition (CVPR)}, pp.\  17239--17248, 2025{\natexlab{a}}.
\newblock \doi{10.1109/CVPR52734.2025.01607}.

\bibitem[Zhang et~al.(2025{\natexlab{b}})Zhang, Tang, Hu, Pan, Guo, Liu, Huang, Yuan, Zhang, Long, Cao, and Yin]{11445740}
Zhang, K., Tang, Z., Hu, X., Pan, X., Guo, X., Liu, Y., Huang, J., Yuan, L., Zhang, Q., Long, X.-X., Cao, X., and Yin, W.
\newblock Epona: Autoregressive diffusion world model for autonomous driving.
\newblock In \emph{2025 IEEE/CVF International Conference on Computer Vision (ICCV)}, pp.\  27220--27230, 2025{\natexlab{b}}.

\bibitem[Zhang et~al.(2026)Zhang, Yuan, Wu, Chang, Cai, Zeng, Shi, Wang, Zhang, and Xu]{Zhang_2026_CVPR}
Zhang, L., Yuan, Y., Wu, C., Chang, X., Cai, X., Zeng, S., Shi, L., Wang, S., Zhang, H., and Xu, M.
\newblock {MindDriver}: Introducing progressive multimodal reasoning for autonomous driving.
\newblock In \emph{Proceedings of the IEEE/CVF Conference on Computer Vision and Pattern Recognition (CVPR)}, pp.\  17831--17841, June 2026.

\bibitem[Zheng et~al.(2026)Zheng, Yang, Chen, Peng, Tang, Liu, Chen, and Gong]{zheng2026coirlad}
Zheng, X., Yang, Z., Chen, Y., Peng, Y., Tang, Y., Liu, G., Chen, B., and Gong, J.
\newblock Co{IRL}-{AD}: Collaborative-competitive imitation-reinforcement learning in latent world models for autonomous driving.
\newblock In \emph{Forty-third International Conference on Machine Learning}, 2026.

\bibitem[Zhong et~al.(2026)Zhong, Sicking, Hueger, and Gottschalk]{zhong2026rogdaggerrolloutguidedposttrainingendtoend}
Zhong, L., Sicking, J., Hueger, F., and Gottschalk, H.
\newblock {RoG}-{DAgger}: Rollout-guided post-training for end-to-end driving.
\newblock arXiv preprint arXiv:2608.24525, 2026.

\bibitem[Zhou et~al.(2026)Zhou, Lin, Wang, Lu, Bai, Liu, Wang, Geiger, and Liao]{11314796}
Zhou, H., Lin, L., Wang, J., Lu, Y., Bai, D., Liu, B., Wang, Y., Geiger, A., and Liao, Y.
\newblock {HUGSIM}: A real-time, photo-realistic and closed-loop simulator for autonomous driving.
\newblock \emph{IEEE Transactions on Pattern Analysis and Machine Intelligence}, 48\penalty0 (4):\penalty0 4673--4691, 2026.
\newblock \doi{10.1109/TPAMI.2025.3647952}.

\bibitem[Zhou et~al.(2025)Zhou, Cai, Zhao, Zhang, Huang, Zhou, and Ma]{NEURIPS2025_2843fccc}
Zhou, Z., Cai, T., Zhao, S., Zhang, Y., Huang, Z., Zhou, B., and Ma, J.
\newblock {AutoVLA}: A vision-language-action model for end-to-end autonomous driving with adaptive reasoning and reinforcement fine-tuning.
\newblock In \emph{Advances in Neural Information Processing Systems}, volume 38, Main Conference, pp.\  27920--27956. Curran Associates, Inc., 2025.
\newblock \doi{10.52202/085713-0942}.

\bibitem[Zimmerlin et~al.(2024)Zimmerlin, Beißwenger, Jaeger, Geiger, and Chitta]{zimmerlin2024hiddenbiasesendtoenddriving}
Zimmerlin, J., Beißwenger, J., Jaeger, B., Geiger, A., and Chitta, K.
\newblock Hidden biases of end-to-end driving datasets.
\newblock arXiv preprint arXiv:2412.09602, 2024.

\bibitem[Zou et~al.(2025)Zou, Chen, Liao, Zheng, Song, Zhang, Zhang, Liu, and Wang]{zou2025diffusiondrivev2reinforcementlearningconstrainedtruncated}
Zou, J., Chen, S., Liao, B., Zheng, Z., Song, Y., Zhang, L., Zhang, Q., Liu, W., and Wang, X.
\newblock {DiffusionDriveV2}: Reinforcement learning-constrained truncated diffusion modeling in end-to-end autonomous driving.
\newblock arXiv preprint arXiv:2512.07745, 2025.

\end{thebibliography}
\bibliographystyle{icml2026}

\newpage
\appendix
\onecolumn
\renewcommand{\topfraction}{0.95}
\renewcommand{\bottomfraction}{0.95}
\renewcommand{\textfraction}{0.05}
\renewcommand{\floatpagefraction}{0.9}
\setcounter{topnumber}{4}
\setcounter{bottomnumber}{4}
\setcounter{totalnumber}{8}
\makeatletter
\setlength{\@fptop}{0pt}
\setlength{\@fpbot}{0pt plus 1fil}
\makeatother
\counterwithin*{table}{section}
\counterwithin*{figure}{section}
\counterwithin*{algorithm}{section}
\renewcommand{\thetable}{\thesection\arabic{table}}
\renewcommand{\thefigure}{\thesection\arabic{figure}}
\renewcommand{\thealgorithm}{\thesection\arabic{algorithm}}
\renewcommand{\theHtable}{\thesection.\arabic{table}}
\renewcommand{\theHfigure}{\thesection.\arabic{figure}}
\renewcommand{\theHalgorithm}{\thesection.\arabic{algorithm}}

\FloatBarrier
\section{Theory: Proofs and Estimators}
\label{app:theory}

This section expands \cref{sec:formulation,sec:dmr}. Throughout, $t$ counts
decision steps; a policy $\pi(a\mid o_t)$ acts on the current observation; and
the discounted occupancy of a start distribution $\mu$ under $\pi$ is
$d^\pi_\mu(s)=(1-\gamma)\sum_{t\ge0}\gamma^t\Prob(s_t=s\mid s_0\sim\mu,\pi)$.
Terminal states are absorbing with zero reward. $\TV(p,q)=\sup_A|p(A)-q(A)|\in[0,1]$,
and for any bounded $f$ we use
$|\E_p f-\E_q f|\le\TV(p,q)\,(\sup f-\inf f)$. \citet{cappe2005inference} define the total-variation norm on $[0,2]$; bounds
taken from their convention are halved accordingly.

\subsection{Lemma~\ref{lem:gap}: surrogate gap}
\label{app:lemma1}

The lemma is the simulation lemma \citep{10.1023/A:1017984413808} with an
observation channel and a reward error added. We use it only to identify which
errors the sandbox must control. $\epsilon_T$ and $\epsilon_O$ are suprema of
total variation over $\Sval$ that we do not measure, so the bound has no
numerical value here; the audit (\cref{app:audit}) measures proxies on visited
states.

\textbf{Lemma~\ref{lem:gap} (restated).} \emph{Let $|r|,|\hat r|\le\Rmax$. For
every policy $\pi(a_t\mid o_t)$ and episodes that stay in $\Sval$,
$|J_M(\pi)-J_\Sigma^{d_0}(\pi)|\le\epsilon_r/(1-\gamma)+2\Rmax(\gamma\epsilon_T+\epsilon_O)/(1-\gamma)^2$.}

\emph{Proof.} Fix $\pi$. At deployment, the policy induces a Markov chain on
$\mathcal{S}$ with kernel $P(s'\mid s)=\sum_o G(o\mid s)\sum_a\pi(a\mid
o)\,T(s'\mid s,a)$ and expected reward $r_\pi(s)=\sum_o G(o\mid s)\sum_a
\pi(a\mid o)\,r(s,a)$; the sandbox chain $\hat P,\hat r_\pi$ is defined with
$\hat G,\hat T,\hat r$. For $s\in\Sval$,
$|r_\pi(s)-\hat r_\pi(s)|\le 2\Rmax\epsilon_O+\epsilon_r$, because
$\sum_a\pi(a\mid o)r(s,a)$ ranges over an interval of length $2\Rmax$, and
$\TV(P(\cdot\mid s),\hat P(\cdot\mid s))\le\epsilon_O+\epsilon_T$. The values
satisfy $V=r_\pi+\gamma PV$ and $\hat V=\hat r_\pi+\gamma\hat P\hat V$, so
\begin{equation*}
  V-\hat V=(r_\pi-\hat r_\pi)+\gamma P(V-\hat V)+\gamma(P-\hat P)\hat V .
\end{equation*}
Since $\sup\hat V-\inf\hat V\le 2\Rmax/(1-\gamma)$,
\begin{equation*}
  \|V-\hat V\|_\infty\le\frac{1}{1-\gamma}\Big(\epsilon_r+2\Rmax\epsilon_O
  +\frac{2\gamma\Rmax(\epsilon_T+\epsilon_O)}{1-\gamma}\Big)
  =\frac{\epsilon_r}{1-\gamma}+\frac{2\Rmax(\gamma\epsilon_T+\epsilon_O)}{(1-\gamma)^2},
\end{equation*}
and $|J_M(\pi)-J^{d_0}_\Sigma(\pi)|=|\E_{s_0\sim d_0}[V(s_0)-\hat V(s_0)]|$
is bounded by the same quantity. \hfill$\square$

\textbf{The observation term alone.} The proof bounds the observation error by
its total variation, but the value depends on it only through one scalar per
state. Let $\hat Q(s,a)=\hat r(s,a)+\gamma\sum_{s'}\hat T(s'\mid s,a)\hat V(s')$ and
$f_s(o)=\sum_a\pi(a\mid o)\hat Q(s,a)$. Exchanging first the world and then the
observation channel gives $V-\hat V=\gamma P(V-\hat V)+\Delta_{T,r}+\Delta_O$ with
$\Delta_O(s)=\sum_o\big(G(o\mid s)-\hat G(o\mid s)\big)f_s(o)$ and
$|\Delta_{T,r}(s)|\le\epsilon_r+2\gamma\Rmax\epsilon_T/(1-\gamma)$, hence
$|J_M(\pi)-J_\Sigma^{d_0}(\pi)|\le\big(\sup_s|\Delta_O(s)|+\sup_s|\Delta_{T,r}(s)|\big)/(1-\gamma)$,
which is \eqref{eq:percpost}. Since $f_s$ ranges over an interval of length at most
$2\Rmax/(1-\gamma)$, $|\Delta_O(s)|\le2\Rmax\epsilon_O/(1-\gamma)$ recovers the lemma.

The lemma assumes that $G$ and $\hat G$ draw an observation afresh at each
decision. When the residual $\xi$ persists across decisions, as in
AutoSandbox-T, the same argument applies to the augmented state $(s,\xi)$,
with $\epsilon_O$ measured on the augmented observation channel. It also
assumes the same decision period in both environments; at deployment the
policy is queried every $0.2\,\mathrm{s}$ rather than every $0.5\,\mathrm{s}$,
a difference the lemma does not cover.

\textbf{Leaving $\Sval$.} Let $\tau$ be the first decision step with
$s_\tau\notin\Sval$ and $q=\E[\gamma^\tau]$ under each process ($\gamma^\infty=0$).
Stopping an episode at $\tau$ changes its return by at most
$\gamma^\tau\Rmax/(1-\gamma)$. Mapping states outside $\Sval$ to a single absorbing state does not increase
total variation, so the two stopped processes still satisfy the bounds above.
Applying the lemma then gives
$|J_M(\pi)-J^{d_0}_\Sigma(\pi)|\le\epsilon_r/(1-\gamma)+2\Rmax(\gamma\epsilon_T+\epsilon_O)/(1-\gamma)^2+\Rmax(q_M+q_\Sigma)/(1-\gamma)$.
The truncation counts of \cref{tab:audit} estimate $q_\Sigma$. The seven
properties of \cref{sec:sandbox} constrain $\epsilon_T$, $\epsilon_O$ and
$\epsilon_r$.

\subsection{Proposition~\ref{prop:shift}: coverage and bias}
\label{app:prop1}

\textbf{Proposition~\ref{prop:shift} (restated).} \emph{Under matched starts,
$\TV(\Prob_\mu(\cdot\mid o),\Prob_d(\cdot\mid o))=\beta(o)\,\TV_\nu(o)$ with
$\beta(o)=w\Prob_\nu(o)/((1-w)\Prob_d(o)+w\Prob_\nu(o))$.}

\emph{Proof.} The discounted occupancy is linear in the start distribution, so
$\Prob_\mu(o,h)=(1-w)\Prob_{\mu_0}(o,h)+w\Prob_\nu(o,h)=(1-w)\Prob_d(o,h)+w\Prob_\nu(o,h)$
by matched starts. Dividing by $\Prob_\mu(o)=(1-w)\Prob_d(o)+w\Prob_\nu(o)$ gives
$\Prob_\mu(h\mid o)=(1-\beta(o))\Prob_d(h\mid o)+\beta(o)\Prob_\nu(h\mid o)$,
hence $\Prob_\mu(\cdot\mid o)-\Prob_d(\cdot\mid o)=\beta(o)\big(\Prob_\nu(\cdot\mid o)-\Prob_d(\cdot\mid o)\big)$,
and taking total variation proves the claim. \hfill$\square$

\textbf{When starts do not match.} Matched starts hold only approximately: log
starts have the largest weighted shift of all sources with the fine bins of
\cref{tab:t1}. Without
the assumption, log starts enter as one more shifted source. With
$\beta_0(o)=(1-w)\Prob_{\mu_0}(o)/\Prob_\mu(o)$ and $\beta(o)$ computed with
$\Prob_{\mu_0}$ in place of $\Prob_d$, the same argument gives
$\TV(\Prob_\mu(\cdot\mid o),\Prob_d(\cdot\mid o))\le\beta(o)\TV_\nu(o)+\beta_0(o)\TV(\Prob_{\mu_0}(\cdot\mid o),\Prob_d(\cdot\mid o))$,
and Proposition~\ref{prop:bound}(i) holds with this sum in place of
$\beta(o)\TV_\nu(o)$.

\textbf{Several start sources.} The scheduler draws new episodes from log starts
$\mu_0$, the restart set $\nu$ and the failure buffer $L$ (continued episodes are
not new starts and leave the occupancy unchanged). With
$\mu=\sum_j w_j\mu_j$, $\mu_0$ matching deployment as above and
$\beta_j(o)=w_j\Prob_j(o)/\sum_k w_k\Prob_k(o)$ (with $\Prob_0=\Prob_d$), the
same argument gives
$\Prob_\mu(\cdot\mid o)-\Prob_d(\cdot\mid o)=\sum_{j\ne0}\beta_j(o)\big(\Prob_j(\cdot\mid o)-\Prob_d(\cdot\mid o)\big)$,
so $\TV(\Prob_\mu(\cdot\mid o),\Prob_d(\cdot\mid o))\le\sum_{j\ne0}\beta_j(o)\TV_j(o)$.
The failure buffer selects states by their outcome, a collision or a failure to
yield shortly afterwards, so its shift $\TV_L$ is not small by construction; it
is controlled by its share (one quarter of new episodes, \cref{tab:hyper}) and
measured in \cref{app:t1}.

\subsection{Proposition~\ref{prop:bound}: decision bias and its decay}
\label{app:prop2}

\textbf{Proposition~\ref{prop:bound} (restated).} \emph{Assume matched starts, bounded rewards, forgetting and $o=x$.
With $Q_d(o,a)=\E_d[Q^\pi(s,a)\mid o]$, $Q_\mu(o,a)=\E_\mu[Q^\pi(s,a)\mid o]$
and $a_\mu(o)\in\arg\max_aQ_\mu(o,a)$:
(i)~$\max_aQ_d(o,a)-Q_d(o,a_\mu(o))\le 4\Rmax\,\beta(o)\TV_\nu(o)\,[1/(1-\gamma\kappa)+\delta/(1-\gamma)]$;
(ii)~$m$ decisions after a restart, the expected reward differs from that after
a restart with $h$ redrawn from $\Prob_d(\cdot\mid o_0)$ by at most
$2\Rmax(\kappa^m+\delta)\,\E_{o_0\sim\nu}[\TV(\nu(\cdot\mid o_0),\Prob_d(\cdot\mid o_0))]$.}

\textbf{Why forgetting needs $\delta$.} Terminal states are absorbing with zero
reward. If the hidden part ends the episode from $(x,h)$ but not from $(x,h')$,
for example by a collision with an occluded agent, the later rewards differ for
good, however quickly the rest of $h$ is forgotten. $\kappa^m$ covers the part of
$h$ that is forgotten, and $\delta$ is an upper bound, over actions, policies and
$m$, on the difference in the probability that the episode has ended. The bias
therefore decays to a floor proportional to $\delta$ rather than to zero.
$\delta$ is largest where an occluded agent can cause a collision; we do not
estimate it.

\emph{Proof of (i).} $Q^\pi(s,a)$ is the expected return of taking $a$ in $s$
and following $\pi$ afterwards. By forgetting, applied to the first action $a$ and the subsequent policy $\pi$, two
states $(x,h)$ and $(x,h')$ yield expected rewards $m$ decisions later that
differ by at most $2\Rmax(\kappa^m+\delta)$, so
$|Q^\pi((x,h),a)-Q^\pi((x,h'),a)|\le\sum_m\gamma^m2\Rmax(\kappa^m+\delta)=2\Rmax[1/(1-\gamma\kappa)+\delta/(1-\gamma)]$.
Hence, for every $a$,
\begin{equation*}
  |Q_\mu(o,a)-Q_d(o,a)|=\Big|\sum_h\big(\Prob_\mu(h\mid o)-\Prob_d(h\mid o)\big)Q^\pi((x,h),a)\Big|
  \le2\Rmax\Big[\frac{1}{1-\gamma\kappa}+\frac{\delta}{1-\gamma}\Big]\beta(o)\TV_\nu(o)
\end{equation*}
by Proposition~\ref{prop:shift}. With $a^\star\in\arg\max_aQ_d(o,a)$ and
$Q_\mu(o,a^\star)\le Q_\mu(o,a_\mu(o))$,
$Q_d(o,a^\star)-Q_d(o,a_\mu)\le[Q_d(o,a^\star)-Q_\mu(o,a^\star)]+[Q_\mu(o,a_\mu)-Q_d(o,a_\mu)]$,
which is at most twice the bound above. \hfill$\square$

\emph{Proof of (ii).} Let $f_m(s)$ be the expected reward $m$ decisions after
starting in $s$ under $\pi$, and $\bar\nu(x,h)=\nu(x)\Prob_d(h\mid x)$. Then
$\E_\nu[r_m]-\E_{\bar\nu}[r_m]=\sum_x\nu(x)\sum_h\big(\nu(h\mid x)-\Prob_d(h\mid x)\big)f_m(x,h)$.
By forgetting, $f_m(x,\cdot)$ varies by at most $2\Rmax(\kappa^m+\delta)$ over $h$, so the
difference is at most
$2\Rmax(\kappa^m+\delta)\sum_x\nu(x)\TV(\nu(\cdot\mid x),\Prob_d(\cdot\mid x))$.
\hfill$\square$

\begin{acorollary}[Return of an improvement step]
  \label{cor:return}
  Assume the conditions of Proposition~\ref{prop:bound} and, in addition, that
  the deployment posterior
  $\Prob_d(h\mid o)$ is the same under $\pi$ and under the policy $\pi^+_\mu$
  that selects $a_\mu(o)$. Then
  \begin{equation*}
    J_M(\pi^+_\mu)-J_M(\pi)\ge\frac{1}{1-\gamma}\,\E_{o}\Big[\max_aA_d(o,a)\Big]
    -\frac{4\Rmax}{1-\gamma}\Big[\frac{1}{1-\gamma\kappa}+\frac{\delta}{1-\gamma}\Big]\E_o\big[\beta(o)\TV_\nu(o)\big],
  \end{equation*}
  where $A_d(o,a)=Q_d(o,a)-\E_{a'\sim\pi(\cdot\mid o)}Q_d(o,a')$ and $\E_o$ is
  over the deployment occupancy of $\pi^+_\mu$.
\end{acorollary}

\emph{Proof.} The performance difference lemma \citep{645531.656005} gives
$J_M(\pi^+_\mu)-J_M(\pi)=\frac{1}{1-\gamma}\E_{s\sim d^{\pi^+_\mu}_{d_0}}[A^\pi(s,a_\mu(o))]
=\frac{1}{1-\gamma}\E_o[A_d(o,a_\mu(o))]$, using the assumption to replace the
posterior under $\pi^+_\mu$ by $\Prob_d(h\mid o)$. Part~(i) bounds
$\max_aA_d(o,a)-A_d(o,a_\mu(o))$. \hfill$\square$

The first term is the improvement that the same step would achieve with
deployment posteriors; the second is the price of training posteriors. The
additional assumption holds when the hidden part, given the visible part, does
not depend on how the ego vehicle has driven; it is plausible for small policy
updates such as those that PPO's clipping enforces, and we do not prove it.

\textbf{Relation to restarts from demonstrations.} Restarts from
demonstrations mostly assume full observability
\citep{salimans2018learning,pmlr-v202-uchendu23a,xi2024training,11127813}, and
resampling hidden variables from the ground-truth posterior
\citep{NEURIPS2022_d3e2d61a} needs a posterior model; DMR-PPO needs none,
because Proposition~\ref{prop:bound} bounds the bias that selecting on $h$
introduces.

\subsection{Proposition~\ref{prop:critic}: when the critic does not bias the policy}
\label{app:prop3}

\emph{Proof of (i).} Conditioning on $o_t$ and using $u_t\perp a_t\mid o_t$,
$\E[\nabla_\theta\log\pi_\theta(a_t\mid o_t)\,b(u_t)]
=\E_{o_t}\big[\E[\nabla_\theta\log\pi_\theta(a_t\mid o_t)\mid o_t]\;\E[b(u_t)\mid o_t]\big]$,
and $\E[\nabla_\theta\log\pi_\theta(a_t\mid o_t)\mid o_t]=\nabla_\theta\sum_a\pi_\theta(a\mid o_t)=0$.
The same holds after weighting by $\gamma^t$ and summing over $t$. The current
state $s_t$ is fixed before $a_t$ is sampled from $\pi_\theta(\cdot\mid o_t)$, so
it satisfies the condition \citep{pmlr-v139-nota21a}; logged quantities likewise
satisfy it, since no action changes them \citep{mao2018variance}, whereas the realized future of
agents that react to the ego vehicle depends on $a_t$
\citep{pmlr-v139-mesnard21a}. \hfill$\square$

\emph{Proof of (ii).} If $o_t=f(s_t,\eta_t)$ with $\eta_t$ drawn independently
at each step, the states form a Markov chain under $\pi$ with kernel
$\E_\eta\sum_a\pi(a\mid f(s,\eta))T(s'\mid s,a)$, so $V^\pi(s)$ is well
defined and $\E[\hat r_t+\gamma V^\pi(s_{t+1})\mid s_t,a_t]=Q^\pi(s_t,a_t)$.
The likelihood-ratio gradient
$\E[\nabla_\theta\log\pi_\theta(a_t\mid o_t)Q^\pi(s_t,a_t)]$ is the gradient of
the return of the induced state-level policy, and $V^\pi(s_t)$ is a valid
baseline by (i), so advantages built from $\delta^V_t$ with $V^\pi$ are unbiased.
When the noise persists across steps, the Markov state is $(s_t,\eta_t)$, and a
critic on $s_t$ alone is an approximation; with history-dependent policies the
critic must also read the history \citep{3535850.3535857}. \hfill$\square$

\subsection{Estimating the posterior shift}
\label{app:t1}

We estimate
$\E_o[\beta(o)\,|\Prob_\nu(E\mid o)-\Prob_d(E\mid o)|]$ for an event $E$ that
the policy cannot observe at decision time: an agent outside the field of view
enters a conflict zone of the ego path within $4\,\mathrm{s}$. Observations are
binned by a discrete descriptor $b(o)$ of the visible scene (scenario type, ego
speed band and distance band to the next conflict zone). For each bin we
estimate $\tilde\Prob_\nu(E\mid b)$ from restart episodes, $\tilde\Prob_d(E\mid b)$
from the policy's own drives on held-out logs, which stand in for deployment
(not the 220 evaluation routes), and $\tilde\beta(b)$ from the counts of the
two sources in training, and report
$\sum_b\tilde\Prob_d(b)\,\tilde\beta(b)\,|\tilde\Prob_\nu(E\mid b)-\tilde\Prob_d(E\mid b)|$
separately for log starts, the failure buffer and restarts at each lead time,
with bootstrap intervals over episodes. The rate $\tilde\kappa$ is fitted by
regressing the logarithm of the per-step shift on the time since the restart.
Since $\TV_\nu(o)$ is at least the shift of any single event, the population
quantity $\E_o[\beta(o)\,|\Prob_\nu(E\mid o)-\Prob_d(E\mid o)|]$ is a lower bound
on $\E_o[\beta(o)\TV_\nu(o)]$. The binned estimate approximates it but is not a
bound: within a bin, the visible scene can be distributed differently under
restarts and at deployment, which may add to the posterior shift or partly cancel it. Finer descriptors reduce this error.

\textbf{Measurement.} The final policy of AutoSandbox-S is frozen and rolled out
by the training code with the end-of-training state restored (restart
set, its curriculum and the failure buffer), so the recorded starts follow the
training mixture: 15,110 episodes from log starts, 6,918 from the failure
buffer, 5,783 from restarts and 657 from perturbed launches. The deployment
stand-in drives from the route start of each clip, without restarts: 11,404
episodes on training clips and 1,964 on 22 of the 23 held-out clips
(\cref{app:tasks}; the remaining one has no valid route start). The descriptor
$b(o)$ uses 43 scenario types, ego speed bands (0.5, 4, $8\,\mathrm{m/s}$) and
bands of the distance to the nearest visible conflict (10, 25, $50\,\mathrm{m}$),
688 occupied bins; a coarse version without scenario types has 16. Intervals
come from 200 bootstrap draws over episodes; since the plug-in absolute
difference is biased upward by sampling noise, particularly in thin bins, we report the
bootstrap bias-corrected value (twice the plug-in value minus the bootstrap
mean).

\begin{table}[!htbp]
  \caption{\textbf{Posterior shift by start source} (AutoSandbox-S, bias-corrected, 95\%
  intervals). Share: of training decisions. Deployment stand-in: route-start
  drives on training clips (fine and coarse bins) or on held-out clips (fine).
  $\tilde\kappa$: per-decision decay of the per-bin shift after the start.}
  \label{tab:t1}
  \centering
  \small
  \setlength{\tabcolsep}{4pt}
  \begin{tabular}{@{}lccccc@{}}
    \toprule
    Start source & Share & Fine bins & Coarse bins & Held-out clips & $\tilde\kappa$ \\
    \midrule
    Log starts & 0.57 & $+0.0161$ [0.0148, 0.0173] & $+0.0180$ & $+0.0333$ & -- \\
    Failure buffer & 0.18 & $+0.0114$ [0.0106, 0.0122] & $+0.0229$ & $+0.0219$ & 0.99 \\
    Restart, $2\,\mathrm{s}$ & 0.07 & $+0.0028$ [0.0026, 0.0030] & $+0.0023$ & $+0.0034$ & 0.90 \\
    Restart, $4\,\mathrm{s}$ & 0.04 & $+0.0021$ [0.0018, 0.0023] & $+0.0017$ & $+0.0022$ & 0.92 \\
    Restart, $6\,\mathrm{s}$ & 0.12 & $+0.0047$ [0.0042, 0.0052] & $+0.0054$ & $+0.0056$ & 0.93 \\
    Perturbed launch & 0.03 & $+0.0006$ [0.0003, 0.0008] & $+0.0025$ & $0.0000$ & -- \\
    \midrule
    Mixture & 1.00 & $+0.0336$ [0.0313, 0.0356] & $+0.0377$ & $+0.0623$ & -- \\
    \bottomrule
  \end{tabular}
\end{table}

\textbf{Reading.} The restarts, selected on annotations, hold 23\% of the
decisions and add 29\% of the total shift, and their shift
decays: at a $2\,\mathrm{s}$ lead the per-bin shift is 0.36 at the start, 0.16
after $2\,\mathrm{s}$ and about 0.10, the level of log starts and the failure
buffer, after $3.5$--$4.5\,\mathrm{s}$; at 4 and $6\,\mathrm{s}$ leads it peaks
at 0.2 and falls to the same level by the decisive moment. The shift of the
failure buffer does not decay ($\tilde\kappa\approx0.99$); like that of log
starts, it is mainly the covariate shift between their states and route-start
drives within a bin, which the binned estimate cannot separate from a posterior
shift. The level of about 0.10 to which the restarts fall is this common shift,
not an estimate of $\delta$. With fine bins, log starts carry the largest shift of
all sources, almost half of the total, so the matched-starts assumption of
Proposition~\ref{prop:shift} is only approximate; \cref{app:prop1} gives the
bound without it. On held-out
clips the mixture is larger (0.062), mostly through log starts, and the
restarts are unchanged; keeping only decisions with the whole $4\,\mathrm{s}$
look-ahead gives a mixture of 0.037.

\subsection{Testing for action leakage}
\label{app:t2}

The leakage test checks the condition of Proposition~\ref{prop:critic}(i). Two classifiers of
the same architecture predict the policy's action $a_t$ from the policy's
log-probabilities $\log\pi(\cdot\mid o_t)$ together with $u_t$, where $a_t$ is
sampled as in training: one reads $u_t$ directly, the other reads $u_t$ permuted
across decisions, destroying any information about $a_t$ beyond $o_t$. Both are
trained on rollouts of the final policy and evaluated on held-out rollouts. The
statistic is the gain in held-out log-likelihood per decision, with a bootstrap
interval over episodes. We test the current full state $s_t$, which the critic
reads and which should show no gain; the logged futures of other agents, which
no action changes; the realized futures of reactive agents, which depend on
$a_t$, though only weakly within one decision, too weakly to leak it in
\cref{tab:t2}; and, as a positive control, the
ego vehicle's realized position after the decision, which the chosen path
determines.

\textbf{Measurement.} The decisions are those of the training-mixture recording
of \cref{app:t1} with their full critic input, split by episode into 70\% for
training (15\% of it for early stopping) and 30\% for testing (63,498 decisions,
7,070 episodes). The policy's own log-probabilities of the path (256 options)
and the speed (9 classes) represent $o_t$, since they are its sufficient
statistic for $a_t$; each classifier adds a learned scale of them, a bias and an
MLP of $u_t$. Logged futures are the agents', the expert's and the lights'
logged states 1, 2 and $3\,\mathrm{s}$ ahead; realized futures are every agent's
position 0.5, 1, 2 and $3\,\mathrm{s}$ ahead in the rollout; the ego vehicle's
realized future is its own pose and speed at the same times.

\begin{table}[!htbp]
  \caption{\textbf{Action leakage}: held-out log-likelihood gain (nats per decision) for the
  policy's action when the classifier reads $u_t$ rather than $u_t$ permuted
  across decisions; 95\% bootstrap intervals over episodes. The policy's own
  negative log-likelihood of its sampled actions is 5.33 nats.}
  \label{tab:t2}
  \centering
  \small
  \begin{tabular}{@{}lccc@{}}
    \toprule
    $u_t$ & Total & Path & Speed \\
    \midrule
    Current full state (critic input) & $-0.0003$ [$-0.0013$, $+0.0005$] & $-0.0001$ & $-0.0002$ \\
    Logged futures & $+0.0004$ [$-0.0007$, $+0.0015$] & $-0.0002$ & $+0.0006$ \\
    Realized futures of other agents & $-0.0000$ [$-0.0010$, $+0.0010$] & $-0.0001$ & $+0.0000$ \\
    \midrule
    Ego vehicle's realized future (control) & $+1.234$ [$1.200$, $1.267$] & $+1.067$ & $+0.166$ \\
    Distance to each vocabulary path (control) & $+0.754$ [$0.733$, $0.774$] & $+0.645$ & $+0.109$ \\
    \bottomrule
  \end{tabular}
\end{table}

\subsection{Relation to the learner--expert asymmetry}
\label{app:lead}

In imitation learning, a privileged expert sees what the sensor-based student
cannot, so some demonstrations are not causal for the student; the remedy is to
remove that information from the expert \citep{nguyen2026lead}. In our setting
the learner, not an expert, holds the privilege, and nothing is imitated. The
policy sees frozen perception features with a limited field of view, while the
restart distribution and the critic read annotations. Restarts chosen on hidden
agents shift the posterior (Propositions~\ref{prop:shift}--\ref{prop:bound}),
and a critic that read action-dependent futures would leak the action
(Proposition~\ref{prop:critic}); lead times and the posterior-shift estimate
address the first, a critic on the current state and the leakage test the
second.

\FloatBarrier
\section{Sandbox Construction}
\label{app:sandbox}

This section expands \cref{sec:sandbox} and reports the audit of its properties.

\subsection{Task compilation}
\label{app:tasks}

\textbf{AutoSandbox-S.} The Bench2Drive base set has 1,000 clips. We remove 74
whose route doubles back and hold out 23 by a fixed rule, which leaves 903
training clips ($6.28\,\mathrm{h}$). The converter is the one we use for the full
set; compared against an independent conversion on 30 clips, it produces
identical tasks. Companion assets are recomputed per clip: the signed navigation
(903 of 903 clips), the route tail (869 of 903), the table of segments where
driving in the oncoming lane is allowed (all 105 TwoWays scenarios), the index of
the expert's own contacts, and the sources of traffic flows.

\textbf{AutoSandbox-T.} The PDM-Lite logs released with carla\_garage are
recorded at $4\,\mathrm{Hz}$. We convert 5,366 routes ($48.4\,\mathrm{h}$), keep
the 5,186 that pass the carla\_garage filter (status Perfect or Completed and
score at least 60), hold out 127 by a hash of the route name, and train on the
remaining 5,059 ($40.5\,\mathrm{h}$). No Bench2Drive route enters training.

Both instances resample their logs to a
$10\,\mathrm{Hz}$ simulation clock at load time. Compilation fails for no clip of
AutoSandbox-S and for 2 of 5,368 routes of AutoSandbox-T, which have no sensor
frames.

\textbf{Expert replay} (\cref{tab:replay}). We replay the expert in the training
world of each instance, built by the training code with the final run's
settings: at every step the ego vehicle is placed on the logged expert pose,
and the rest of the world advances unchanged. The reward program fails the expert
in 21.2\% (AutoSandbox-S) and 18.8\% (AutoSandbox-T) of the rollout windows kept
by the start filters (23.8\% and 22.4\% before them). Most are contacts with
regenerated traffic, which by design does not make way for the expert (16.6\%
and 10.0\%). For AutoSandbox-T, another 6.9\% are stop-sign and red-light tests
failed by the expert at rolling stops in the $4\,\mathrm{Hz}$ logs; in training
the override brakes the policy there. The remaining world errors, 4.5\% and
1.7\%, include box overlaps of 0.1--$0.5\,\mathrm{m}$ with logged agents on
their logged poses or with curbs and guard rails, and cases where the reactive
layer moves a logged car into the path of the replayed expert, as when a lead
car brakes for a
HardBreakRoute event on its own clock, 5--$7\,\mathrm{m}$ behind its logged
position.

\begin{table}[!htbp]
  \caption{\textbf{Expert replay in the training world}: share (\%) of rollout
  windows or whole logs in which the reward program fails the expert, by the
  object or rule of the first failure. Windows: the regular window starts of the
  training pool, before and after the start filters (\cref{app:world}). Whole
  logs of AutoSandbox-T: the 800 routes of a smaller development subset.}
  \label{tab:replay}
  \centering
  \small
  \setlength{\tabcolsep}{4pt}
  \begin{tabular}{@{}lcccccc@{}}
    \toprule
    & \multicolumn{3}{c}{AutoSandbox-S} & \multicolumn{3}{c}{AutoSandbox-T} \\
    \cmidrule(lr){2-4}\cmidrule(l){5-7}
    & all windows & kept & whole logs & all windows & kept & whole logs \\
    \midrule
    Number & 3,569 & 3,364 & 903 & 23,722 & 22,092 & 800 \\
    Fails, total & 23.8 & 21.2 & 28.0 & 22.4 & 18.8 & 23.9 \\
    \midrule
    Regenerated traffic (by design) & 18.6 & 16.6 & 20.6 & 13.3 & 10.0 & 12.5 \\
    Stop sign, red light (override in training) & 0.1 & 0.1 & 0.1 & 6.5 & 6.9 & 8.9 \\
    Expert's own logged contact & 0.6 & 0.0 & 0.9 & 0.4 & 0.2 & 0.1 \\
    \midrule
    Logged agent on its logged pose & 2.9 & 2.7 & 4.1 & 1.2 & 0.8 & 0.8 \\
    Logged agent moved by the reactive layer & 0.4 & 0.4 & 0.6 & 0.7 & 0.8 & 1.5 \\
    Curb, guard rail & 1.3 & 1.4 & 1.8 & 0.2 & 0.1 & 0.1 \\
    World errors, total & 4.6 & 4.5 & 6.4 & 2.2 & 1.7 & 2.4 \\
    \bottomrule
  \end{tabular}
\end{table}

\subsection{World}
\label{app:world}

\textbf{Agents.} Agents replay the log. Once the ego vehicle is more than
$1\,\mathrm{m}$ from the synchronized expert pose, background vehicles switch to
reactive behavior: car following with the Intelligent Driver Model, yielding to
the ego vehicle and stopping at red lights. Scenario actors are triggered by the
ego position: the scenario clock starts when the ego vehicle passes the trigger.

\textbf{Traffic flows.} Flows are regenerated offline by the rules of CARLA's
ActorFlow scenarios, with speeds and gaps taken from the official routes of the
same scenario type. Their start is anchored at the scenario trigger, not cleared
for the expert. Twelve synthetic background vehicles are added.

\textbf{Start filter (both instances).} A frame is not a valid start if, when
the log is followed for $3\,\mathrm{s}$, the ego center comes within
$2.5\,\mathrm{m}$ of a non-static agent; if the ego vehicle already overlaps an
at-fault agent at the start (checked over one step for AutoSandbox-T and over
five steps within $0.5\,\mathrm{s}$ for AutoSandbox-S); if it is off the road or
on a curb at the start; or if an agent spawns inside the ego box at the route
start. Frames after the expert's own contacts are excluded for AutoSandbox-S (23
clips); AutoSandbox-T relies on the route-level filter of carla\_garage.

\textbf{Agents after the ego vehicle departs} (property \prop{counterfactually valid}).
In the training-mixture recording of \cref{app:t1} (AutoSandbox-S, 0.85\,M
decisions), we check every agent between consecutive decisions. Reactive agents,
which have switched from replay because the ego vehicle left the log, jump
further than their speed explains in 0.002\% of transitions, brake harder than
$10\,\mathrm{m/s^2}$ in 1.2\%, and overlap another vehicle's box in 1.9\% of
vehicle-decisions; log-replayed agents give 0.42\%, 0.31\% and 3.3\%, the
overlaps mostly from padded boxes of vehicles queuing in the logs. The reactive
layer thus keeps agents at least as plausible as the log, except that hard
braking is four times as frequent.

\textbf{Emergency vehicles and scenario lights.} Crossing emergency vehicles
are retimed to a constant $60\,\mathrm{km/h}$; scenario traffic lights stay
green.

\textbf{Scenario-type weighting.} For AutoSandbox-S, log starts are reweighted so
that no scenario type exceeds four times its natural share; AutoSandbox-T samples
uniformly.

\textbf{Termination and truncation.} A lateral deviation from the route of more
than $10\,\mathrm{m}$ is a failure (penalty 20, no bootstrapping). The domain of
validity ends $60\,\mathrm{m}$ from the synchronized expert pose, relaxed to
$1{,}000\,\mathrm{m}$ when the ego vehicle is behind the expert; leaving it
truncates the episode with bootstrapping. AutoSandbox-T also truncates when the
state of a traffic light ahead on the route is unknown in the log.

\textbf{Ego vehicle.} The ego vehicle is advanced by the tracking controller of
\cref{app:impl} and the dynamic single-track model of
\citet{wang2026planningdifferentiablecontrolintheloopendtoend}, calibrated for
the Bench2Drive vehicle, at $20\,\mathrm{Hz}$ with two ticks per
$0.1\,\mathrm{s}$ simulation step.

\textbf{Instance-specific fixes.} For AutoSandbox-S, the conversion of the base
set recomputes the oncoming-lane table, the traffic-flow sources and a
$20\,\mathrm{m}$ route tail (\cref{app:tasks}), fixes background agents and
pedestrians, and splits roles in TwoWays scenarios. For AutoSandbox-T, the world
adds a box for opened doors, zero collision tolerance for standing vehicles, a
validity fix for background vehicles and delayed removal of agents inside
junctions; it replays the expert's yielding only near the expert and latches a
red-light hold (\cref{app:reward}). \Cref{tab:hyper} lists the other
instance-specific settings.

\subsection{Rule-based reward and rule-based override}
\label{app:reward}

\textbf{Reward per $0.1\,\mathrm{s}$ simulation step.}
$\hat r=\prog\cdot f_{\mathrm{lane}}\,f_{\mathrm{dir}}\,f_{\mathrm{speed}}-20\cdot\ind_{\mathrm{fail}}$,
where $\prog$ is the arc-length increment along the route in meters;
$f_{\mathrm{lane}}=1-0.5\min\big(1,(d_{\mathrm{lane}}/(w/2))^2\big)$ with
$d_{\mathrm{lane}}$ the lateral distance to the center of a same-direction lane
and $w$ the lane width, not applied inside junctions or in segments where the
scenario allows using the oncoming lane; $f_{\mathrm{dir}}$ decreases smoothly to
0 with the lateral position inside the oncoming lane, with the same exemptions;
and $f_{\mathrm{speed}}$ decreases linearly to 0 between the speed limit and
$8\,\mathrm{km/h}$ above it, with limits from the map's speed-limit table.

\textbf{Two adjustments of the progress term.} Progress is paid only up to
$0.6$ times the speed limit, and it is halved under a time-to-collision warning
(an overlap when agents are extrapolated at constant velocity for $0.5$ or
$1\,\mathrm{s}$). The five step rewards of a decision are summed with discount
0.99 into the decision reward.

\textbf{Failure terminations} (penalty 20, no bootstrapping): collisions with
vehicles, pedestrians, static objects, guard rails and curbs, filtered by
at-fault rules, with zero tolerance for static objects (and, for AutoSandbox-T,
for standing vehicles); leaving the road; running a red light or a stop sign;
and a lateral deviation from the route of more than $10\,\mathrm{m}$. A route is
complete, without penalty or bootstrapping, by CARLA's criterion (99\% completed
or within $10\,\mathrm{m}$ of the end).

\textbf{Reward hacking} is checked by the rank correlation between sandbox
and closed-loop scores (\cref{tab:ruler}) and by the world errors of the expert
replay (\cref{tab:replay}). The sandbox score of \cref{tab:ruler} replays each
Bench2Drive route offline in the sandbox of the checkpoint's instance, with the
reward program's terminations, a fixed observation model with real residuals for
all checkpoints, and a Bench2Drive-shaped score. Over the four checkpoints of
AutoSandbox-S it correlates with closed-loop DS (Spearman 0.80), but it places
the variant without the annotation critic (79.51) above the final model (78.87),
which the closed loop reverses, and on single routes it agrees with CARLA's pass
or fail only moderately.

\begin{table}[!htbp]
  \caption{\textbf{Sandbox against closed-loop scores} for six
  checkpoints of \cref{tab:ablation} (220 Bench2Drive routes); the
  variants of AutoSandbox-S without earlier leads, without the failure buffer or
  without real residuals are not scored. Each
  instance is scored by its own sandbox. Sandbox: Bench2Drive-shaped score of the
  offline replay; DS: closed loop; Agree: share of routes on which both pass or
  both fail; Kappa: Cohen's kappa of pass / fail. AutoSandbox-S: Spearman 0.80,
  Pearson 0.87 over its four checkpoints.}
  \label{tab:ruler}
  \centering
  \small
  \begin{tabular}{@{}lcccc@{}}
    \toprule
    Checkpoint & Sandbox & DS & Agree & Kappa \\
    \midrule
    \multicolumn{5}{@{}l}{\textit{AutoSandbox-S}} \\
    Final & 78.87 & 90.41 & 0.76 & 0.42 \\
    w/o restarts & 77.75 & 87.44 & 0.69 & 0.28 \\
    w/o annotation critic & 79.51 & 88.75 & 0.69 & 0.26 \\
    Plain PPO & 75.70 & 85.63 & 0.68 & 0.29 \\
    \midrule
    \multicolumn{5}{@{}l}{\textit{AutoSandbox-T}} \\
    Final (seed 1) & 84.72 & 89.76 & 0.76 & 0.31 \\
    w/o real residuals & 74.20 & 79.05 & 0.63 & 0.23 \\
    \bottomrule
  \end{tabular}
\end{table}

\textbf{Rule-based override.} For a fair comparison with TF++, whose released
agent stops at stop signs by a rule on its detected stop-sign boxes rather than
by its learned planner
\citep{10378409,zimmerlin2024hiddenbiasesendtoenddriving}, both instances leave
stop signs to a perception-based rule, in training and at deployment. We extend
the rule to red lights for a reason that follows from \cref{sec:dmr}. The
remaining time of a red phase is part of the hidden state $h$: the policy sees
at most the light's color but never when it turns green, the ego vehicle cannot
change it, and the critic, which reads no logged future, does not see it either. It
hampers both channels of DMR-PPO. For credit assignment, the return of every
decision on the approach and during the wait depends on this clock, so their
advantages carry variance that neither the policy's nor the critic's input
explains. For restarts, the clock decides the reward for the whole wait, which
can exceed the discount horizon of about $10\,\mathrm{s}$, so the forgetting
condition holds only with $\kappa$ close to 1 and the decay of
Proposition~\ref{prop:bound} is lost. Stopping at red and going at green, by
contrast, needs no learning: the rule takes this decision, and the policy never
learns a stop-or-go decision whose outcome turns on the clock.

The override handles red lights (yellow is treated
as red and is released $0.5\,\mathrm{s}$ after green), stop signs, and a
$2.4\,\mathrm{s}$ hold at the start of a route. When it triggers, it sets the
longitudinal command to full braking; steering still follows the option. The
policy does not see its output, and its interventions do not enter the PPO
ratio. Training and deployment use the same controller and constants, with
different inputs: logged light states and stop signs in the sandbox; at
deployment, for AutoSandbox-T, the classes of TF++'s detection head (non-green
lights affecting the ego lane and stop signs), and for AutoSandbox-S, the
trigger elements of SparseDriveV2's map head, scored by a per-element classifier.
AutoSandbox-T latches a red-light hold once started. AutoSandbox-S additionally
latches light instances at deployment and releases after a full stop of
$50\,\mathrm{s}$ under red; neither is present in training.

\subsection{State interface}
\label{app:interface}

States are batched tensors on the GPU. A full state can be stored and restored,
and a forked branch replays bit-exactly. Each PPO iteration collects
$2\times2{,}048\times60\approx2.46\times10^5$ environment steps (12 decisions per
environment) and takes about $10.0\,\mathrm{s}$ (AutoSandbox-S) or
$10.4\,\mathrm{s}$ (AutoSandbox-T) on two RTX 3090 GPUs, including the learner
update. The 60-step rollout is recorded as one CUDA graph and replayed.

\subsection{Uses of annotations}
\label{app:annotations}

\Cref{tab:annotations} lists where each part of a log enters the sandbox or DMR-PPO.

\begin{table}[!htbp]
  \caption{\textbf{Where annotations enter.} Each part of a log feeds the
  sandbox or DMR-PPO. None is used as an action label, an imitation reward, a
  KL target or a training target, and none is a policy input: the policy reads
  its observation and the route, as at deployment, so it receives no signal of
  where conflicts are.}
  \label{tab:annotations}
  \centering
  \small
  \begin{tabular}{@{}l@{\hspace{8pt}}c@{\hspace{8pt}}l@{}}
    \toprule
    In the log & & Enters as \\
    \midrule
    \multicolumn{3}{@{}l}{\textit{Sandbox}} \\
    Map, route, scenario actors and triggers & $\rightarrow$ & task definition \\
    Expert completes the route & $\rightarrow$ & evidence that the task is solvable \\
    Expert pose and speed & $\rightarrow$ & validity of rollout windows \\
    Times of the expert's own contacts & $\rightarrow$ & no starts after a contact \\
    Trajectories of other agents & $\rightarrow$ & world: replay, reaction, regeneration \\
    Sensor frames with annotated states & $\rightarrow$ & fit of $g_\phi$ and $\mathcal{B}$ \\
    \midrule
    \multicolumn{3}{@{}l}{\textit{DMR-PPO}} \\
    Expert pose and speed & $\rightarrow$ & restart states (no actions) \\
    Where and when the expert meets a conflict & $\rightarrow$ & location of decisive moments \\
    Other agents, including out of view & $\rightarrow$ & critic input (current full state only) \\
    Expert trajectories (PDM-Lite logs, both instances) & $\rightarrow$ & path vocabulary (action space, \cref{app:losses}) \\
    \bottomrule
  \end{tabular}
\end{table}

\subsection{Sandbox audit}
\label{app:audit}

\Cref{tab:audit} measures each property of \cref{sec:sandbox} on both
instances; \cref{app:tasks} lists the logs removed or held out. The expert
replay counts the rollout windows, after the start filters, in which the reward
program fails the expert (\cref{tab:replay}). It separates world errors from
contacts with regenerated traffic, which by design does not make way for the
expert, and from stop-sign and red-light failures at the expert's rolling
stops, which the override brakes in training. Reactive agents are compared with
log replay on the same vehicle-decisions: they jump and overlap less often but
brake hard more often; AutoSandbox-T uses the same reactive layer. The sandbox
score correlates with closed-loop DS (Spearman 0.80 over four checkpoints of
AutoSandbox-S; the two of AutoSandbox-T in the same order; \cref{fig:t1t2}d,
\cref{tab:ruler}), but it swaps the two best checkpoints of AutoSandbox-S and
agrees only moderately route by route, so
every result we report is a closed-loop evaluation. While the ego vehicle moves,
rendered and real features agree on stop or go about as often as two draws of
the training observation do, and less often on the speed band. The larger gap lies
in standing states, where they agree on stop or go in 53.1\% of the states for
AutoSandbox-S (two draws: 83.6\%) and in 75.5\% for AutoSandbox-T (90.8\%);
there,
AutoSandbox-S would move off in front of lane-blocking obstacles with the
training observation (\cref{app:obs}).

\begin{table}[!htbp]
  \caption{\textbf{Sandbox audit}: the properties of \cref{sec:sandbox} measured
  on both instances. Parentheses: the reference named in the metric; --: not measured. Segment:
  one $6\,\mathrm{s}$ rollout segment of training; training statistics are means
  over the last 200 of 4,000 updates.}
  \label{tab:audit}
  \centering
  \small
  \setlength{\tabcolsep}{6pt}
  \begin{tabular}{@{}llcc@{}}
    \toprule
    Property & Metric & AutoSandbox-S & AutoSandbox-T \\
    \midrule
    \prop{compiled from logs} & Training tasks & 903 clips & 5,059 routes \\
    & Driving time & $6.28\,\mathrm{h}$ & $40.5\,\mathrm{h}$ \\
    & Logs that fail to compile & 0 / 1,000 & 2 / 5,368 \\
    \midrule
    \prop{valid} & Expert-replay windows failed: world errors & 4.5\% & 1.7\% \\
    & \quad regenerated traffic (by design) & 16.6\% & 10.0\% \\
    & \quad stop sign, red light (override in training) & 0.1\% & 6.9\% \\
    \midrule
    \prop{counterfactually valid} & Segments truncated at the validity boundary & 1.0\% & 2.0\% \\
    & Reactive agents (log replay): position jumps & 0.002\% (0.42\%) & \multirow{3}{*}{same layer as S} \\
    & \quad hard braking ${>}\,10\,\mathrm{m/s^2}$ & 1.2\% (0.31\%) & \\
    & \quad vehicle overlaps & 1.9\% (3.3\%) & \\
    \midrule
    \prop{verifiable reward} & Spearman, sandbox vs.\ closed-loop score & 0.80, $n{=}4$ & same order, $n{=}2$ \\
    & Route-level pass agreement & 68--76\% & 63--76\% \\
    & Cohen's kappa of pass / fail & 0.26--0.42 & 0.23--0.31 \\
    \midrule
    \prop{resettable} & Time per update ($2.46\times10^{5}$ steps) & $9.97\,\mathrm{s}$ & $10.39\,\mathrm{s}$ \\
    & Start selection per update & $0.63\,\mathrm{s}$ & $0.71\,\mathrm{s}$ \\
    & Restart-set build & $6\,\mathrm{min}$ & $33\,\mathrm{min}$ \\
    & Replay of a forked state & bit-exact & bit-exact \\
    \midrule
    \prop{interface-consistent} & Rendered vs.\ real tokens: cosine; gain & 0.76--0.93; 0.94--1.00 & -- \\
    & Rendered object amplitude (noise $\sigma$): vehicles; props & -- & 8.7--12; 2--5 \\
    & Same stop / go while moving (two training draws) & 98.7\% (98.8\%) & 97.7\% (98.7\%) \\
    & Same speed band while moving (two training draws) & 84.7\% (86.8\%) & 80.2\% (85.2\%) \\
    & Same stop / go while standing (two training draws) & 53.1\% (83.6\%) & 75.5\% (90.8\%) \\
    \midrule
    \prop{expert-independent} & Expert actions in any loss & none & none \\
    & World cleared for the expert & no & no \\
    \bottomrule
  \end{tabular}
\end{table}

\section{Observation Model and Perception Post-Training}
\label{app:obs}

This section expands \cref{sec:sandbox}. Because the policy gradient does not
pass through $g_\phi$, any forward model can serve as $g_\phi$; it needs
planning-interface features that are determined mainly by the scene state, that
change with edits to it, and that come with paired data.

\textbf{AutoSandbox-S.} The planning interface of SparseDriveV2 consists of 56
detection tokens and 50 map tokens, each of 256 dimensions with a presence bit.
The observation model is fitted on paired frames of the Bench2Drive base set and
then post-trained on the full set (below). Residuals are drawn per object, binned
by class and distance for detections and by class, side and distance for map
elements, together with visibility draws, false-positive tokens and map geometry
errors. The observation model stays frozen during RL.

\textbf{AutoSandbox-T.} The observation model renders the fused BEV features of
TF++ ($1{,}512\times8\times8$, reduced by PCA to $64\times128$). Residuals are
whole frames drawn from two banks, inside and outside junctions, and redrawn with
probability 0.154 at each decision, so a residual persists for about
$3.2\,\mathrm{s}$. Pedestrians are attenuated in the policy's observation by a
table of measured signal ratios; at most eight static objects
are rendered.

\textbf{Perception post-training.} In the main text, RL post-trains the
policy (or, for AutoSandbox-S, trains it from scratch) while perception stays as
it is. The sandbox also supports the complementary step on the perception side.
Keeping the observation term of Lemma~\ref{lem:gap} separate gives, for every
policy $\pi$ and episodes that stay in $\Sval$ (\cref{app:lemma1}),
\begin{equation}
  J_M(\pi)\;\ge\;
  \underbrace{J_\Sigma^{d_0}(\pi)}_{\text{policy post-training}}
  \;-\;\frac{1}{1-\gamma}\,
  \underbrace{\sup_{s\in\Sval}\Big|\E_{z\sim G(\cdot\mid s)}\big[f_s(z)\big]
  -\E_{\hat z\sim\hat G(\cdot\mid s)}\big[f_s(\hat z)\big]\Big|}_{\text{perception post-training}}
  \;-\;C_{T,r},
  \label{eq:percpost}
\end{equation}
where $f_s(z)=\sum_a\pi(a\mid z,c)\,\hat Q^\pi(s,a)$ is the sandbox value of the
decision that $\pi$ takes on features $z$, and
$C_{T,r}=\epsilon_r/(1-\gamma)+2\gamma\Rmax\epsilon_T/(1-\gamma)^2$ collects the
reward and transition errors. Policy post-training raises the first term in a
fixed sandbox. Perception post-training reduces the second: it adapts the
observation channel $\hat G$, that is $g_\phi$ and $\mathcal{B}$, to the features
that the backbone produces on new images, and the policy is then trained on this
channel with the same tasks, world, reward and learner. The weights of $P$ stay
frozen, as in last-layer retraining, which corrects a model on held-out data
without changing its representation \citep{kirichenko2023last}. The step needs images with annotated
states, but no expert actions and no new tasks. Only errors that change $f_s$
count, which is why we also measure the agreement of decisions below.

\textbf{Why unseen images.} At deployment every image is new to the backbone,
whereas the logs may be the images it was trained on, and deep networks do not
represent the two alike: features of one class collapse toward their mean on the
training set \citep{papyan2020prevalence} but not on the test set
\citep{hui2022limitations}. Residuals collected on training images can therefore
come from a different domain than those met at deployment, and bounds for domain
adaptation contain this discrepancy as a term that more data from the source
domain does not remove \citep{bendavid2010theory}. Stacked generalization gives
the practical rule: a second-stage learner, here the policy, is trained on
first-stage outputs for inputs that the first stage was not fitted on
\citep{wolpert1992stacked}. What remains is sampling error. For a fixed policy
it falls as $n^{-1/2}$ in the number $n$ of unseen clips that contain a given
class at a given distance; more frames of the same clip add little.

\textbf{Procedure and result.} SparseDriveV2 was trained on the training split of
the base set, so only the 50 validation clips are new to it. The base-set
observation model takes its residuals and detection rates from these clips, but
trucks, bicycles and pedestrians are each detected in at most four of them. Perception
post-training adds 840 full-set clips, disjoint from the base set and from the
evaluation routes. It re-estimates detection rates, residuals, false positives
and visibility, class by class where a test on 368 further clips supports the
update, and refits the map tokens to predicted rather than annotated
geometry. On these 368 clips, the rendered features move closer to the real ones
(\cref{tab:perc-channel}): the base-set model draws residuals of trucks and
bicycles that are too small and renders half again as many false positives as the
detector produces, and post-training corrects most of both. In closed loop,
perception post-training is worth 6.5 DS (\cref{tab:perc-post}), an effect as
large as that of the components of DMR-PPO (\cref{tab:ablation-full}); without it, AutoSandbox-S has
about twice as many vehicle collisions and five times as many infractions
outside route lanes. The comparison does not separate the added images from the
new map geometry. We post-train AutoSandbox-S only: the observation model of
AutoSandbox-T is fitted on the logs released with TF++, and the same step remains
open there.

\begin{table}[!htbp]
  \caption{\textbf{Observation channel before and after perception
  post-training} (AutoSandbox-S), on 368 full-set clips that no fit used; they
  decided which detection classes to update. Rate error: mean over distance bins of
  the absolute difference between rendered and real detection rate. Residual
  size: mean norm relative to real residuals, range over distance bins. Map
  probe: lateral error, on real map tokens near the ego vehicle, of a position
  decoder trained on rendered ones.}
  \label{tab:perc-channel}
  \centering
  \small
  \setlength{\tabcolsep}{4pt}
  \begin{tabular}{@{}lcccccccc@{}}
    \toprule
    & \multicolumn{3}{c}{Detection rate error\,$\downarrow$} & \multicolumn{3}{c}{Residual size (real: 1)} & False positives & Map probe\,$\downarrow$ \\
    \cmidrule(lr){2-4}\cmidrule(lr){5-7}
    Observation model & Car & Truck & Bicycle & Car & Truck & Bicycle & per frame (real: 0.32) & (m) \\
    \midrule
    Base set only & 0.040 & 0.322 & 0.063 & 0.99--1.12 & 0.47--0.63 & 0.44--0.84 & 0.49 & 1.23 \\
    \rowcolor{gray!12}
    Post-trained (final) & \textbf{0.011} & \textbf{0.096} & \textbf{0.021} & 0.98--1.02 & 0.98--1.06 & 0.89--1.02 & \textbf{0.36} & \textbf{0.94} \\
    \bottomrule
  \end{tabular}
\end{table}

\begin{table}[!htbp]
  \caption{\textbf{Perception post-training of AutoSandbox-S}; Bench2Drive, 220
  routes, one evaluation each. $\Delta$DS: paired by route with the final model,
  bootstrap 95\% interval.}
  \label{tab:perc-post}
  \centering
  \small
  \setlength{\tabcolsep}{4pt}
  \begin{tabular}{@{}lcccccc@{}}
    \toprule
    Observation model & DS & SR (\%) & Ability & Effic. & Comf. & $\Delta$DS \\
    \midrule
    Base set only & 83.90 & 58.64 & 60.50 & 217.28 & 25.77 & $-6.51$ [$-9.62$, $-3.31$] \\
    \rowcolor{gray!12}
    Post-trained on full-set images (final) & 90.41 & 75.91 & 76.43 & 215.21 & 23.42 & -- \\
    \bottomrule
  \end{tabular}
\end{table}

\textbf{Feature fidelity.} We measure how strongly a rendered object appears in
the features, in units of the feature noise, and the cosine and gain between
rendered and real features of the same object (\cref{tab:audit}). In the BEV
features of AutoSandbox-T, rendered vehicles stand far above the noise at the
real amplitude; static props are weaker and, near the ego vehicle, match the
real amplitude but differ in direction, while distant cones are weaker in real
features than in rendered ones. Real features also carry energy that is not rendered,
to the front right of the ego vehicle, from guard rails, curbs, poles and
unlogged props. For AutoSandbox-S, on 368 held-out full-set clips that no fit
used, rendered detection tokens are close to the real ones at nearly unit gain,
closest for pedestrians, bicycles and static props and least for distant
vehicles; rendered visibility and false positives follow the detector, and
rendered map tokens move the policy's path by centimeters.

\textbf{Decision agreement.} On the states of each final policy's own
Bench2Drive evaluation, the policy decides once on the real features and once
on the training observation of the same state, rebuilt from the logged CARLA
state; with the real features it reproduces its deployed decisions almost
exactly. We compare coarse decisions and take two independent draws of the
training observation as the reference, since the policy itself reacts to the
residual (\cref{tab:decagree}). While the ego vehicle moves, real and training
observations agree on stop or go about as often as two training draws do, and less
often on the speed band and the path. The largest gap lies in standing states, that is,
in when to move off. For AutoSandbox-S almost all of it lies on routes where the
policy waits in front of an obstacle that blocks its lane
(ConstructionObstacleTwoWays, AccidentTwoWays) but would move off with the
training observation; without these two scenario types, agreement while standing
comes close to the reference. This gap is a likely cause of the main failure of
AutoSandbox-S in TwoWays scenarios (\cref{app:case}). Two caveats hold for both
instances: the states are those the policy reached with real features, which
biases its real decisions toward stopping, and parked vehicles that belong to
the map are missing from the CARLA logs, although adding them from the compiled
scenes barely changes the agreement while moving.

\begin{table}[!htbp]
  \caption{\textbf{Decision agreement} (\%) between real features and the
  training observation on the states of each final policy's own Bench2Drive
  evaluation (every $0.5\,\mathrm{s}$, rule-based holds excluded); parentheses:
  between two draws of the training observation. Speed band: 0, 2--4, 6--10 or
  13--22\,m/s; path cluster: seven bins of the lateral offset of the path's end
  point.}
  \label{tab:decagree}
  \centering
  \small
  \begin{tabular}{@{}lcccc@{}}
    \toprule
    & \multicolumn{3}{c}{Moving} & Standing \\
    \cmidrule(lr){2-4}\cmidrule(l){5-5}
    Policy & Stop / go & Speed band & Path cluster & Stop / go \\
    \midrule
    AutoSandbox-S & 98.7 (98.8) & 84.7 (86.8) & 40.1 (46.8) & 53.1 (83.6) \\
    \quad without the two TwoWays obstacle types & 99.0 (99.0) & 84.9 (87.0) & 40.5 (46.9) & 76.3 (79.6) \\
    AutoSandbox-T, seed 1 (final) & 97.7 (98.7) & 80.2 (85.2) & 43.9 (55.4) & 75.5 (90.8) \\
    AutoSandbox-T, seed 2 & 97.8 (98.3) & 79.7 (84.7) & 43.2 (54.2) & 82.5 (92.5) \\
    \bottomrule
  \end{tabular}
\end{table}

\FloatBarrier
\section{Implementation Details and Hyperparameters}
\label{app:impl}

This section expands \cref{sec:dmr,sec:exp-setup}.

\subsection{Losses and algorithm}
\label{app:losses}

\textbf{Policy.} The two heads are independent,
$\pi_\theta(a\mid o)=\pi^{\mathrm{path}}_\theta(a^{\mathrm{path}}\mid o)\,\pi^{\mathrm{speed}}_\theta(a^{\mathrm{speed}}\mid o)$,
and the probability ratio
$\rho_t(\theta)=\pi_\theta(a_t\mid o_t)/\pi_{\theta_{\mathrm{old}}}(a_t\mid o_t)$
is taken jointly:
\begin{equation*}
  \mathcal{L}^{\mathrm{CLIP}}(\theta)=-\E_t\big[\min\big(\rho_t\hat A_t,\;\clip(\rho_t,1-\epsilon_{\mathrm{clip}},1+\epsilon_{\mathrm{clip}})\hat A_t\big)\big]
  -c_{\mathcal{H}}\,\E_t\big[\mathcal{H}(\pi^{\mathrm{path}}_\theta)+\mathcal{H}(\pi^{\mathrm{speed}}_\theta)\big],
\end{equation*}
with the values of \cref{tab:hyper}. The loss contains no value term;
advantages are standardized over all live decisions of a GPU's batch.

\textbf{Critic.} The critic $V_\psi$ is a small token transformer on annotated
tokens (the nearest agents, the route, lights, stop signs, lanes, the navigation
command and a junction flag); it reads neither the observation nor the logged
future. After the policy update it is fitted with its own optimizer on
$\mathcal{L}^V(\psi)=\E_t\big[\big((V_\psi(s_t)-V^{\mathrm{targ}}_t)/20\big)^2\big]$,
where the $\lambda_V$-return $V^{\mathrm{targ}}_t$, like the advantages, is
computed with the critic before this fit.

\textbf{Returns.} The five step rewards of a decision are summed with the
per-step discount; GAE and the targets operate on decisions (\cref{sec:dmr}).
Terminations are not bootstrapped; truncations are bootstrapped with $V_\psi$.

\textbf{Options.} The 256 paths, in the ego frame at decision time, are
k-means++ clusters of expert ego trajectories from the PDM-Lite training routes,
balanced by final lateral offset and heading before clustering. Both instances
use this vocabulary; expert trajectories appear only here, where they shape the
action space, and enter no loss. Each head samples (Gumbel-max) in training and
takes its argmax at deployment. Within an option, the path is re-anchored at the
current pose every $0.2\,\mathrm{s}$ and tracked by pure pursuit, a target-speed
law and a speed cap derived from the curvature ahead.

\begin{algorithm}[!htbp]
  \caption{DMR-PPO in AutoSandbox}
  \label{alg:dmrppo}
  \begin{algorithmic}[1]
    \STATE Build the restart set $\mathcal{K}$ from annotations (\cref{eq:mix})
    \FOR{iteration $=1,\dots,4000$}
      \STATE For each environment whose episode ended: start from the failure buffer $L$ (about 25\% of new episodes), from $\mathcal{K}$ with $\nu(k)\propto p_k(1-p_k)+0.01$ (about 25\%, \cref{eq:learnability}), or from log starts $\mu_0$; other environments continue their episodes
      \STATE Roll out 2,048 environments per GPU for 60 steps (12 decisions each)
      \STATE Compute $\lambda$-returns and advantages with the asymmetric critic $V_\psi(s_t)$ (\cref{sec:dmr})
      \STATE Update the policy with $\mathcal{L}^{\mathrm{CLIP}}$
      \STATE Fit the critic with $\mathcal{L}^{V}$
      \STATE Update $p_k$ and the curriculum level of each restart entry; add new decisive states to $L$
    \ENDFOR
  \end{algorithmic}
\end{algorithm}

\subsection{Hyperparameters}
\label{app:hyper}

\Cref{tab:hyper} lists the hyperparameters of the two final models, shared and
instance-specific.

\begin{table}[!htbp]
  \caption{\textbf{Hyperparameters of the final models}, from the saved
  arguments of the two runs. (a)~Shared by both instances; (b)~instance-specific.
  Observation-model settings are in \cref{app:obs}.}
  \label{tab:hyper}
  \centering
  \small
  \textit{(a) Shared}\par\vspace{2pt}
  \begin{minipage}[t]{0.49\textwidth}
  \centering
  \begin{tabular}[t]{@{}ll@{}}
    \toprule
    \multicolumn{2}{@{}l}{\textit{PPO}} \\
    Optimizer & Adam $(0.9, 0.999)$ \\
    Learning rate & $2\times10^{-4}$, cosine to $0.1\times$ after it.\ 2,000 \\
    Clip range $\epsilon_{\mathrm{clip}}$ & 0.2 \\
    Epochs $\times$ minibatches & $3\times4$ \\
    Gradient-norm clip & 0.5 \\
    Entropy coefficient $c_{\mathcal{H}}$ & 0.01 per head \\
    Iterations & 4,000 \\
    \midrule
    \multicolumn{2}{@{}l}{\textit{Rollout and returns}} \\
    GPUs $\times$ environments & $2\times2{,}048$ \\
    Steps per iteration & 60 (12 decisions) \\
    Decision period & $0.5\,\mathrm{s}$ (deployment $0.2\,\mathrm{s}$) \\
    Discount $\gamma$ & 0.99 per step, 0.951 per decision \\
    GAE $\lambda$ & 0.95 \\
    \midrule
    \multicolumn{2}{@{}l}{\textit{Critic}} \\
    Input & 103 annotated tokens \\
    Architecture & transformer, 2 layers, width 128 \\
    Optimizer & Adam $(0.9, 0.95)$ \\
    Critic-only warm-up & 60 iterations \\
    \bottomrule
  \end{tabular}
  \end{minipage}\hfill
  \begin{minipage}[t]{0.49\textwidth}
  \centering
  \begin{tabular}[t]{@{}ll@{}}
    \toprule
    \multicolumn{2}{@{}l}{\textit{Starts (DMR-PPO)}} \\
    Continuing episodes & $\approx2/3$ of environments \\
    New starts $L$ / $\mathcal{K}$ / $\mu_0$ & 25 / 25 / 50\% \\
    Lead times $\Delta$ & $\{2,4,6\}\,\mathrm{s}$ \\
    Restart sampling $\nu(k)$ & $\propto p_k(1-p_k)+0.01$ \\
    Curriculum & earlier $\Delta$ at success $>0.65$ \\
    Entry success & no failure, progress $\ge0.5\times$ expert \\
    Launch entries & $\le10\%$ of $\mathcal{K}$ \\
    Failure buffer $L$ & 4,096 states per GPU, $\le3$ uses \\
    \midrule
    \multicolumn{2}{@{}l}{\textit{World and reward}} \\
    Start-filter horizon & $3\,\mathrm{s}$ \\
    Validity domain & $60\,\mathrm{m}$ from the expert \\
    Route-deviation failure & $>10\,\mathrm{m}$ \\
    Failure penalty & 20 \\
    \midrule
    \multicolumn{2}{@{}l}{\textit{Options and deployment}} \\
    Paths & 256 of $30\,\mathrm{m}$ \\
    Target speeds (m/s) & 0, 2, 4, 6, 8, 10, 13, 17, 22 \\
    Checkpoint & iteration 4,000, no EMA \\
    Decoding & argmax per head \\
    \bottomrule
  \end{tabular}
  \end{minipage}

  \vspace{8pt}
  \textit{(b) Instance-specific}\par\vspace{2pt}
  \begin{tabular}{@{}lll@{}}
    \toprule
    & AutoSandbox-S & AutoSandbox-T \\
    \midrule
    Critic learning rate & $2\times10^{-4}$, fixed & decayed with the policy \\
    Critic epochs $\times$ minibatches & $6\times16$ & $2\times16$ \\
    Critic target $\lambda_V$ & 1 & 0.95 \\
    At-fault overlap check at start & 5 steps & 1 step \\
    \bottomrule
  \end{tabular}
\end{table}

\subsection{Critic schedule}
\label{app:critic-schedule}

Fork probes during development showed, for both instances, that the critic
overestimates values in high-risk states when its learning rate decays with the
policy's. A fixed learning rate with $\lambda_V=1$ reduced the overestimate
severalfold, so the final AutoSandbox-S fits its critic this way
(\cref{tab:hyper}). Neither constant-velocity conflict features in the critic input, an
auxiliary risk head, nor layer normalization in the value head removed
the bias at junctions.

\subsection{Compute}
\label{app:compute}

AutoSandbox-S trains for $11.2\,\mathrm{h}$ on two RTX 3090 GPUs (22.4
GPU-hours) and AutoSandbox-T for $12.1\,\mathrm{h}$ (24.2 GPU-hours), each for
about $9.8\times10^8$ environment steps, including building the restart set.
One-off costs are small and not included: compiling the tasks takes minutes of
CPU time, and extracting perception features once takes about 11 GPU-hours for
AutoSandbox-S, 14 more for its perception post-training, and under 2 for
AutoSandbox-T, plus a few hours to fit each observation model.

\textbf{Entries of \cref{tab:compute}.} Ours: parameters of the policy plus the
critic; in parentheses the frozen perception, the first stage of SparseDriveV2
(ResNet-50, FPN, detection and map heads) and the TF++ backbone that outputs the
fused BEV features, without its planning heads; GPU-hours include building the
restart set. Think2Drive learns a world
model in CARLA; its steps are the range of its ablation curves, as the main run
is not reported. CaRL trains in CARLA. The DriveZero teacher trains in a
GPU-batched data-driven simulator on nuPlan logs; its steps are derived from
196,608 parallel worlds $\times$ 110 steps $\times$ 2,400 updates, as the paper
states no total. Raw2Drive's parameters are a lower bound: a world model of
Think2Drive's size plus a BEVFormer encoder. RAD reports no time; its
parameters (image encoder and planning head) and steps (one pass over its
3,968 clips) are lower bounds, and its scene reconstruction and planning
pre-training are not reported. MindDrive's GPU-hours count 32 A800 GPUs over
the $24\,\mathrm{h}$ of RL data collection, without PPO updates; its steps are
44 routes $\times$ 5 rollouts $\times$ 2 epochs of about 450 steps; its LoRA adapters sit on a
0.5\,B model. CRAFT's GPU-hours take the midpoint of one 6--$10\,\mathrm{h}$ run
on 8 GPUs; its steps are one pass over the 220 routes of about 450 steps, as in its
default script; it trains one classification branch of HiP-AD, whose
$97.4\,\mathrm{M}$ parameters stay otherwise frozen. CLEAR's GPU-hours add the
learner's H100-hours and the V100-hours of its 64 CARLA servers; its residual
head sits on a frozen InternVL3-1B.

\textbf{Perception pre-training} (\cref{sec:exp-compute}) is not included in our
GPU-hours. TF++ trains each of its two stages for about three days on four A100
GPUs (carla\_garage instructions), about 580 GPU-hours. SparseDriveV2 reports no
training time. We estimate its perception stage from the samples of its
released configuration (about $4.7\times10^{6}$, a ResNet-50 on six images) and
the throughput in the released stage-1 log of its predecessor
\citep{11128800}, which has the same backbone on smaller images: 330--430
GPU-hours depending on the cost of the larger images, so we report about 400
A800-class GPU-hours. DriveZero trains its teacher on 96 GPUs for about
$21\,\mathrm{h}$ and its camera student for 608 GPU-hours; the pre-training of
its vision backbone is not reported.

\FloatBarrier
\section{Evaluation and Disclosures}
\label{app:eval}

We evaluate with the official Bench2Drive scripts on all 220 routes; a route
that crashes the evaluation server is rerun up to three times and, if no attempt
leaves a record, counts as zero DS and as failed in every table; runtime failures
also count as failures. Numbers of other methods are copied from the
original papers, with ability scores in the version reported by HiP-AD and
SparseDriveV2 and the Efficiency and Comfortness of TF++ from R2SE; AutoMoT is
listed without its generative planner, TakeVLA with the creep rule it uses at
inference, and RoG-DAgger as the mean of three training runs, while CoReVLA,
EvaDrive and Drive My Way are excluded for different training data or
protocols.

The scores of SparseDriveV2 \citep{10.1007/978-3-032-37362-5_24}, whose
perception model AutoSandbox-S uses, are those reported in its paper. The
settings of its released evaluation code differ from those of the official
toolkit in two respects: the planner receives target points from the global
route sampled every $2\,\mathrm{m}$ rather than every $50\,\mathrm{m}$, and the
simulator runs at $10\,\mathrm{Hz}$ rather than $20\,\mathrm{Hz}$. The per-route
results released with this code match the reported DS of 89.15 and SR of 70.00\%,
and their recorded durations, all multiples of $0.1\,\mathrm{s}$, are consistent
with $10\,\mathrm{Hz}$. Both AutoSandbox instances are evaluated with the
official $50\,\mathrm{m}$ spacing and $20\,\mathrm{Hz}$ simulation. We note these
settings only to make the comparison clear; we did not examine the evaluation
code of the other methods.

We disclose three choices of our own. The path
vocabulary of both instances is clustered from PDM-Lite trajectories
(\cref{app:losses}), so AutoSandbox-S, whose tasks and observation model use only
Think2Drive-expert data, takes the shape of its action space from the logs of
the other expert. Perception post-training of AutoSandbox-S
uses images beyond the base set: 840 full-set clips, none of them in the base set
or on an evaluation route. Red lights and stop signs are executed by a rule-based controller
(\cref{app:reward}).

\FloatBarrier
\section{Additional Experiments}
\label{app:exp}

This section expands \cref{sec:exp-setup,sec:exp-scratch,sec:exp-post,sec:exp-ablation}.
AutoSandbox-S tests the structural ablations of DMR-PPO and the
behavior-cloning control; AutoSandbox-T
tests seed variation and long routes. 

\subsection{Multi-ability results}
\label{app:ability}

\Cref{tab:ability} lists the five ability scores behind the Ability column of
\cref{tab:b2d}. AutoSandbox-S has the highest mean among
methods trained on Think2Drive-expert data, mainly through Merging and Give
Way; Overtaking, Emergency Brake and Traffic Sign remain below the methods that
roll out in learned latent spaces. AutoSandbox-T has the highest mean among
methods trained on PDM-Lite data; Give Way is its weakest ability, and Emergency
Brake the only one below TF++.

\begin{table}[!htbp]
  \caption{\textbf{Multi-ability success rates (\%) on Bench2Drive.} Top block:
  methods trained on Think2Drive-expert data; bottom block: methods trained on
  PDM-Lite data. Best in bold and second underlined within each block.}
  \label{tab:ability}
  \centering
  \small
  \setlength{\tabcolsep}{4pt}
  \begin{tabular}{@{}lcccccc@{}}
    \toprule
    Method & Merging & Overtaking & Emerg.\ Brake & Give Way & Traffic Sign & Mean \\
    \midrule
    ORION \citep{11445650} & 25.00 & 71.11 & 78.33 & 30.00 & 69.15 & 54.72 \\
    HiP-AD \citep{11445254} & 50.00 & \textbf{84.44} & 83.33 & 40.00 & 72.10 & 65.98 \\
    SparseDriveV2 \citep{10.1007/978-3-032-37362-5_24} & \underline{66.25} & 75.55 & 75.00 & 50.00 & 71.57 & 67.67 \\
    ReCogDrive \citep{li2026recogdrive} & 29.73 & 20.00 & 69.09 & 20.00 & 71.34 & 42.03 \\
    VDRive \citep{guo2026vdriveleveragingreinforcedvla} & 22.35 & 48.23 & 50.96 & 40.00 & 66.72 & 45.65 \\
    PerlAD \citep{11447377} & 40.00 & 75.56 & 68.33 & 50.00 & 52.11 & 57.20 \\
    TakeAD \citep{11299409} & 30.77 & 35.56 & 56.67 & 50.00 & 42.02 & 43.00 \\
    MindDrive \citep{10.1007/978-3-032-37026-6_28} & 32.89 & 75.56 & 68.33 & 50.00 & 57.89 & 56.94 \\
    Raw2Drive \citep{NEURIPS2025_c2915bc5} & 43.35 & 51.11 & 60.00 & 50.00 & 62.26 & 53.34 \\
    GeRo (on ORION) \citep{yasarla2026generative} & 40.06 & 78.24 & \underline{87.32} & 50.00 & \underline{76.83} & 66.49 \\
    Crisp-Drive \citep{han2026longhorizonconsistentinteractionawareworld} & 45.22 & 65.00 & 80.00 & \underline{65.00} & 70.00 & 65.04 \\
    MAPLE \citep{yasarla2026maple} & 46.3 & \underline{80.7} & \textbf{88.1} & 60.0 & \textbf{78.1} & \underline{70.6} \\
    CRAFT (on HiP-AD) \citep{chen2026craft} & 40.00 & 64.40 & 73.30 & 50.00 & 48.40 & 55.20 \\
    \rowcolor{gray!12}
    \textbf{AutoSandbox-S}  & \textbf{72.50}\,\dup{6.25} & 73.33\,\ddown{2.22} & 80.00\,\dup{5.00} & \textbf{80.00}\,\dup{30.00} & 76.32\,\dup{4.75} & \textbf{76.43}\,\dup{8.76} \\
    \midrule
    TF++ \citep{zimmerlin2024hiddenbiasesendtoenddriving} & 58.75 & 57.77 & 83.33 & 40.00 & 82.11 & 64.39 \\
    SimLingo \citep{11094118} & 54.01 & 57.04 & 88.33 & 53.33 & 82.45 & 67.03 \\
    DiffRefiner \citep{Yin_Ju_Guo_Cheng_2026} & 63.8 & 60.0 & 85.0 & 50.0 & 86.3 & 69.0 \\
    BridgeDrive \citep{ICLR2026_d4e8355b} & \underline{69.92} & \underline{66.67} & \underline{90.00} & 50.00 & \textbf{89.47} & \underline{73.15} \\
    R2SE \citep{11353028} & 53.33 & 61.25 & \underline{90.00} & 50.00 & 84.21 & 67.76 \\
    CLEAR \citep{shi2026clearclosedloopreinforcementlearning} & 57.5 & \underline{66.7} & 85.0 & \textbf{70.0} & 69.8 & 69.8 \\
    TakeVLA \citep{gao2026learningmistakesposttrainingdriving} & 63.64 & 64.44 & \textbf{91.67} & 50.00 & 85.48 & 71.05 \\
    RoG-DAgger \citep{zhong2026rogdaggerrolloutguidedposttrainingendtoend} & 67.09 & 64.44 & 85.00 & 50.00 & 84.74 & 70.25 \\
    \rowcolor{gray!12}
    \textbf{AutoSandbox-T}  & \textbf{77.50}\,\dup{18.75} & \textbf{75.56}\,\dup{17.79} & 76.67\,\ddown{6.66} & \underline{60.00}\,\dup{20.00} & \underline{88.89}\,\dup{6.78} & \textbf{75.72}\,\dup{11.33} \\
    \bottomrule
  \end{tabular}
\end{table}

\subsection{Full ablation results}
\label{app:ablation-full}

Each variant changes only the stated component; every other setting, including
the seed (seed 2 for AutoSandbox-T), is kept equal to the final model's. Each variant is
evaluated once on all 220 routes and paired route by route with the reported
final model (\cref{tab:ablation-full}); behavior cloning is described in
\cref{app:bc}. The mechanism metrics
(\cref{tab:mech}) show how the components act. Without decisive-moment restarts,
the policy of AutoSandbox-S stands at a junction until the time limit on three
routes that the final model passes without waiting, and it collides more often
with vehicles in junctions. Without the failure buffer, it waits longer at
junctions, five times beyond $20\,\mathrm{s}$, runs out of time on twice as many
routes and collides more often with vehicles, although it ends fewer training
segments in a collision than the final model. With restarts kept at their
shortest lead, 19 of its 48 junction crossings with a conflicting vehicle are
tight ($|\mathrm{PET}|<1\,\mathrm{s}$), against 13 for the final model. For AutoSandbox-S, restart success in training rises with the lead time. The margins of junction crossings do not separate the
variants. Reading only rendered features, both instances collide with vehicles
far more often than their final models (AutoSandbox-S 88 against 20 times,
AutoSandbox-T almost three times as often as its seed-matched final model) and
run out of time on more routes, although in training they have more restart
successes, a higher return and about half the collision terminations.

\begin{table}[!htbp]
  \caption{\textbf{Ablations in full.} Components and shading as in
  \cref{tab:ablation}; $\Delta$DS: paired by route with the final model,
  bootstrap 95\% interval.}
  \label{tab:ablation-full}
  \centering
  \footnotesize
  \setlength{\tabcolsep}{3.4pt}
  \begin{tabular}{@{}cccccccccccc@{}}
    \toprule
    \multicolumn{3}{c}{DMR-PPO} & Obs. & & & & & & & & \\
    \cmidrule(r){1-3}\cmidrule(lr){4-4}
    Restart & Buffer & Critic & Resid. & $\Delta$DS & Effic. & Comf. & Merging & Overtaking & \shortstack{Emerg.\\Brake} & \shortstack{Give\\Way} & \shortstack{Traffic\\Sign} \\
    \midrule
    \multicolumn{12}{l}{\textit{AutoSandbox-S}} \\
    \multicolumn{3}{c}{behavior cloning} & -- & $-27.30$ [$-31.93$, $-22.60$] & 197.40 & 41.62 & 32.50 & 37.78 & 43.33 & 50.00 & 50.53 \\
    \xmark & \xmark & \xmark & \cmark & $-4.78$ [$-7.73$, $-1.91$] & 217.06 & 24.30 & 57.50 & 62.22 & 73.33 & 60.00 & 70.53 \\
    \xmark & \cmark & \cmark & \cmark & $-2.97$ [$-5.83$, $-0.20$] & 216.68 & 25.31 & 65.00 & 73.33 & 75.00 & 80.00 & 67.37 \\
    2\,s & \cmark & \cmark & \cmark & $-3.31$ [$-6.50$, $-0.07$] & 215.31 & 25.00 & 75.00 & 68.89 & 71.67 & 60.00 & 72.11 \\
    \cmark & \xmark & \cmark & \cmark & $-4.80$ [$-7.61$, $-2.06$] & 214.10 & 27.56 & 65.00 & 68.89 & 63.33 & 80.00 & 71.58 \\
    \cmark & \cmark & \xmark & \cmark & $-1.67$ [$-4.32$, $+0.95$] & 220.20 & 25.73 & 73.75 & 75.56 & 71.67 & 80.00 & 71.05 \\
    \cmark & \cmark & \cmark & \xmark & $-16.65$ [$-20.51$, $-12.93$] & 223.31 & 26.51 & 42.50 & 42.22 & 48.33 & 60.00 & 58.42 \\
    \rowcolor{gray!12}
    \cmark & \cmark & \cmark & \cmark & -- & 215.21 & 23.42 & 72.50 & 73.33 & 80.00 & 80.00 & 76.32 \\
    \midrule
    \multicolumn{12}{l}{\textit{AutoSandbox-T}} \\
    \cmark & \cmark & \cmark & \xmark & $-10.71$ [$-14.26$, $-7.29$] & 229.62 & 31.00 & 52.50 & 44.44 & 65.00 & 50.00 & 76.19 \\
    \rowcolor{gray!12}
    \cmark & \cmark & \cmark & \cmark & -- & 228.94 & 28.59 & 77.50 & 75.56 & 76.67 & 60.00 & 88.89 \\
    \bottomrule
  \end{tabular}
\end{table}

\begin{table}[!htbp]
  \caption{\textbf{Mechanism metrics of the ablation variants.} Restart success:
  in training, at lead times 2 / 4 / $6\,\mathrm{s}$; other columns: closed loop
  on Bench2Drive. Tight: junction crossings with
  $|\mathrm{PET}|<1\,\mathrm{s}$ among those with a conflicting vehicle;
  timeouts include blocked routes.}
  \label{tab:mech}
  \centering
  \small
  \setlength{\tabcolsep}{5pt}
  \begin{tabular}{@{}lccccccc@{}}
    \toprule
    Variant & \shortstack{Restart\\success} & \shortstack{Junction\\wait (s)} & \shortstack{Waits\\${>}\,20\,\mathrm{s}$} & Tight & \shortstack{Median\\$|\mathrm{PET}|$ (s)} & Timeouts & \shortstack{Vehicle coll.\\(junction)} \\
    \midrule
    \multicolumn{8}{l}{\textit{AutoSandbox-S}} \\
    behavior cloning & -- & 8.78 & 13 & 5/45 & 2.8 & 56 & 111 (14) \\
    w/o restarts, buffer, critic & -- & 0.36 & 0 & 12/47 & 2.0 & 8 & 36 (7) \\
    w/o restarts & -- & 4.78 & 9 & 17/52 & 1.5 & 12 & 30 (10) \\
    no earlier lead (2\,s) & 0.87 / 0.95 / 0.95 & 1.73 & 1 & 19/48 & 1.7 & 15 & 32 (11) \\
    w/o failure buffer & 0.71 / 0.83 / 0.92 & 2.29 & 5 & 12/50 & 1.4 & 16 & 32 (11) \\
    w/o annotation critic & 0.81 / 0.84 / 0.91 & 1.86 & 1 & 22/51 & 1.4 & 7 & 23 (6) \\
    w/o real residuals & 0.79 / 0.94 / 0.96 & 3.40 & 2 & 12/45 & 1.6 & 20 & 88 (25) \\
    \rowcolor{gray!12}
    final & 0.73 / 0.82 / 0.93 & 0.48 & 0 & 13/48 & 2.6 & 8 & 20 (6) \\
    \midrule
    \multicolumn{8}{l}{\textit{AutoSandbox-T}} \\
    w/o real residuals (seed 2) & 0.75 / 0.87 / 0.96 & 8.12 & 9 & 12/51 & 2.0 & 27 & 71 (13) \\
    final, seed 2 & 0.69 / 0.75 / 0.90 & 8.29 & 8 & 19/50 & 1.3 & 18 & 25 (6) \\
    \rowcolor{gray!12}
    final, seed 1 & 0.67 / 0.62 / 0.91 & 3.09 & 3 & 18/56 & 1.6 & 14 & 26 (5) \\
    \bottomrule
  \end{tabular}
\end{table}

\subsection{Behavior-cloning control}
\label{app:bc}

This control separates the effect of RL from that of the network, the action
space and the rules: the policy of AutoSandbox-S is trained by behavior cloning
(BC) of the expert instead of RL.

\textbf{Training.} The network, its inputs, the frozen perception model, the
path and speed vocabularies, the option controller and the rule-based override
are those of AutoSandbox-S. The policy learns from 902 of the 903 clips (the
images of one are missing), 222,775 frames in total, each clip up to the
expert's first contact, and reads the real features of these frames instead of
rendered ones. The path label is the path of the vocabulary closest to the next
$30\,\mathrm{m}$ that the expert drives. The speed label is the target speed
that, when tracked from the current speed, stays closest to the expert's speed
over the next $0.5\,\mathrm{s}$; frames in which a red or yellow light or a stop
sign governs the expert have no speed label, because the override acts there.
Loss, optimizer and schedule are the defaults of the second training stage of
SparseDriveV2: a focal loss per head in which the other classes are weighted by
their distance to the expert, AdamW with a learning rate of $3\times10^{-4}$ and
a weight decay of $10^{-3}$, batches of 96, and 10 epochs. One default differs:
SparseDriveV2 matches speeds over $3\,\mathrm{s}$, but a constant target speed
fitted over $3\,\mathrm{s}$ starts too early when the policy decides anew every
$0.2\,\mathrm{s}$.

\textbf{Result.} BC reaches a DS of 63.11 and an SR of 35.91\%. It
collides with vehicles 111 times, against 20 for AutoSandbox-S, and does not
finish 56 routes, being blocked on 26 and running out of time on 30; on 49 of
the 56 it has collided before the end. AutoSandbox-S finishes 50 of these
56 routes. One further route has no record: BC stops after $24\,\mathrm{m}$ and
stands still until the simulator crashes, in all three attempts. It counts as
failed (\cref{app:eval}) and is missing from the Efficiency and Comfortness of
\cref{tab:ablation-full} and from \cref{tab:mech}.

\textbf{Scope.} The gap compares RL with BC for this policy; it does not show
that RL outperforms imitation learning in general. SparseDriveV2 also learns its
planner by pure imitation on Bench2Drive and reports a DS of 89.15, but it trains
perception jointly with the planner, scores composed trajectories rather than
path and speed independently, and is evaluated with denser target points
(\cref{app:eval}). Our control keeps perception frozen, uses one training seed,
and was not tuned in closed loop.

\subsection{Seed variation (AutoSandbox-T)}
\label{app:seeds}

\begin{figure}[!htbp]
  \centering
  \includegraphics[width=\textwidth]{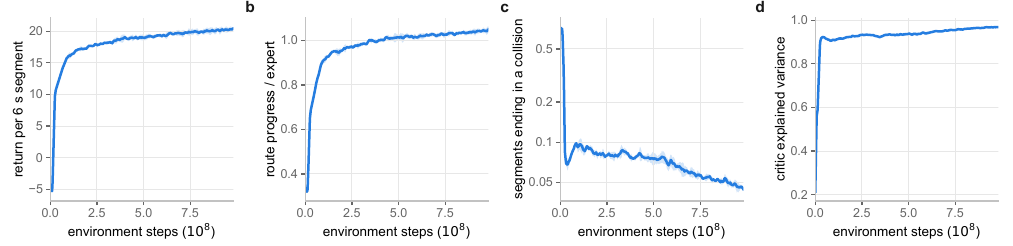}
  \caption{\textbf{Training curves of AutoSandbox-T over three seeds} against
  environment steps. (a)~Discounted return per $6\,\mathrm{s}$ rollout segment;
  (b)~route progress relative to the expert over the same time; (c)~share of
  segments ending in a collision (log scale); (d)~explained variance of the
  critic. Line: mean of seeds 1--3; band: one standard deviation; each curve is
  smoothed over 50 iterations.}
  \label{fig:seed-curves}
\end{figure}

We retrain the final recipe of AutoSandbox-T with seeds 1 and 3, changing only
the seed, and evaluate each once on all 220 routes (\cref{tab:seeds}); the main
text reports seed 1, the highest DS. The spread, which combines training and
evaluation variation, is small: DS varies by less than one point and SR by less
than three, and neither seed 1 nor seed 3 differs significantly from seed 2 when
paired by route. Overtaking and Give Way vary most among the abilities.
The three seeds also train almost identically (\cref{fig:seed-curves}): at the
end of training, the standard deviation across seeds is about 2\% of the mean or
less for each curve.

\begin{table}[!htbp]
  \caption{\textbf{Three training seeds of AutoSandbox-T}, each evaluated once
  on all 220 routes; Std: sample standard deviation. Seed 2 is used for the
  ablation variant and Longest6~v2.}
  \label{tab:seeds}
  \centering
  \small
  \setlength{\tabcolsep}{2.8pt}
  \begin{tabular}{lcccccccccc}
    \toprule
    Seed & DS & SR (\%) & Merging & Overtaking & Emerg.\ Brake & Give Way & Traffic Sign & Ability & Effic. & Comf. \\
    \midrule
    1 & 89.76 & 76.82 & 77.50 & 75.56 & 76.67 & 60.00 & 88.89 & 75.72 & 228.94 & 28.59 \\
    2 & 89.09 & 76.36 & 72.50 & 77.78 & 81.67 & 50.00 & 86.84 & 73.76 & 225.90 & 29.50 \\
    3 & 89.34 & 74.09 & 73.75 & 62.22 & 80.00 & 60.00 & 90.48 & 73.29 & 231.28 & 26.64 \\
    \midrule
    Mean & 89.40 & 75.76 & 74.58 & 71.85 & 79.45 & 56.67 & 88.74 & 74.26 & 228.71 & 28.24 \\
    Std & 0.34 & 1.46 & 2.60 & 8.42 & 2.55 & 5.77 & 1.82 & 1.29 & 2.70 & 1.46 \\
    \bottomrule
  \end{tabular}
\end{table}

\subsection{Capabilities on long-horizon driving}
\label{app:longest6}

Bench2Drive routes are short, about $0.1\,\mathrm{km}$ each. Longest6~v2, the
CARLA~0.9.15 version of Longest6 \citep{9863660} in carla\_garage, has 36 routes
of 0.7--$3.2\,\mathrm{km}$ with Leaderboard~2.0 scenarios and dense traffic. We
follow the carla\_garage protocol with one evaluation seed and one exception:
AutoSandbox-T receives target points every $50\,\mathrm{m}$, the spacing of the
routes it was trained on, resampled from the dense route that the leaderboard
passes to the agent, instead of every $200\,\mathrm{m}$. On curves, a point
$200\,\mathrm{m}$ ahead lies far off the road, and the policy, trained on the
denser plan, steers toward it. At about the route completion of TF++,
AutoSandbox-T reaches a higher DS (\cref{tab:longest6}). About half of the routes
are completed; most of the others end blocked after a contact, from which the
policy cannot back out because the option set has no reverse. TFv6, trained on
LEAD data, and the privileged planners remain far ahead.

\begin{table}[!htbp]
  \caption{\textbf{Longest6 v2}: driving score (DS), route completion (RC) and
  infraction score (IS); shaded: privileged planners. AutoSandbox-T receives the
  route every $50\,\mathrm{m}$ instead of $200\,\mathrm{m}$.}
  \label{tab:longest6}
  \centering
  \small
  \begin{tabular}{llccc}
    \toprule
    Method & Training data & DS & RC & IS \\
    \midrule
    \rowcolor{gray!12} \textit{PDM-Lite, privileged} \citep{nguyen2026lead} & -- & 73 & 100 & -- \\
    \rowcolor{gray!12} \textit{PlanT 2.0, privileged} \citep{gerstenecker2025plant20exposingbiases} & PDM-Lite & 74.7 & 98.8 & -- \\
    \rowcolor{gray!12} \textit{CaRL, privileged} \citep{jaeger2025carl} & RL & 64 & 82 & -- \\
    \rowcolor{gray!12} \textit{Think2Drive, privileged (reproduced by CaRL)} & RL & 7 & -- & -- \\
    TF++ (TFv5) \citep{nguyen2026lead} & PDM-Lite & 23 & 70 & -- \\
    SimLingo \citep{nguyen2026lead} & PDM-Lite & 22 & 70 & -- \\
    CLEAR \citep{shi2026clearclosedloopreinforcementlearning} & PDM-Lite + RL & 39.9 & -- & -- \\
    RoG-DAgger \citep{zhong2026rogdaggerrolloutguidedposttrainingendtoend} & PDM-Lite + DAgger & 45 & 83 & -- \\
    TFv6 \citep{nguyen2026lead} & LEAD & 62 & 91 & -- \\
    \midrule
    \textbf{AutoSandbox-T} & PDM-Lite & 28.89\,\dup{5.89} & 69.43\,\ddown{0.57} & 0.437 \\
    \bottomrule
  \end{tabular}
\end{table}

\section{Additional Case Studies}
\label{app:case}

This section adds cases to \cref{sec:exp-case}. They support the claim of
\cref{sec:exp-scratch,sec:exp-post} that the policies do not inherit their
expert's style, including some of its failures, and show where the learned
behavior fails. Think2Drive never drove the
evaluation routes, so we compare AutoSandbox-S with Think2Drive's base-set clips
of the same scenario type, whose triggers and layouts are standardized, and with
PDM-Lite on the same routes, an expert whose logs it uses only for the path
vocabulary. AutoSandbox-T (seed 1, the
model of \cref{tab:b2d}) is compared with its own training logs and with
PDM-Lite on the same routes. Stops caused by the rule-based override are
excluded. We screened all 44 scenario types and report those with a clear
difference; all cases come from one evaluation.

The cases are selected and do not show that the policies drive better than their
experts overall. On the 220 routes, PDM-Lite has a fault (an infraction, an
unfinished route, or a standstill of $20\,\mathrm{s}$ or more with no traffic
ahead) on 20 routes; AutoSandbox-S and AutoSandbox-T avoid it on 11 and 14 of
them, but have a fault on 42 and 41 routes where PDM-Lite has none, most often
a collision with a vehicle. Against
Think2Drive, AutoSandbox-S brakes to a stop abruptly in fewer runs (19\% vs.\
61\%) but overlaps a moving road user slightly more often (10\% vs.\ 6.9\%):
its driving is smoother than the expert.

\begin{figure}[!htbp]
  \centering
  \includegraphics[width=\textwidth]{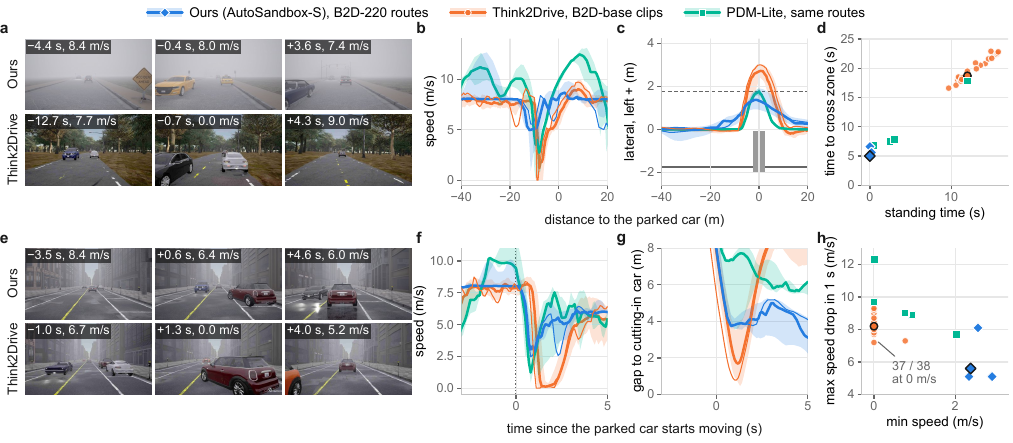}
  \caption{\textbf{Parked and pulling-out vehicles (AutoSandbox-S).} Each row: camera
  frames of ours (top) and Think2Drive (bottom) with time and ego speed; two
  profiles; one point per route or clip. Blue: ours; orange:
  Think2Drive clips; green: PDM-Lite on the same routes; lines and bands: median
  and 10--90\% range; thin lines: the camera strips. (a--d)
  ParkedObstacleTwoWays: ours passes through short oncoming gaps without
  stopping, Think2Drive always stops. (e--h) ParkingCutIn: ours brakes at the
  first motion of the car and keeps rolling, Think2Drive stops in 37 of 38
  clips.}
  \label{fig:case-g1}
\end{figure}

\textbf{Parked and pulling-out vehicles} (\cref{fig:case-g1}). In
ParkedObstacleTwoWays, AutoSandbox-S succeeds on all five routes without
stopping, passing through oncoming gaps of 2.4--$4.0\,\mathrm{s}$, while
Think2Drive stops in all 23 clips and never accepts a gap shorter than
$5.7\,\mathrm{s}$; the clearance of our policy to the parked car is small,
0--$0.8\,\mathrm{m}$. In ParkingCutIn (also \cref{fig:teaser}b), Think2Drive
brakes hard and stops in 37 of 38 clips; our policy lowers its target speed
within $0.2\,\mathrm{s}$ of the car's first motion, never stops, and keeps a
larger gap when the car enters its lane. Neither behavior occurs in the
expert's logs on which the policy was trained, so it is learned from
interaction rather than imitated. The partial offset fails when an obstacle
blocks the whole lane: in ConstructionObstacleTwoWays the policy waits before
the cones until the time limit on all five routes, and in AccidentTwoWays one
of five routes succeeds, whereas the expert waits and then moves into the other lane
entirely. This is the main source of lost score in TwoWays scenarios.

\begin{figure}[!htbp]
  \centering
  \includegraphics[width=\textwidth]{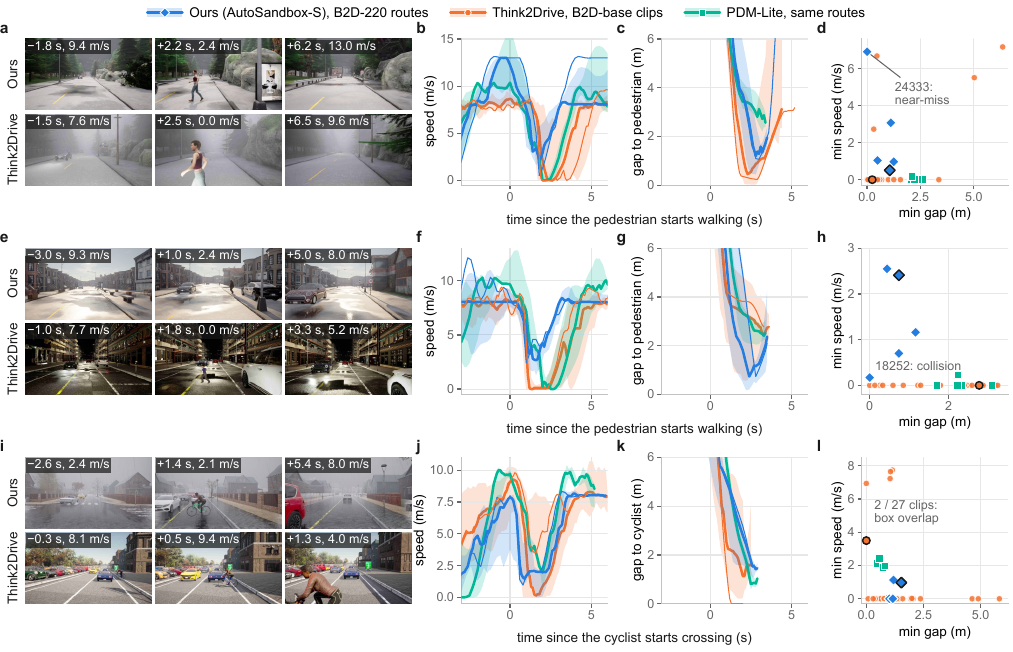}
  \caption{\textbf{Pedestrians and cyclists (AutoSandbox-S)}, layout as in
  \cref{fig:case-g1}. (a--h) DynamicObjectCrossing and
  ParkingCrossingPedestrian: ours slows and passes behind the pedestrian,
  Think2Drive mostly stops. (i--l) VehicleTurningRoute: Think2Drive's box
  overlaps the crossing cyclist in 2 of 27 clips; ours keeps
  1.0--$1.5\,\mathrm{m}$ on all five routes.}
  \label{fig:case-g2}
\end{figure}

\textbf{Pedestrians and cyclists} (\cref{fig:case-g2}). In
DynamicObjectCrossing and ParkingCrossingPedestrian, Think2Drive stops fully in
most clips; our policy slows early, passes behind the pedestrian without
stopping, and succeeds on 9 of 10 routes, but keeps smaller gaps than the
expert and hits the pedestrian on one route. In VehicleTurningRoute, a cyclist
crosses the road into which the ego turns. Think2Drive stops in most clips, yet its
box overlaps the cyclist in 2 of 27 clips, once at $8.4\,\mathrm{m/s}$. Our
policy keeps 1.0--$1.5\,\mathrm{m}$ on all five routes and does not stop on
three of them, while PDM-Lite comes within 0.5--$1.0\,\mathrm{m}$ on the same
routes. With five routes against 27 clips, this shows a different behavior.

\begin{figure}[!htbp]
  \centering
  \includegraphics[width=\textwidth]{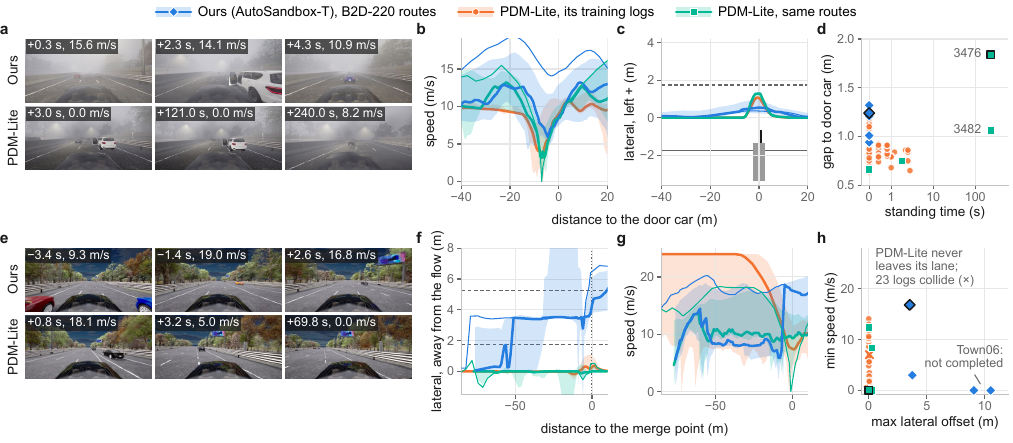}
  \caption{\textbf{AutoSandbox-T against its training expert}, layout as in
  \cref{fig:case-g1} (orange: PDM-Lite training logs; crosses: collisions).
  Top: on route 3476, PDM-Lite waits behind a car with an opened door until the
  scenario ends; ours passes within its lane. Bottom: the full version of
  \cref{fig:case-merge}; on route 24092, slow traffic merges into the ego lane;
  PDM-Lite stays in it and collides, as in 23 of its 93 training logs, none of
  which leaves the lane. Ours moves one lane over before the merge.}
  \label{fig:case-g3}
\end{figure}

\textbf{AutoSandbox-T against its own expert} (\cref{fig:case-g3}). PDM-Lite is
imperfect: it collides in 116 of its 5,059 training logs (2.3\%). In
VehicleOpensDoorTwoWays, PDM-Lite stops behind a car with an opened door on two
evaluation routes for about four minutes, although both neighboring lanes are
free, a failure of the rule-based expert in a new layout; our policy passes
within its lane on all five routes. In MergerIntoSlowTrafficV2
(\cref{sec:exp-case}; \cref{fig:case-g3}, bottom), the collisions of PDM-Lite
are mostly side impacts, and on route 24092 it stands for $90\,\mathrm{s}$
after being hit; our policy passes that route at 15--$20\,\mathrm{m/s}$. In HighwayCutIn,
our policy likewise moves a whole lane over for the merging car on all five
routes, which PDM-Lite never does in its 81 training logs of this scenario;
there PDM-Lite brakes and keeps larger gaps, so the behavior is different, not
necessarily safer. On route 28099, PDM-Lite turns left across an oncoming car,
collides and stands for over three minutes; both of our instances slow down
and turn behind it. In TwoWays scenarios, AutoSandbox-T fails in the same way as
AutoSandbox-S.

\FloatBarrier
\end{document}